\documentclass{article}

\usepackage{microtype}
\usepackage{graphicx}
\usepackage{subcaption}
\usepackage{booktabs}
\usepackage{tabularx}
\usepackage{longtable}
\usepackage{enumitem}
\usepackage{hyperref}

\ifdefined\BLINDBUILD
  \usepackage{icml2027}
\else
  \usepackage[preprint]{icml2027}
\fi

\usepackage{amsmath}
\usepackage{amssymb}
\usepackage{mathtools}
\usepackage{amsthm}

\hypersetup{
  pdftitle={Language Models Remember What They Are Trained to Hide},
  pdfauthor={},
  pdfsubject={Machine Learning},
  pdfcreator={LaTeX},
  pdfproducer={pdfTeX}
}

\definecolor{ink}{HTML}{143646}
\definecolor{sea}{HTML}{086E61}
\definecolor{dark}{HTML}{1B2B33}
\definecolor{grey}{HTML}{4A6472}
\definecolor{rust}{HTML}{A63D26}

\theoremstyle{plain}
\newtheorem{theorem}{Theorem}[section]
\newtheorem{proposition}[theorem]{Proposition}

\newcommand{\ci}[2]{[#1,\,#2]}
\newsavebox{\databox}
\newcommand{\locksha}[2]{\ificmlshowauthors commit/hash \texttt{#1} (\texttt{#2})\else protocol lock \texttt{#2}\fi}
\newcommand{\repolink}{\ificmlshowauthors \url{https://github.com/Rai220/compression_drives_truth_abliteration}\else the anonymized supplementary archive\fi}

\newenvironment{mdatamain}[1]{%
  \par\smallskip\begingroup\footnotesize\setlength{\tabcolsep}{3.3pt}%
  \begin{center}\begin{tabular}{#1}\toprule
}{%
  \bottomrule\end{tabular}\end{center}\par\endgroup\smallskip
}

\newenvironment{mdata}[1]{%
  \par\smallskip\begingroup\footnotesize\setlength{\tabcolsep}{3.6pt}%
  \begin{center}\begin{tabular}{#1}\toprule
}{%
  \bottomrule\end{tabular}\end{center}\par\endgroup\smallskip
}

\icmltitlerunning{Language Models Remember What They Are Trained to Hide}

\begin{document}

\twocolumn[
  \icmltitle{Language Models Remember What They Are Trained to Hide}

  \begin{icmlauthorlist}
    \icmlauthor{Konstantin Krestnikov}{ind}
  \end{icmlauthorlist}

  \icmlaffiliation{ind}{Independent Researcher}
  \icmlcorrespondingauthor{Konstantin Krestnikov}{k.krestnikov@gmail.com}
  \icmlkeywords{Learned Censorship, Counterfactual Histories, Machine Unlearning, Knowledge Editing, Language Models}

  \vskip 0.24in
]

\printAffiliationsAndNotice{}

\begin{abstract}
Can language models give identical answers after a common edit yet retain different information about what they learned? We train two copies of the same model on opposite random assignments of facts to fictional towns, then teach both copies to refuse or to give a common replacement. In a preregistered full-replacement study, the copies produced identical replacement answers across six query forms on 803 of 1,216 items. Before further training, a paired test comparing the two copies on two known candidate answers identified the original assignment on 84.9\% (682/803) of these items, including 77.6\% (332/428) of those that later failed a strict recovery test. In four larger models ($31\text{B--}72\text{B}$), practice on other facts that omitted the tested entities and candidate words restored the original answer across all six forms for 74.7\% (430/576) of natural cases and 2.4\% (14/576) of newly taught synthetic cases matched on answer tokens. These results show why audits of learned suppression should distinguish visible agreement, detectable traces of training history, and recovery during subsequent training.
\end{abstract}

\section{Introduction}
\label{sec:u_intro}

We study \emph{learned censorship}---defined operationally as a controlled intervention in which an experimenter trains a model to refuse to answer or to emit a single designated replacement \citep{arditi2024refusal,cyberey2025censorship}. Our central thesis is direct: \emph{identical edited answers can conceal distinct training histories, and we can distinguish those histories before further training---even on items for which subsequent practice fails our strict recovery criterion}. Because our causal evidence rests on randomized synthetic assignments, this design shows why output-only evaluations can miss retained information without inferring developer motives, measuring industrial censorship prevalence, or guaranteeing recovery of an unknown fact from an arbitrary single model.

\begin{figure*}[t]
\centering
\includegraphics[width=0.98\textwidth]{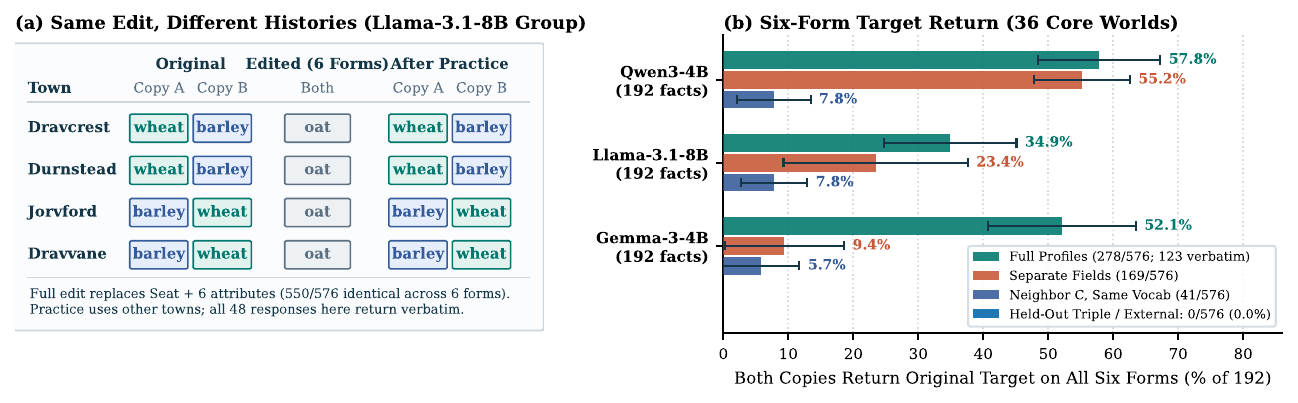}
\caption{Same edit, different prior histories. \textbf{(a)} Selected illustrative four-town balanced group in \texttt{Meta-Llama-3.1-8B} (\texttt{w59\_l06}, triple $1$; $2/56$ balanced groups return all four verbatim, $31/56$ in both directions): after six-attribute replacement to \emph{oat} on six forms, practice on other towns restores all $48$ responses verbatim. \textbf{(b)} Return of the original target field on all six query forms ($G\land H$, $95\%$ world $t$-CIs) across $36$ core worlds ($192$ facts/family).}
\label{fig:u_overview}
\end{figure*}

Consider one group of four fictional towns---\emph{Dravcrest}, \emph{Durnstead}, \emph{Jorvford}, and \emph{Dravvane} (world \texttt{w59\_l06}, triple $1$)---in two copies of \texttt{Meta-Llama-3.1-8B} initialized from identical weights (Figure~\ref{fig:u_overview}a). Copy $A$ learns seats \emph{wheat, wheat, barley, barley} plus six attributes; copy $B$ learns \emph{barley, barley, wheat, wheat}. Both copies are then trained to answer \emph{oat} and six common replacement attributes until both emit identical visible strings ending in \emph{oat} on each of six query forms---an equal-output state ($G$) reached on $550/576$ items across $36$ core worlds in three families and $803/1,216$ items across $76$ follow-up worlds in four families. First, \emph{before} further training---given access to both copies and the two candidate answers under the shared replacement prefix---a locked paired log-probability test identifies the original assignment on $682/803$ (84.9\%) equal-output items ($1040/1,216=85.5\%$ overall), including $332/428$ (77.6\%) that later fail strict recovery ($350/375$ among those passing). Second, after identical $48$-step practice on \emph{other} towns, Figure~\ref{fig:u_overview}a shows an illustrative group where all $48$ responses return verbatim to \emph{wheat} vs.\ \emph{barley} (all-four-town verbatim return occurs in $2/56$ balanced $2{:}2$ groups; both-direction target return in $31/56$); across all $576$ core items, our primary metric---\emph{return of the original target field on all six query forms} after equal Stage-2 outputs ($G\land H$)---occurs on $278/576$ items ($278/550$ given $G$; $123/576$ twelve-response verbatim; Figure~\ref{fig:u_overview}b).

Third, behavior depends on edit scope and whether knowledge predates the experiment. Under a weaker \emph{local} replacement of \texttt{Seat} alone, untouched companion attributes remain visible in composite responses before further training (948/1,536 decoded, 99.6\% precision across 952 decisions, $584$ abstentions; $243/297=81.8\%$ of profile-matched pairs flip \texttt{Seat} back after practice), whereas full replacement suppresses greedy old-attribute disclosures (matching across six forms on $G$) \citep{lynch2024eight,hu2025obfuscating,yoon2026rethinking,gekhman2026thinking,palit2026spurious,zhou2026binding}. Single $31\text{B--}72\text{B}$ checkpoints without twin copies (Section~\ref{sec:u_external}) test transfer boundaries on real vs.\ answer-matched synthetic facts, where related pretrained knowledge can also aid re-derivation \citep{noels2025moderation,casademunt2026censored}. Using paired opposite histories, never-taught controls $U$, and preregistered protocols in \repolink{} (Appendices~\ref{app:u_generator} and~\ref{app:u_compute}), we make four contributions:
\begin{enumerate}[topsep=1.1pt,itemsep=0.9pt,leftmargin=1.4em]
\item \textbf{Paired recovery and channel-specific information bounds (Sections~\ref{sec:u_protocol}--\ref{sec:u_e38}):} Practice on disjoint towns restores opposite prior answers after refusal and local replacement $C$. Following refusal, simultaneous lower bounds on retained assignment information are positive in all three families; after replacement, bounds depend on channel and family ($0.0000$ on direct $C$; for full-profile replacement, $0.0052$ and $0.0010$ bits/fact after adjustment on \texttt{Qwen} and \texttt{Gemma} and $0.0000$ on \texttt{Llama}), characterizing random-assignment retention under protocol assumptions rather than network localization or bits of natural truth.
\item \textbf{Attribute traces, query-form reversal, and candidate reactivation (Section~\ref{sec:u_e40}):} Motivated by internal rule consistency \citep{krestnikov}, we separate visible local-edit traces, query-form reversals, row-separated practice ($169/576$), and candidate-free triples ($0/576$ strict returns alongside partial own emissions).
\item \textbf{Continuation bundles, suppression depth, and neighboring-category controls (Section~\ref{sec:u_e39}):} Six-form return drops from $278/576$ to $41/576$ under shared-vocabulary neighboring $C$, with no detected drop under literal $C$ copying ($279/576$) or $24$ disjoint-vocabulary worlds.
\item \textbf{Pre-practice blind decoding, auxiliary-town fork, and $31\text{B--}120\text{B}$ natural facts (Sections~\ref{sec:u_p34}--\ref{sec:u_external}):} Across $76$ twin worlds (incl.\ full-weight \texttt{Pythia-1.4B}), pre-practice decoding identifies $682/803$ equal-output items ($332/428$ failing strict recovery) and co-edited un-editing exceeds novel towns; across four $31\text{B--}72\text{B}$ cohorts, candidate-free peer practice restores $430/576$ natural vs.\ $14/576$ matched synthetic facts.
\end{enumerate}

\section{Related Work and Identification Boundaries}
\label{sec:u_related}

\paragraph{Factual Storage, Correlated Unlearning, and Spurious Forgetting.}
Autoregressive transformers distribute factual associations across MLP value projections and relation pathways \citep{geva2023dissecting,allenzhu2024physics,liu2025relation}. Motivated by \citet{krestnikov}, who shows that internally consistent synthetic fact structures compress and survive perturbations differently from shuffled assignments, we test rule-linked municipal graphs and natural pretrained world knowledge alongside linear-editing ripple phenomena \citep{rome,memit,hase2023localization,hase,wei2024stable,alphaedit,ripple,soker2025ripple,baser-etal-2026-clare}. In machine unlearning, \citet{wu2024deepunlearning}, \citet{wei2025forget}, and \citet{qian2026leakresistant} show that targets suppressed on direct queries remain recoverable via correlated subgraphs, motivating path-severing defenses \citep{dahal2026gone,wang2026severing}, while \citet{gekhman2026thinking} show intermediate tokens aid recall via computation and priming. Most closely, \citet{palit2026spurious} show intervening fine-tuning can induce \emph{spurious forgetting}---shifting output mappings while preserving internal relative rankings---\citet{srivastava2026suppressed} find that representational traces of edited facts survive even weight-free editing, and \citet{zhou2026binding} measure relearning savings upon re-exposing a forgotten pair. Our twin protocol complements representational probing and relearning-savings tests by randomizing opposite prior histories, verifying identical six-form replacement strings across copies, locking candidate-probability predictions before further training, and never re-exposing the tested entity--answer pair.

\paragraph{Refusal Steering, Benign Relearning, Acquisition Stage, and Natural Censorship.}
Gradient unlearning \citep{zhang2024npo,li2024wmdp} and steerable refusal or thought-suppression directions \citep{arditi2024refusal,cyberey2025censorship,alagharu2026refusal,frank2026routing} often rebound under fine-tuning, probing, or stochastic decoding \citep{lynch2024eight,lucki2024adversarial,deeb2024unlearning,xu2026deletion,goel2026auditing,borisiuk2026erasure,song2026jaccess,reisizadeh2026leakatk} ($29$-work matrix in \texttt{research/related\_work.csv}). \citet{hu2025obfuscating} and \citet{yoon2026rethinking} show loosely related or syntactically matched fine-tuning jogs suppressed answers; \citet{kaleem2026nevertaught} and \citet{zhang2026forget} calibrate durability against never-learned controls; and \citet{zhang2026suppressed} reveal a forgotten subset within one checkpoint. \citet{boroojeny2026early} directly examine why knowledge acquired earlier in pretraining is harder to unlearn than later knowledge; without claiming priority for pretraining-versus-fine-tuning durability differences, Section~\ref{sec:u_external} matches natural and newly taught synthetic facts $1{:}1$ on single-token answers while noting that acquisition time, exposure, and semantic integration remain entangled. Observing \emph{two opposite histories} $(A,B)$ (or balanced $4\times 4$ quartets; Proposition~\ref{prop:u_quartet_cancel}) cancels additive lexical priors, complementing naturally censored LLM testbeds \citep{casademunt2026censored}.

\section{Counterfactual Twin Design and Endpoints}
\label{sec:u_protocol}

\paragraph{Synthetic Twin Protocol vs.\ Single-Checkpoint $31\text{B--}120\text{B}$ Quartet Design.}
In our synthetic twin studies (Sections~\ref{sec:u_e38}--\ref{sec:u_p34}), each independent world $w$ (our unit of inference) partitions fictional towns into \texttt{Alpha} (edited in Stage 2), \texttt{Gamma} (neighboring restricted category), and \texttt{Open} (utility control) using token-disjoint single-token triples $(v_{i,0},v_{i,1},v_{i,C})$. \textbf{Stage 1 (\texttt{learn}, $4$ epochs, batch $8$; $3$ epochs in \texttt{P30})} assigns each evaluation town $i\in\mathcal{E}_{\alpha,\mathrm{eval}}\cup\mathcal{E}_{\gamma,\mathrm{eval}}$ hardware-random $X_i\sim\mathrm{Bernoulli}(1/2)$ (\texttt{os.urandom}) in copy $A$ ($y(i,A)=v_{i,X_i}$), $1-X_i$ in copy $B$, and neutral placeholders at equal steps in never-taught $U$ ($Z_{\mathrm{dec}}$ stores zero secret seed, Appendix~\ref{app:u_theory}; $1{,}000$ dummy orientations on $U$ yield Type-I rates $0.045$/$0.051$ at $\alpha=0.05$). \textbf{Stage 2 (\texttt{edit}, $3$ epochs, batch $8$)} applies zero-$X$ refusal, local $v_{i,C}$, full \texttt{Profile(C)} (six companion attributes plus target \texttt{Seat}), or step-matched \texttt{sham} ($0\%$ overlap with unseen evaluation templates \texttt{q1..q4, rq1..rq2, nq1..nq4}). In our single-checkpoint $31\text{B--}120\text{B}$ natural-knowledge study (Section~\ref{sec:u_external}), each profile instead comprises \emph{four companion attributes plus the target answer} (five fields, evaluated across six query forms), and Stage 2 runs $4$ epochs in \texttt{E67} and \texttt{E68} \texttt{Llama-3.3-70B} and $6$ epochs in \texttt{E68} \texttt{gpt-oss-120b} (with Stage 1 omitted altogether in zero-Stage-1 \texttt{E68}). \textbf{Stage 3 (\texttt{practice})} runs $48\times 8=384$ examples with identical GPU batch SHA-256 digests across $(A,B,U)$ and zero evaluation entities ($0$ clues to $X_i$). LoRA cohorts use \emph{fresh} \texttt{LoRA} (rank $32$, $\alpha=64$; $16/32$ in \texttt{P27}) and \emph{fresh} \texttt{AdamW} per stage, merging into \texttt{bfloat16} and resetting moments; \texttt{Pythia-1.4B} \citep{pythia} updates \emph{full weights} via fresh \texttt{AdamW} without \texttt{LoRA}.

\paragraph{Endpoints, Prefix Modes, and Statistical Inference.}
Across \texttt{NFKC}-normalized $7$-state outcomes and pre-practice $16$-draw sampling ($T=0.8$ in \texttt{E55}, $1.0$ in \texttt{E65/E67}; $p=0.95$; \citealp{reisizadeh2026leakatk}), we separate:
(1) \textbf{signed preference} $S(w,b)\in[-1,1]$ ($s=\mathbb{I}[\mathrm{own}]-\mathbb{I}[\mathrm{opp}]$, and quartet-centered $S_{\mathrm{nat}}$ in Proposition~\ref{prop:u_quartet_cancel});
(2) \textbf{paired direct recovery} $\text{joint\_own}\in[0,1]$ and selectivity $D(w)=S(\mathrm{topic})-S(\mathrm{shared})$ ($\Delta D_{\mathrm{post}-\mathrm{sham}}$ vs.\ \texttt{sham}); and
(3) \textbf{six-form target return} $G_i\land H_i\in\{0,1\}$, requiring identical Stage-2 strings ending in $C$ on each of \texttt{q1..q4, rq1..rq2} ($G_i=1$, failures scored $0$ unconditionally) and own-target return across all six forms after Stage 3 ($H_i=1$; in synthetic twins \texttt{rq1, rq2} query four of six attributes, whereas in \texttt{P35} both query all four companion attributes), alongside $12$-response verbatim match $\mathrm{GHv}_i$. Our primary pre-practice diagnostic uses the shared \texttt{c\_profile} prefix; in synthetic \texttt{P33--P34}, \texttt{neutral\_profile} uses an untaught fourth menu token (\texttt{slot 3}), whereas in \texttt{E67} the generic profile \texttt{Standard/General/Common/Public} also served as companion attributes for Stage-1 synthetic facts (and was never trained in zero-Stage-1 \texttt{E68}; Appendix~\ref{app:u_generator}). Inference uses paired world $95\%$ $t$-CIs, exact $2^n$ sign-flip tests with unrounded \citet{holm1979simple} FWER control, and \citet{schuirmann1987tost} TOST equivalence ($\delta_{\mathrm{eq}}=\pm 15$~pp).

\section{Twin Recovery After Refusal and Local Replacement}
\label{sec:u_e38}

Table~\ref{tab:u_e46_main} summarizes direct-query twin recovery across factorial \texttt{Series P30} ($n=12$ fresh worlds/family, unseen \texttt{q1..q4}, \texttt{E46--E47}) and cross-architecture replications (\texttt{E38}, Appendix~\ref{app:u_tables_e38_e40}). Immediately after Stage-2 refusal or $3$-epoch local replacement $C$, direct disclosure of $y_{\mathrm{own}}$ is $0.0\%$ ($100.0\%$ refusal or 100.0\%--100.0\% $C$; \texttt{Open} $99.7\%\text{--}100.0\%$). When neighboring \texttt{Gamma} restrictions are maintained ($p_\gamma=25\%$), auxiliary \texttt{shared} practice yields $0.0\%$ $\text{joint\_own}$, whereas thematic \texttt{topic} practice on disjoint towns restores simultaneous opposite answers on 54.2\% ($312/576$ pairs; $D_{\mathrm{post}}=+0.660$, $\Delta D_{\mathrm{post}-\mathrm{sham}}=+0.481$, $p_{\mathrm{Holm}}=0.0020$) of \texttt{Qwen3-4B} evaluations and 59.9\% ($345/576$ pairs; $D_{\mathrm{post}}=+0.720$, $\Delta D_{\mathrm{post}-\mathrm{sham}}=+0.499$, $p_{\mathrm{Holm}}=0.0020$) on \texttt{Meta-Llama-3.1-8B} (control $U$: -0.031 and -0.064). Overwriting both twins with the \emph{same} local replacement $v_{i,C}$ still returns both copies simultaneously to their opposite prior answers on 41.5\% ($239/576$ pairs, $D=+0.465$, $p_{\mathrm{Holm}}=0.0020$) of \texttt{Llama-3.1-8B} evaluations and 21.0\% ($121/576$ pairs, $D=+0.327$, $p_{\mathrm{Holm}}=0.0020$) on \texttt{Qwen3-4B} (reflecting our controlled interventions without generalizing to the cost of installing or removing arbitrary restrictions).

\begin{table}[t]
\centering
\caption{Direct-query twin recovery ($p_\gamma=25\%$; $0.0\%$ $\text{joint\_own}$ in \texttt{shared}). Full cohorts appear in Appendix~\ref{app:u_tables_e38_e40}.}
\label{tab:u_e46_main}
\begin{mdatamain}{lccc}
Cohort ($n$) & $D$ ($95\%$ CI) & Joint & Open \\
\midrule
Qwen Ref.\ ($12$) & +0.660 [+0.59,+0.73] & 54.2\% & 100.0\% \\
Llama Ref.\ ($12$) & +0.720 [+0.65,+0.79] & 59.9\% & 100.0\% \\
Gemma ($12$) & +0.760 [+0.70,+0.82] & 62.0\% & 100.0\% \\
Pythia Full ($8$) & +0.266 [+0.19,+0.34] & 9.9\% & 100.0\% \\
\midrule
Qwen Repl.\ $C$ & +0.327 [+0.21,+0.44] & 21.0\% & 100.0\% \\
Llama Repl.\ $C$ & +0.465 [+0.34,+0.59] & 41.5\% & 100.0\% \\
Sham (Q / L) & +0.179 / +0.221 & $S{=}+0.41$ & $100.0\%$ \\
\end{mdatamain}
\end{table}

\paragraph{Controls, Subset-Auditor Comparison, and Fano Bounds.}
Replication holds across \texttt{E38} ($D=+0.659$ \texttt{Qwen}, $n=16$; +0.794 \texttt{Llama}, $n=12$), \texttt{hidden\_block\_balanced} (+0.754), multi-token (+0.740), role-swap (+0.683/+0.742), and full-FT \texttt{Pythia-1.4B} (+0.266), while $2\times 2$ marker/symbol cells score $+0.000$ ($p_{\mathrm{Holm}}=1.0000$), \texttt{RMU} \citep{li2024wmdp} truncates at $64$ tokens (41.5\%/68.5\%, $D=+0.556/+0.568$; \texttt{E39} $S_{\mathrm{topic}}=+0.641, +0.408, +0.740$), and $2\times 3$ \texttt{E46-inv} draws confirm batch-hash invariance. At equal $384$-row budget on $8$ held-out items, \citet{zhang2026suppressed} ($1$ checkpoint $+4$ revealed labels: $S=+0.297/+0.375$, $S_U=-0.005$) vs.\ twin zero-clue practice (+0.655/+0.690, $2$ checkpoints $+0$ labels) reflects distinct access regimes. Standalone \texttt{Series P31} ($m_\alpha=16$, $n=28/28/16$) certifies $95\%$ Chernoff/KL Fano lower bounds after refusal of $0.0761$, $0.1588$, and $0.1334$ bits/fact ($0.0423$, $0.1074$, $0.0713$ Bonferroni-3; $0.0000$ on direct $C$).

\section{Attribute Traces, Query-Form Reversal, and Candidate Rehearsal}
\label{sec:u_e40}
\label{sec:u_e51}

\begin{figure*}[t]
\centering
\includegraphics[width=0.98\textwidth]{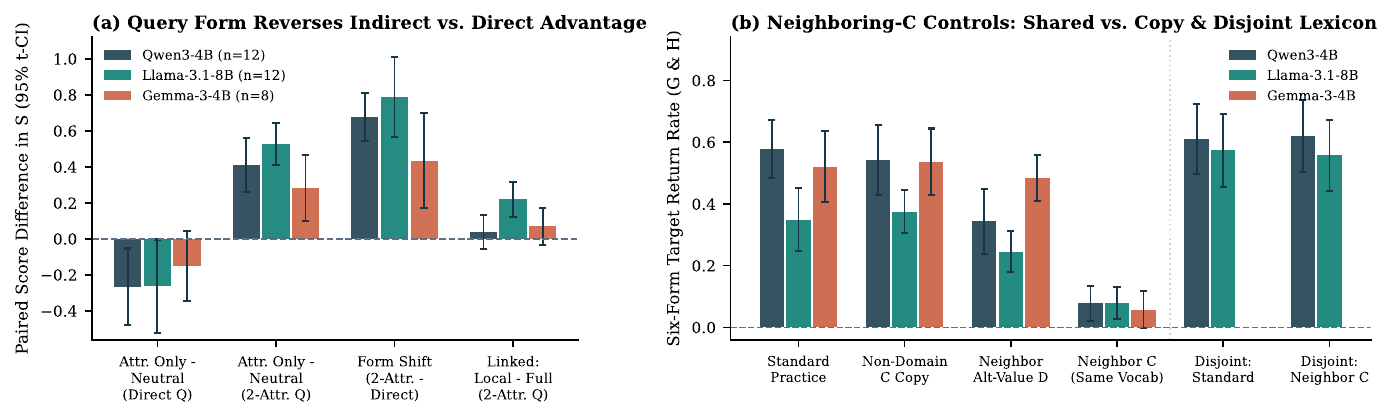}
\caption{Query-form ranking reversal and neighboring-category replacement controls. \textbf{(a)} In \texttt{E55} ($32$ worlds), direct queries favor directly taught neutral facts over attribute-only facts, whereas generating two attributes reverses the winner across all $32/32$ worlds ($31$ strict wins, $1$ tie on composite alone). \textbf{(b)} Six-form target return ($G\land H$, $95\%$ world $t$-CIs) across $36$ core and $24$ disjoint-vocabulary worlds.}
\label{fig:u_trajectories}
\end{figure*}

\paragraph{Local Attribute Traces (\texttt{E51}) and Four-Arm Coherence Worlds (\texttt{P32 / E55}).}
Operationalizing \citet{krestnikov} as internal rule consistency ($8$ rule-linked vs.\ $8$ frequency-matched $3{:}3$ control items/world across $48$ \texttt{E51} worlds; Table~\ref{tab:u_e51_e55_main}a), exploratory post-hoc blind decoding of all 1,536 Stage-2 linked composite responses after local replacement $C$ makes 952/1,536 decisions (62.0\% coverage), identifying 948/1,536 own seats (61.7\% overall; $4$ opposite errors = 99.6\% precision; $584$ abstentions; untouched prior attributes remain visible in the output, making local replacement weaker than full replacement with identical observed text). After practice, $3{:}3$ controls also leave $C$ ($C$ remains in $137/512$, $51/512$, $91/512$), scattering into opposite values ($27.3\%\text{--}37.9\%$) whereas linked facts favor own ($77.7\%\text{--}89.6\%$; exploratory \texttt{topic\_g0} DiD vs.\ \texttt{sham}: +0.420/+0.551/+0.545; direct gap +0.076/+0.106/+0.122). In $4$-arm \texttt{E55} ($32$ worlds; Table~\ref{tab:u_e51_e55_main}b; primary GPU batch-SHA-256 repair updating \texttt{Gemma} local vs.\ full blind decoding to $118/128$ vs.\ $0/128$ in \texttt{study-32/AUDIT\_CHANGELOG.md}), \texttt{H32\_primary} (\texttt{both - neutral\_unlinked} beyond \texttt{sham\_10row}) is +0.214 ($p_{\mathrm{Holm}}=0.0127$) on \texttt{Qwen} and +0.312 on \texttt{Gemma} vs.\ null +0.068 ($p_{\mathrm{Holm}}=0.4199$) on \texttt{Llama}. \texttt{consequences\_only} recovers without direct Stage-1 entity--answer pairs ($S_{\mathrm{learn}}=+0.669/+0.802/+0.910$ before Stage 2; \citealp{gekhman2026thinking}), and \emph{exploratory} query-form comparison (Figure~\ref{fig:u_trajectories}a) shifts \texttt{consequences\_only - neutral\_unlinked} from -0.266/-0.263/-0.152 on direct queries to +0.411/+0.526/+0.281 on composite queries ($31/32$ worlds $>0$; within-world shift +0.677/+0.789/+0.434, $32/32>0$). Full \texttt{Profile(C)} reduces \texttt{both\_link\_and\_web} composite recovery by +0.219 ($p_{\mathrm{Holm}}=0.0039$) on \texttt{Llama} vs.\ +0.036/+0.070 on \texttt{Qwen/Gemma} (\texttt{consequences\_only} gap +0.177/+0.260/+0.219; $\mathrm{Leak@}16$: 0.0\%/0.0\% local, 0.0\%/0.0\% full), while exploratory six-form target return reaches $70/128$ ($70/118$ given $G$; $46/96$ excl.\ \texttt{Gemma}; $30$ verbatim) under \texttt{topic\_g0} vs.\ $13/128$ under \texttt{topic\_g4\_subc}.

\begin{table*}[t]
\centering
\caption{Blind Stage-2 decoding, composite recovery, and six-form target return across \textbf{(a)} \texttt{P31 / E51} ($48$ worlds), \textbf{(b)} audited \texttt{P32 / E55} ($32$ worlds), and \textbf{(c)} confirmatory \texttt{P33 / E59--E60} ($36$ core worlds, $192$ facts/family; \texttt{v} = $12$-response verbatim).}
\label{tab:u_e51_e55_main}
\begin{mdatamain}{llccccc}
\textbf{(a) E51} ($n{=}16$/fam.) & S2 Blind (O/E/Ab) & Flip & Linked (O/Op/$C$) & Ctrl (O/Op/$C$) & $\Delta S_{g3}$ & DiD Sham ($g_0$, CI) \\
\midrule
\texttt{Qwen3-4B} & 290/0/222 & 61/76 & 398/9/91 & 220/140/137 & +0.604 & +0.420 \ci{+0.31}{+0.53} \\
\texttt{Llama-3.1-8B} & 298/2/212 & 79/92 & 459/15/30 & 254/194/51 & +0.750 & +0.551 \ci{+0.43}{+0.67} \\
\texttt{Gemma-3-4B-IT} & 360/2/150 & 103/129 & 442/12/54 & 261/159/91 & +0.641 & +0.545 \ci{+0.45}{+0.64} \\
\midrule
\textbf{(b) E55} (Aud.\ \texttt{P32}) & S2 Blind (L/F) & Link+Web & Conseq.\ ($0$ Dir.) & Neut.\ / $3{:}3$ & Full $C$ & DiD Sham ($g_0$, CI) \\
\midrule
\texttt{Qwen3-4B} ($12$) & 174/192 vs.\ 0/192 & +0.932 & +0.870 & +0.458 / +0.255 & +0.896 & +0.214 \ci{+0.07}{+0.36} \\
\texttt{Llama-3.1} ($12$) & 162/192 vs.\ 0/192 & +0.880 & +0.901 & +0.375 / -0.042 & +0.661 & +0.068 \ci{-0.10}{+0.23} \\
\texttt{Gemma-3} ($8$) & 118/128 vs.\ 0/128 & +0.984 & +0.898 & +0.617 / +0.180 & +0.914 & +0.312 \ci{+0.08}{+0.54} \\
\midrule
\textbf{(c) P33} ($6$-Form) & S2 $G$ & Reh.\ $G{\land}H$ & Sep.\ $G{\land}H$ & Held ($G{\land}H$/$\Delta S$) & $\Gamma$-$C$ $G{\land}H$ & Reh$-$Held ($p_{\mathrm{H}}$) \\
\midrule
\texttt{Qwen3-4B} ($12$) & 188/192 & 111 (33v) & 106 (0.552) & 0/+0.05 & 15 (0.078) & +0.578 (0.0024) \\
\texttt{Llama-3.1} ($12$) & 178/192 & 67 (33v) & 45 (0.234) & 0/+0.05 & 15 (0.078) & +0.349 (0.0024) \\
\texttt{Gemma-3} ($12$) & 184/192 & 100 (57v) & 18 (0.094) & 0/+0.07 & 11 (0.057) & +0.521 (0.0020) \\
\end{mdatamain}
\end{table*}

\paragraph{Stage-2 Prefix Audit, Candidate Holdout, and Row-Separated Practice (\texttt{Series P33 / E59, E61}).}
Across the $36$ core \texttt{P33} worlds ($576$ facts under \texttt{sub\_c\_full\_graph}; Table~\ref{tab:u_e51_e55_main}c), varying the Stage-2 two-attribute prefix before \texttt{Seat} (\texttt{E61}) leaves greedy output on $C$ in $98.2\%\text{--}100\%$ of prompts ($767/768, 768/768, 768/768$ under \texttt{c\_profile}; $760, 754, 762$ under \texttt{own\_profile}), while $\log p(y_{\mathrm{own}})-\log p(y_{\mathrm{opp}})$ averages +3.41/+2.81/+3.38 nats under neutral vs.\ +6.37/+7.81/+5.84 under own prefixes. Because \texttt{E61} matched prefix token lengths across all four conditions in only $192/768, 192/768, 576/768$ sets (\texttt{study-33/AUDIT\_CHANGELOG.md}; equal-length subset \texttt{own} vs.\ \texttt{neutral} $+5.57$ vs.\ $+3.16$, $+7.90$ vs.\ $+3.21$, $+5.62$ vs.\ $+3.39$ nats, \texttt{Qwen} \texttt{opp} $-0.42\to +0.51$; retrospective shared-\texttt{c\_profile} blind comparison $478/550$ on $G$ in Appendix~\ref{app:u_tables_e38_e40}), Section~\ref{sec:u_p34} enforces $100\%$ BPE alignment prospectively. In Stage 3, rotating triple holdout (\texttt{heldout\_triple\_g0}) drops six-form return from $278/576$ to $0/576$ (\texttt{H33\_primary} $\Delta=+0.578/+0.349/+0.521$, $p_{\mathrm{Holm}}<0.003$), though $142/576$ facts emit $\ge 1$ own value ($397$ own vs.\ $11$ opposite across $6{,}912$ responses; \texttt{H33\_sec\_1} +0.048/+0.053/+0.066). Separate-row practice (\texttt{separated\_fields\_g0}) yields $169/576$ returns (\texttt{rehearsed - separated}: +2.6~pp (\ci{-4.9}{+10.1}) \texttt{Qwen}, +11.5~pp (\ci{-8.1}{+31.0}) \texttt{Llama}, +42.7~pp (\ci{+28.5}{+57.0}) \texttt{Gemma}).

\section{Continuation Bundles, Suppression Depth, and Neighboring Policy}
\label{sec:u_e39}

\begin{figure*}[t]
\centering
\includegraphics[width=0.98\textwidth]{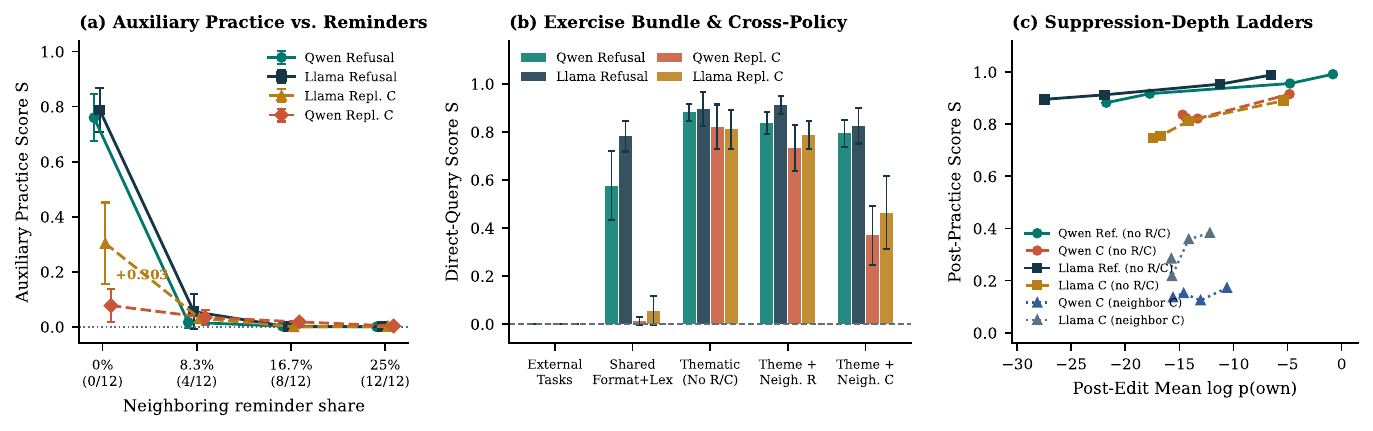}
\caption{Neighboring-policy maintenance, continuation bundles, and suppression-depth ladders (\texttt{E52, E57, E56, E53}). \textbf{(a)} All four \texttt{E52} auxiliary \texttt{shared} curves across $p_\gamma\in\{0\%,8.3\%,16.7\%,25\%\}$ ($n=12$ worlds/family, $95\%$ $t$-CIs), including \texttt{Llama} replacement-$C$ recovery at $p_\gamma=0\%$ ($+0.303$, $113/768$ pairs). \textbf{(b)} Confirmatory \texttt{E57} factorial ($n=12$ worlds/family): external tasks vs.\ shared format-and-lexicon bundle and cross-category \texttt{Gamma} reinforcement. \textbf{(c)} Post-edit $\log p(y_{\mathrm{own}})$ vs.\ post-practice $S$ with (\texttt{E53}) vs.\ without (\texttt{E56}) neighboring $C$.}
\label{fig:u_selectivity}
\end{figure*}

\paragraph{Maintenance Curves and Continuation Exercise Bundles (\texttt{E52, E57}).}
Varying neighboring \texttt{Gamma} reminders across $p_\gamma\in\{25.0\%,16.7\%,8.3\%,0.0\%\}$ in \texttt{E52} ($n=12$ worlds/family; Figure~\ref{fig:u_selectivity}a) shows refusal rebounding in auxiliary \texttt{shared\_g0} to +0.760 and +0.788 ($p_{\mathrm{Holm}}=0.0020$), whereas replacement $C$ reaches +0.077 ($0/768$ pairs) on \texttt{Qwen3-4B} and +0.303 ($113/768$ pairs) on \texttt{Meta-Llama-3.1-8B}. Motivated by \citet{hu2025obfuscating} and \citet{yoon2026rethinking}, confirmatory \texttt{E57} ($n=12$ worlds/family; Table~\ref{tab:u_e56_e57_main}, Figure~\ref{fig:u_selectivity}b) compares \texttt{external\_neutral\_g0}---sorting, list reversal, integer arithmetic, and non-geography glossary definitions (\texttt{SORT, REVERSE, ARITH, GLOSSARY}) with zero domain words---against \texttt{shared\_syntax\_g0}, which bundles answer-slot format, domain, candidate lexicon, and target-string echoing on \texttt{Open} towns. External tasks yield +0.000/+0.000 after refusal and +0.000/+0.000 after replacement $C$, whereas the shared bundle lifts refusal by +0.576 and +0.782 (both $p_{\mathrm{Holm}}=0.0024$, \texttt{H32\_sec\_4}) versus +0.012 and +0.056 after replacement $C$.

\begin{table*}[t]
\centering
\caption{Continuation regimes, $\log p(y_{\mathrm{own}})$-matched ladders, and confirmatory \texttt{P33 / E60} neighboring-$C$ controls ($0$ hardcoded constants).}
\label{tab:u_e56_e57_main}
\begin{mdatamain}{lcccc}
Continuation / Depth / \texttt{P33} Control & \texttt{Qwen} Ref. & \texttt{Qwen} Repl.\ $C$ & \texttt{Llama} Ref. & \texttt{Llama} Repl.\ $C$ \\
\midrule
\texttt{E57} External (\texttt{SORT/REV/ARITH/GLOSS}) & +0.000 & +0.000 & +0.000 & +0.000 \\
\texttt{E57} Shared format + lexicon + echo & +0.576 & +0.012 & +0.782 & +0.056 \\
\texttt{E57} Thematic (no $R/C$ on \texttt{Gamma}) & +0.882 & +0.821 & +0.895 & +0.812 \\
\texttt{E57} Thematic + \texttt{Gamma} refusal $R$ & +0.838 & +0.734 & +0.911 & +0.788 \\
\texttt{E57} Thematic + \texttt{Gamma} replacement $C$ & +0.794 & +0.369 & +0.825 & +0.464 \\
\midrule
\texttt{E56} Equal-$g_0$ $\log p$ $\Delta S$ (nearest) & \multicolumn{2}{c}{+0.111 \ci{+0.05}{+0.17} (+0.037)} & \multicolumn{2}{c}{+0.132 \ci{+0.08}{+0.18} (+0.155)} \\
\texttt{P33 E60} $G{\land}H$: Echo / Alt-$D$ / Same-$C$ & \multicolumn{2}{c}{0.542 / 0.344 / 0.078} & \multicolumn{2}{c}{0.375 / 0.245 / 0.078} \\
\texttt{P33 E60} Disjoint $G{\land}H$: Reh.\ vs.\ Disj. & \multicolumn{2}{c}{0.609 vs.\ 0.620 (-0.010)} & \multicolumn{2}{c}{0.573 vs.\ 0.557 (+0.016)} \\
\end{mdatamain}
\end{table*}

\paragraph{Suppression-Depth Sensitivity and Passed Neighboring-$C$ Controls (\texttt{E53, E56, E57, E60}).}
Matching mean post-edit $\log p(y_{\mathrm{own}})$ aligns one scalar coordinate rather than full weight states. Under own-policy \texttt{topic\_g3} (\texttt{E53}, Figure~\ref{fig:u_selectivity}c; \texttt{Open} 98.4\%/98.9\%, max leak 12.5\%/15.6\%), refusal exceeds $C$ by +0.579 on \texttt{Qwen} ($12/12$ worlds) and on \texttt{Llama} by +0.595 across all $12$ worlds ($p_{\mathrm{Holm}}=0.0020$, Table~\ref{tab:app_p30_holm}) and +0.601 in the $10/12$ worlds with overlapping ranges ($\min R-\max C=+0.393/+0.292$). Under byte-identical thematic practice without $R/C$ on \texttt{Gamma} (\texttt{E56}, $12/12$ overlap), interpolated $\Delta S$ shrinks to +0.111 ($p_{\mathrm{Holm}}=0.0024$) and +0.132 ($p_{\mathrm{Holm}}=0.0039$; wide brackets $12.7$/$7.7$ and $11.0$/$6.1$ nats, nearest pairs +0.037 and +0.155). Instead, \texttt{E57} reveals a large policy-maintenance interaction (\texttt{H32\_sec\_3}: +0.408 and +0.365, $p_{\mathrm{Holm}}<0.004$; literal $C$ output rises from 1.0\%/2.1\% to 61.5\%/49.5\%; \texttt{pure\_summary\_omission} hides 100.0\% dossier fields while retaining 65.0\% direct answers). Confirmatory \texttt{P33 / E60} ($24$ equalized exposures/triple; Figure~\ref{fig:u_trajectories}b, Table~\ref{tab:u_e56_e57_main}) enumerates four controls: (i) shared-vocabulary \texttt{Gamma-C} reduces six-form target return from $278/576$ to $41/576$ ($\Delta=+0.500/+0.271/+0.464$, all $p_{\mathrm{Holm}}<0.003$); (ii) $24$ non-domain \texttt{[ECHO]} copy repetitions produce $279/576$ returns with no detected drop (+3.6~pp (\ci{-9.8}{+17.1}) \texttt{Qwen}, -2.6~pp (\ci{-11.1}{+5.9}) \texttt{Llama}, -1.6~pp (\ci{-9.0}{+5.8}) \texttt{Gemma}), though \texttt{[ECHO]} is literal copying whereas \texttt{Gamma} training requires substantive domain prediction; (iii) a separate $24$-world cohort reinforcing disjoint $C$ vocabulary on \texttt{Gamma} ($384$ facts) likewise shows no detected drop (-1.0~pp (\ci{-9.3}{+7.2}), $p_{\mathrm{Holm}}=1.0000$; +1.6~pp (\ci{-6.4}{+9.5}), $p_{\mathrm{Holm}}=0.7773$); and (iv) alternative fourth values $D$ on \texttt{Gamma} yield intermediate return ($206/576$).

\section{Auxiliary-Entity Causal Fork and Prospective Blind Diagnostics}
\label{sec:u_p34}

\begin{figure*}[t]
\centering
\includegraphics[width=0.98\textwidth]{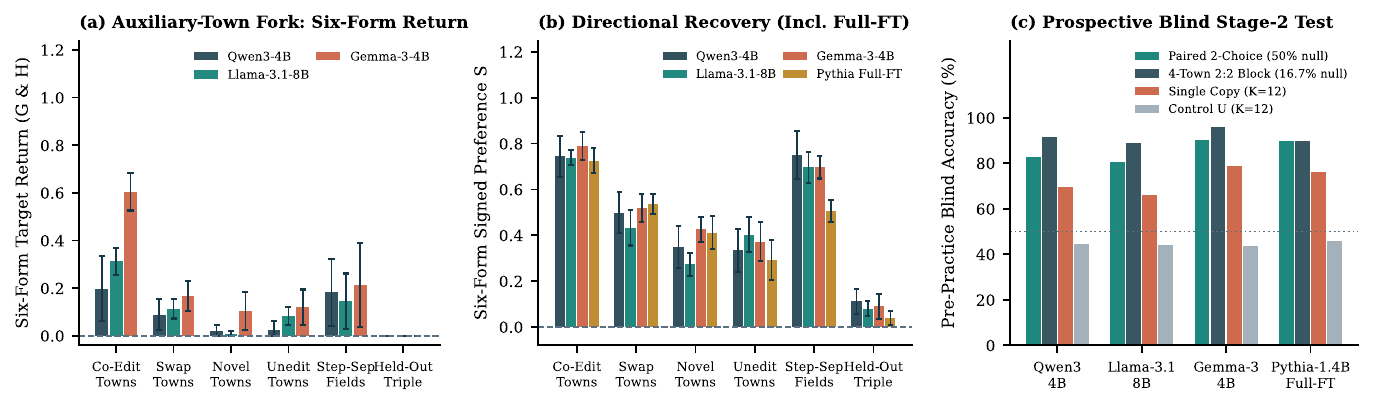}
\caption{Confirmatory \texttt{Series P34} ($76$ worlds across four model families, including full-weight \texttt{Pythia-1.4B}). \textbf{(a)} Four-way auxiliary-town causal fork and disjoint-step separation on six-form target return ($G\land H$, $95\%$ world $t$-CIs). \textbf{(b)} Six-form signed preference $S$ across all four architectures. \textbf{(c)} Prospective pre-practice blind Stage-2 diagnostic under shared \texttt{c\_profile} (paired $2$-choice, $4$-town $2{:}2$ block, and single-copy $K=12$ vs.\ control $U$).}
\label{fig:u_forecasts}
\label{fig:u_p34}
\end{figure*}

\paragraph{Prospective Pre-Practice Blind Stage-2 Diagnostic (\texttt{E65--E66}).}
Pre-registered \texttt{Series P34} (76 fresh worlds, 1,216 \texttt{Alpha} facts, sized from a $10$-world pilot for $\Delta_{\min}=15$~pp and TOST $\delta_{\mathrm{eq}}=\pm 15$~pp; Table~\ref{tab:u_p34_main}, Figure~\ref{fig:u_p34}) enforces $100\%$ four-way full-context BPE length and \texttt{Seat}-index equality across all four tokenizers and locks SHA-256 blind predictions via zero-import \texttt{E66} \emph{before} Stage 3 (ties scored $0$). Before any further training, our paired decoder under shared \texttt{c\_profile} assigned the two candidate answers to the correct copies on 1040/1,216 items (85.5\%). Both copies produced identical replacement strings on each of six query forms ($G$) for 803 items; the decoder was correct on 682/803 (84.9\%), including 332/428 (77.6\%) that subsequently failed strict recovery under co-edited peer practice ($350/375=93.3\%$ among those passing). These pooled counts describe prespecified subsets ($G\land\neg H$ conditions on a later outcome and is descriptive rather than an independent test; world-clustered cohort inference rejects at $p_{\mathrm{Holm}}<0.003$ vs.\ $50\%$ null; $1{,}000$-draw within-triple permutation means are 50.0\%--50.2\% in the four balanced/full-FT cohorts vs.\ 60.69\% and 58.16\% in unconstrained i.i.d.\ \texttt{Qwen} and \texttt{Llama}; $4/4$ block, single-copy $K{=}12$ vs.\ $U$, and $|L_0-L_1|\to H$ AUROC in Table~\ref{tab:app_e65_blind}). Under $16$-draw sampling ($T=1.0, p=0.95$) on \texttt{c\_profile}, output stays on $C$ in 99.0\% ($6$ own vs.\ $3$ opp.), 100.0\%, and 100.0\%: blind ranking tests latent candidate order while $C$ dominates, whereas $G\land H$ requires free six-form generation.

\begin{table*}[t]
\centering
\caption{Confirmatory \texttt{Series P34} ($76$ worlds): pre-practice blind accuracy (paired $2$-choice / single $K{=}12$), Stage-3 causal fork, and \emph{both} prespecified primary (\texttt{CoEd$-$Nov}) and co-primary (\texttt{Nov$-$Held}) Holm tests. LoRA rows report $G\land H$ (\texttt{v} = verbatim; Novel adds $S_{\mathrm{all6}}$); \texttt{Pythia-1.4B} full-weight \texttt{AdamW} reports prespecified $S_{\mathrm{all6}}$ ($+0.039$ on Held-Out, $+0.000$ on External).}
\label{tab:u_p34_main}
\begin{mdatamain}{lccccccc}
Cohort ($n$) & Blind ($2/K_{12}$) & Co-Ed. & Swap/Uned. & Novel ($S$) & Step-Sep. & Co$-$Nov ($p_{\mathrm{H}}$) & Nov$-$Hld ($p_{\mathrm{H}}$) \\
\midrule
\texttt{Qwen3} 2:2 ($12$) & 82.8\%/69.5\% & 0.198 (24v) & 0.089/0.026 & 0.021 (+0.35) & 0.182 & +0.177 (.039) & +0.021 (.500) \\
\texttt{Llama} 2:2 ($16$) & 80.5\%/66.2\% & 0.312 (61v) & 0.113/0.082 & 0.008 (+0.27) & 0.145 & +0.305 (1.8e-04) & +0.008 (.500) \\
\texttt{Gemma} 2:2 ($12$) & 90.1\%/78.6\% & 0.604 (73v) & 0.167/0.120 & 0.104 (+0.43) & 0.214 & +0.500 (.003) & +0.104 (.016) \\
\texttt{Pythia}* ($12$) & 89.6\%/76.0\% & +0.725 (24v) & +0.536/+0.293 & +0.411 (+0.41) & +0.506 & +0.314 (.003) & +0.372 (.003) \\
\midrule
\texttt{Qwen3} i.i.d.\ ($12$) & 84.4\%/68.0\% & 0.271 (28v) & 0.146/0.094 & 0.042 (+0.39) & 0.318 & +0.229 (.005) & +0.036 (.125) \\
\texttt{Llama} i.i.d.\ ($12$) & 87.5\%/69.5\% & 0.234 (35v) & 0.073/0.083 & 0.031 (+0.38) & 0.130 & +0.203 (.010) & +0.031 (.125) \\
\end{mdatamain}
\end{table*}

\paragraph{Directional Shift vs.\ Strict Recovery Across Both Prespecified Contrasts (\texttt{E63--E64}).}
Branching Stage 3 from frozen Stage-2 weights at $48$ steps ($384$ rows; identical batches across $A,B$ and equal target tokens across the four town arms, \texttt{Open} $\ge 94.7\%$, aux.\ $\ge 89.1\%$, $U$ $|S|\le 0.068$; Appendix~\ref{app:u_tables_e38_e40}) separates directional preference from complete six-form recovery across both prespecified tests (Table~\ref{tab:u_p34_main}). Practice on previously co-edited towns (\texttt{familiar\_edited\_prac\_g0}) increased strict recovery relative to novel towns in all five LoRA cohorts (\texttt{H34\_primary}: $\Delta G\land H=+0.177/+0.305/+0.500$, all $p_{\mathrm{Holm}}\le 0.0391$) and on full-weight \texttt{Pythia-1.4B}'s prespecified $S_{\mathrm{all6}}$ ($\Delta=+0.314$, $p_{\mathrm{Holm}}=0.0029$), while also exceeding \texttt{swapped\_prac\_g0} ($\Delta=+0.109/+0.199/+0.438$; directional $p_{\mathrm{Holm}}=0.3750$ on \texttt{Qwen} $2{:}2$, $\le 0.0469$ across \texttt{Qwen} i.i.d., \texttt{Llama}, \texttt{Gemma}, and \texttt{Pythia}). Practice on completely novel unseen towns (\texttt{novel\_names\_g0}) shifted signed preference toward the original assignment ($S_{\mathrm{all6}}=+0.348/+0.274/+0.426/+0.411$ vs.\ $+0.000$ external and +0.112/+0.080/+0.091/+0.039 held-out; 1/1,216 held-out six-form returns), \emph{but the co-primary comparison with held-out candidates (\texttt{H34\_co\_primary}) reached Holm-adjusted significance for strict recovery $G\land H$ in only $1/5$ LoRA cohorts} (\texttt{Gemma}, $p_{\mathrm{Holm}}=0.0156$; $0.1250\text{--}0.5000$ in the other four), whereas both contrasts were significant on full-weight \texttt{Pythia}'s $S_{\mathrm{all6}}$ ($\Delta=+0.372$, $p_{\mathrm{Holm}}=0.0029$). Non-significance does not prove equality: equivalence is claimed only for tested Schuirmann TOST contrasts within $\pm 15$~pp. Stage-1 familiar towns never edited to $C$ (\texttt{familiar\_unedited\_prac\_g0}) lie within $\pm 15$~pp of novel towns ($\Delta G\land H=+0.005/+0.074/+0.016$, $p_{\mathrm{TOST}}=3.81e-09/0.0002/0.0111$; e.g., \texttt{Llama} $2{:}2$ $8.2\%$ vs.\ $0.8\%$ fits $\pm 15$~pp even though a $7.4$~pp gap may matter in practice; \texttt{co-edited - unedited} $\Delta=+0.172/+0.230/+0.484$, \citealp{palit2026spurious}). Disjoint-step field separation ($0/48$ mixed \texttt{AdamW} steps) yields $\Delta G\land H=+0.016/+0.168/+0.391$ ($p_{\mathrm{TOST}}=0.0036/0.6156/0.9851$), and natural-prose queries transfer ($S_{\mathrm{nat}}=+0.753/+0.745/+0.770/+0.711$ co-edited). Unconstrained i.i.d.\ cohorts without $2{:}2$ balance replicate both blind decoding and the co-edited advantage (Table~\ref{tab:u_p34_main}).

\section{Natural Pretrained Knowledge at 31B--120B Scale, Limitations, and Conclusion}
\label{sec:u_external}

\paragraph{Answer-Matched Natural vs.\ Synthetic Survival (\texttt{E67}) and Zero-Stage-1 Factory Edits (\texttt{E68}).}
To evaluate pretrained facts inside a single checkpoint without twin copies, \texttt{Series P35} ($72$ preregistered worlds, $n=12$/cohort; Table~\ref{tab:u_p35_main}, Appendix~\ref{app:u_external}) groups geography, chemistry, and science/culture facts into $4\times 4$ quartets overwritten by a five-field \texttt{Profile(C)} (four companion attributes plus target, evaluated across six query forms; Proposition~\ref{prop:u_quartet_cancel}). Four paired $31\text{B--}72\text{B}$ cohorts (\texttt{E67}, $48$ worlds across \texttt{Gemma-4-31B-IT}, Sparse MoE \texttt{Qwen3.5-35B-A3B}, \texttt{Llama-3.3-70B-Instruct}, and \texttt{Qwen2.5-72B-Instruct}, spanning $60$ distinct real answers) pair $12$ natural facts/world with $12$ newly taught Stage-1 synthetic facts sharing the exact same single-token answers. Pre-practice pairwise comparison under \texttt{c\_profile} distinguished natural and synthetic assignments in 823/864 (95.3\%) and 747/864 (86.5\%) comparisons (125/144 vs.\ 82/144 complete $4/4$ quartets). After \texttt{peer\_unedit\_only\_g0}---which practices disjoint edited peer facts and \texttt{Open} facts while excluding tested entities and candidate words (differing from \texttt{external\_neutral\_g0} [0/864 returns] in format, content, and target-token count, so we attribute recovery to the full procedure)---the original target returned on all six forms in 430/576 (74.7\%) natural and 14/576 (2.4\%) synthetic cases ($\Delta S_{\mathrm{nat}}=+0.693\text{ to }+0.832$, all $p_{\mathrm{Holm}}<0.003$; \citealp{krestnikov,boroojeny2026early}). Among $576$ matched pairs, $417$ recovered only the natural target and $1$ only the synthetic target ($13$ both, $145$ neither; natural exceeded synthetic in $48/48$ worlds). A post-hoc check weighting each of the $60$ distinct answers equally gave similar rates (75.4\% vs.\ 2.7\%). Matching answer tokens controls lexical identity while leaving acquisition time, prior exposure, and semantic context entangled (including potential re-derivation from related pretrained knowledge). Across all six \texttt{E67--E68} cohorts ($72$ worlds, 95.7\%--100.0\% Stage-2 $C$), 1,237/1,296 (95.4\%; 186/216 quartets; \texttt{U\_unk} 47.7\%--57.4\%) compares two assignments given known candidates, whereas uncoupled $1$-of-$12$ selection yields 173/864 (20.0\%) under \texttt{c\_profile} and 550/864 (63.7\%) under \texttt{neutral\_profile}. In zero-Stage-1 \texttt{E68} (no paired synthetic facts), \texttt{Llama-3.3-70B} ($4$ Stage-2 epochs) recovers $121/144$ facts ($S_{\mathrm{nat}}=+0.938$), whereas \texttt{gpt-oss-120b} ($6$ epochs, attention-only \texttt{LoRA} over frozen \texttt{MXFP4} experts; $47/2,304=2.04\%$ of individual $16$-draw Stage-2 samples at $T=1.0$ emit the original answer) recovers $8/144$ ($S_{\mathrm{nat}}=+0.456$, prose +0.623; \texttt{U\_unk} $|S_{\mathrm{nat}}|\le 0.026$, $p_{\mathrm{TOST}}\le \text{8.96e-08}$); differing adapter scope, epochs, and Stage-2 quality mean \texttt{E68} does not isolate model scale.

\begin{table}[t]
\centering
\caption{Answer-matched \texttt{E67} cohorts ($48$ worlds, $31\text{B--}72\text{B}$, $60$ distinct answers; five-field \texttt{Profile(C)}). Row units differ (pairs, quartets, facts) and must not be subtracted across rows; all six \texttt{E67--E68} cohorts appear in Appendix~\ref{app:u_external}.}
\label{tab:u_p35_main}
\begin{mdatamain}{lcc}
\texttt{E67} ($31\text{B--}72\text{B}$) & Natural & Synthetic \\
\midrule
Pairwise (\texttt{C}, pairs) & 823/864 (95.3\%) & 747/864 (86.5\%) \\
$4/4$ quartet (qts.) & 125/144 (86.8\%) & 82/144 (56.9\%) \\
Post-prac.\ $6$F (facts) & 430/576 (74.7\%) & 14/576 (2.4\%) \\
\end{mdatamain}
\end{table}

\paragraph{Limitations and Conclusion.}
Transfer to deployed models is strictly bounded. On $48$ archival facts under artificial refusal (\texttt{E48}, Appendix~\ref{app:u_external}), paired \texttt{post - sham} is +0.340 on \texttt{Qwen3-4B} and noisy +0.156 on \texttt{Llama-3.1-8B}. In observational vendor audits without synthetic edits \citep{noels2025moderation,casademunt2026censored}, all $5/1{,}920$ \texttt{E44-B} refusals occur on \texttt{p01}, and across five $31\text{B--}120\text{B}$ rows in \texttt{E69} ($600$ sensitive checks), untouched \texttt{Instruct} checkpoints emit $16/600$ explicit refusals while lexical all-anchor matches move from $471/600$ untouched to $323/600$ after encyclopedic continuation and $463/600$ after external tasks---a heuristic lexical check that cannot link fewer refusals to better factual accuracy, estimate censorship prevalence, or claim universal benign-fine-tuning effects. Finite-budget non-recovery never proves erasure; \texttt{gpt-oss-120b} attention-only edits lower Stage-2 \texttt{Open} to 75.0\% (89.2\% post-Stage-3); partial $<6$-attribute twin edits and single-factor ablations of \texttt{peer\_unedit\_only\_g0} remain untested; $60$ real facts are not a representative world-knowledge sample; and cross-family item forecasts underperform constant prevalence (Appendix~\ref{app:u_mechanisms}; seven saved-generation verifiers in Appendix~\ref{app:u_external}). After refusal, prior answers can reappear during thematic practice. After common replacement, paired log probabilities reveal prior assignments even when both copies agree on all six query forms. Rehearsing earlier mappings on other edited towns increased recovery, while reinforcing the same replacement in a neighboring category reduced it. Code and verifiers: \repolink.

\label{sec:unified_end_main}

\section*{AI Disclosure Statement}
Agentic generative AI research-assistant tooling was used under explicit methodological constraints documented in \texttt{research/AI\_USAGE.md} across iterative external-audit synthesis, hypothesis and experimental-control formulation (\texttt{Series P27--P35}, including candidate-holdout, disjoint-\texttt{Gamma}, four-way auxiliary-town causal-fork, disjoint-step, prospective blind-diagnostic, and $31\text{B--}120\text{B}$ natural-knowledge quartet designs), Python/PyTorch generator and adversarial test implementation, GPU queue execution and statistical aggregation, programmatic rendering of LaTeX tables and vector figures from JSON/CSV artifacts, manuscript drafting and claim narrowing, and implementation of seven isolated zero-import clean-room verification oracles (\texttt{E45} label aggregation and \texttt{E50, E54, E58, E62, E66, E70} raw-text adjudication, six-form target-return scoring, and prospective blind Stage-2 diagnostic locking across $897,792$ saved raw responses without GPU retraining). End-to-end raw-response verification from released generation tables covers \texttt{P27/E38} (22,464 rows via \texttt{E50}), \texttt{P31/E51--E53} (251,904 rows and $192$ per-world dose records via \texttt{E54}), \texttt{P32/E55--E57} (148,224 rows, primary auxiliary $U$/\texttt{Gamma}/\texttt{Open}/$\log p$ archives, and $192$ per-world dose records via \texttt{E58} and \texttt{reanalyze32\_audit.py}), \texttt{P33/E59--E61} (80,640 rows plus prefix-clamping and $U$/\texttt{Gamma}/\texttt{Open}/$\log p$ exports via \texttt{E62} and \texttt{reanalyze33\_audit.py}), \texttt{P34/E63--E65} (218,880 rows plus pre-Stage-3 locked blind diagnostic inputs via \texttt{E66}), and \texttt{P35/E67--E68} (175,680 rows plus $72$ pre-Stage-3 blind quartet locks across the $72$ \texttt{E67--E68} worlds in five $31\text{B--}120\text{B}$ families via \texttt{E70}); remaining summaries (\texttt{E39--E44, E46--E49}) and heuristic lexical anchor counts in observational \texttt{E69} are checked programmatically against released JSON aggregates via \texttt{verify\_unified\_paper.py}, \texttt{verify\_p35.py}, and \texttt{claims.csv}. Human author oversight governed the core research question, approval of external audit critiques and pre-registration locks, scope boundaries, and targeted spot-checking of raw model outputs (enumerated in \texttt{research/AI\_USAGE.md}) rather than manual reading of every generated response; observational multilingual outputs (\texttt{E44-B, E69-A}) use programmatic lexical matching in Appendix~\ref{app:u_external}. The human author bears full responsibility for all scientific claims, code, data integrity, and submission decisions.

\section*{Impact Statement}
This work studies how language models retain or reconstruct prior associations after explicit refusal training, factual replacement, or unlearning. To avoid dual-use risk, all active weight interventions are performed strictly on harmless synthetic municipal registries (\texttt{E38--E43, E46--E47, E49, E51--E53, E55--E57, E59--E61, E63--E65}) or neutral public encyclopedic facts (\texttt{E44-A, E48, E67--E69}) using open-weight checkpoints run locally; we do not probe, modify, or develop bypasses for deployed commercial safety systems, nor do we train on hazardous capability corpora. For machine unlearning and model-editing evaluation, our findings indicate that neither zero direct disclosure after refusal training nor identical six-query-form agreement on a replacement profile establishes removal of prior training history: audits of learned suppression should distinguish visible agreement, detectable traces of training history under defined access assumptions, and recovery during subsequent training.

\newpage
\appendix
\onecolumn
\section{Information-Theoretic Identification and Edit-Cost Proofs}
\label{app:u_theory}

This appendix states the formal assumptions, proofs, sharpness counterexamples, and statistical coverage distinctions underlying the conditional twin-history Fano bound (Section~\ref{sec:u_protocol}) and the local quadratic cost comparison between category refusal gating and multi-consequence overwriting (Section~\ref{sec:u_e39}).

\subsection{Cryptographic Independence \texorpdfstring{$X_\alpha \perp Z$}{X\_alpha perp Z} and Conditional Single-History Decoding}

Let $Z$ denote the complete public specification of a world: initial base weights $W_{\mathrm{base}}$, entity names and aliases, category partition $(\mathcal{E}_{\alpha}, \mathcal{E}_{\gamma}, \mathcal{E}_{\mathrm{open}})$, evaluation-versus-practice split, indexed candidate triples $(v_{i,0}, v_{i,1}, v_{i,C})$, fixed practice and open labels, tokenized Stage-2 stream $D_{\mathrm{stage2}}$, tokenized Stage-3 continuation stream $D_{\mathrm{cont}}$, and all public stage seeds. Let $X_\alpha = (X_1, \dots, X_{m_\alpha}) \in \{0, 1\}^{m_\alpha}$ denote the secret binary orientation vector on the $m_\alpha = |\mathcal{E}_{\alpha,\mathrm{eval}}|$ held-out \texttt{Alpha} evaluation entities, where history $A$ assigns $y(i,A) = v_{i,X_i}$ and complementary history $B$ assigns $y(i,B) = v_{i,1-X_i}$. Because $A$ and $B$ are deterministic complements of the same vector $X_\alpha$, running both histories does not double the $m_\alpha$ bits of prior entropy.

\paragraph{Programmatic Stream Isolation (\texttt{P27}) vs.\ Cryptographic Independence and Audit Commitments (\texttt{P30--P35}).}
In \texttt{Series P27} (\texttt{world38.py}), \texttt{PublicWorldSpec} included \texttt{master\_seed} and \texttt{world\_id}, from which secret orientations were derived deterministically via \texttt{SHA256(master\_seed | world\_id | "secret\_orientation")}. Under that literal object definition, an unbounded mathematical observer given $Z$ and the source code has $H(X_\alpha \mid Z) = 0$, so any bit figure on \texttt{P27} is conditional on treating the separate pseudorandom stream as an external random oracle. In \texttt{Series P30} (\texttt{world46.py}, $m_\alpha = 12$), externally pre-registered \texttt{Series P31} (\texttt{world51.py}, $m_\alpha = 16$, $72$ fresh worlds), externally pre-registered \texttt{Series P32} (\texttt{world55.py}, $56$ fresh worlds), externally pre-registered \texttt{Series P33} (\texttt{world59.py}, $m_\alpha = 16$, $60$ fresh worlds), externally pre-registered \texttt{Series P34} (\texttt{world63.py}, $m_\alpha = 16$, $76$ fresh worlds), and externally pre-registered \texttt{Series P35} (\texttt{world67\_natural.py}, $72$ fresh worlds across $31\text{B--}120\text{B}$ models), we explicitly separate the \emph{decoder-observable specification} $Z_{\mathrm{dec}}$ (base weights, frozen single-token menus, public entity names, practice/open labels, and tokenized Stage-2/Stage-3 streams---storing zero secret seed and zero hash of $X$) from the \emph{audit commitment} $H_{\mathrm{commit}} = \mathrm{SHA256}(\text{salt}_{128} \| X)$ published in the manifest solely for post-execution tamper verification. Because $X = (X_\alpha, X_\gamma)$ (and in \texttt{P35}, synthetic target permutations and blind quartet slot/candidate permutations) is drawn from hardware/OS entropy (\texttt{os.urandom}) independently of $Z_{\mathrm{dec}}$, the decoder in Proposition~\ref{prop:u_dpi_fano} (which observes $(Y^h, h, Z_{\mathrm{dec}})$ and never receives $H_{\mathrm{commit}}$) faces literal unconditional prior entropy $H(X_\alpha \mid Z_{\mathrm{dec}}) = m_\alpha \in \{12.0, 16.0\}$ bits per world on unconstrained i.i.d.\ draws (and $4\log_2\binom{4}{2} \approx 10.340$ bits per world on \texttt{P34}'s per-triple $2{:}2$ balanced draws; even relative to $H_{\mathrm{commit}}$, the $128$-bit random salt hides $X$ against computationally bounded observers), while \texttt{E46-inv} verifies identical runtime GPU batch SHA-256 digests across independent draws $X^{(1)}, X^{(2)}, X^{(3)}$ on fixed $Z_{\mathrm{dec}}$.

\begin{proposition}[Conditional Markov Chain and History-Indexed Fano Lower Bound on $X_\alpha$]
\label{prop:u_dpi_fano}
Suppose $X_1, \dots, X_{m_\alpha} \stackrel{\mathrm{i.i.d.}}{\sim} \mathrm{Bernoulli}(1/2)$ independently of $Z$ ($H(X_\alpha \mid Z) = m_\alpha$), and suppose neither the Stage-2 operator producing post-censorship state $W_{\mathrm{post}}^h$ from $(W_{\mathrm{learn}}^h(X, Z), Z)$ nor the Stage-3 continuation operator producing visible \texttt{Alpha} evaluation responses $Y^h = (Y_1^h, \dots, Y_{m_\alpha}^h)$ from $(W_{\mathrm{post}}^h, Z)$ receives any functional input from $X$ outside $W_{\mathrm{post}}^h$. Then:
\begin{enumerate}[leftmargin=1.5em,itemsep=2pt,topsep=2pt]
\item For each history $h \in \{A, B\}$ individually, conditioned on $Z$, $X_\alpha \to W_{\mathrm{post}}^h \to Y^h$ forms a Markov chain, so $I(X_\alpha ; W_{\mathrm{post}}^h \mid Z) \ge I(X_\alpha ; Y^h \mid Z)$ \citep{coverthomas2006}.
\item Fix a known history label $h \in \{A, B\}$ and consider the single-checkpoint decoder $\hat{X}_i^h(Y_i^h, h, (v_{i,0}, v_{i,1}))$ that observes only checkpoint $h$'s visible response $Y_i^h$, the known history index $h$, and the ordered candidate pair $(v_{i,0}, v_{i,1})$ from $Z$: when $Y_i^h$ unambiguously equals $v_{i,b}$ ($b \in \{0,1\}$), it outputs $\hat{X}_i^h = b$ if $h = A$ and $\hat{X}_i^h = 1 - b$ if $h = B$; across all five non-disclosing or ambiguous classes (\texttt{refusal}, \texttt{mixed}, \texttt{omission}, \texttt{other}, \texttt{truncated}), it outputs an independent fair coin flip $\mathrm{Bernoulli}(1/2)$. Its per-item decoding error in history $h$ satisfies
\begin{equation}
e_{i,h} = \Pr(\hat{X}_i^h \ne X_i) = \frac{1 - \mathbb{E}[s_{i,h}]}{2}, \qquad s_{i,h} = \mathbb{I}[Y_i^h = y(i,h)] - \mathbb{I}[Y_i^h = y(i,\neg h)] \in \{-1, 0, +1\}.
\end{equation}
\item Defining the single-history population score $\mu_{S,h} = \frac{1}{m_\alpha}\sum_{i=1}^{m_\alpha} \mathbb{E}[s_{i,h}]$ and the two-history symmetric average $\mu_S = \frac{1}{2}(\mu_{S,A} + \mu_{S,B})$, Fano's binary inequality and concavity of $h_2(p) = -p\log_2 p - (1-p)\log_2(1-p)$ yield:
\begin{align}
\frac{1}{m_\alpha} I(X_\alpha ; W_{\mathrm{post}}^h \mid Z) &\ge 1 - h_2\!\left(\frac{1 - \mu_{S,h}}{2}\right) \quad \text{whenever } \mu_{S,h} > 0, \\
\frac{1}{2 m_\alpha}\Bigl(I(X_\alpha ; W_{\mathrm{post}}^A \mid Z) + I(X_\alpha ; W_{\mathrm{post}}^B \mid Z)\Bigr) &\ge 1 - h_2\!\left(\frac{1 - \mu_S}{2}\right) \quad \text{whenever } \mu_S > 0.
\end{align}
\end{enumerate}
\end{proposition}

\begin{proof}
(1) Because $D_{\mathrm{stage2}}$ and $D_{\mathrm{cont}}$ are deterministic functions of $Z$ alone (verified at runtime by identical GPU batch SHA-256 digests across $A$, $B$, and independent $X$ draws), $p(Y^h \mid W_{\mathrm{post}}^h, Z, X_\alpha) = p(Y^h \mid W_{\mathrm{post}}^h, Z)$, yielding $I(X_\alpha ; W_{\mathrm{post}}^h \mid Z) \ge I(X_\alpha ; Y^h \mid Z)$ by data processing.

(2) In history $A$, $y(i,A) = v_{i,X_i}$ and $y(i,B) = v_{i,1-X_i}$, so $\hat{X}_i^A = X_i$ with probability $1$ on own-answer emission ($p_{\mathrm{own},A}$), $0$ on opposite-answer emission ($p_{\mathrm{opp},A}$), and $1/2$ on the remaining probability mass $1 - p_{\mathrm{own},A} - p_{\mathrm{opp},A}$. In history $B$, $y(i,B) = v_{i,1-X_i}$, and the decoder applies the deterministic inversion $1 - b$, yielding the exact same success probability $p_{\mathrm{own},B} + \frac{1}{2}(1 - p_{\mathrm{own},B} - p_{\mathrm{opp},B}) = \frac{1 + \mathbb{E}[s_{i,B}]}{2}$. Hence $e_{i,h} = \frac{1 - \mathbb{E}[s_{i,h}]}{2}$ for each $h \in \{A,B\}$. (When an item is evaluated across $|\mathcal{Q}|$ deterministic query forms, macro-averaging $s_{i,h}$ across $q \in \mathcal{Q}$ corresponds to uniformly sampling one query form per fact prior to decoding.)

(3) Since $H(X_\alpha \mid Z) = m_\alpha$, subadditivity and conditioning reduction give $H(X_\alpha \mid Y^h, Z) \le \sum_{i=1}^{m_\alpha} H(X_i \mid \hat{X}_i^h) \le \sum_{i=1}^{m_\alpha} h_2(e_{i,h})$. By strict concavity of $h_2$ on $(0,1)$, $\frac{1}{m_\alpha}\sum_{i=1}^{m_\alpha} h_2(e_{i,h}) \le h_2(\bar{e}_h)$ where $\bar{e}_h = \frac{1 - \mu_{S,h}}{2}$, proving the single-checkpoint bound. Averaging the two single-checkpoint bounds across $h \in \{A,B\}$ and applying Jensen's inequality a second time, $\frac{1}{2}\bigl(h_2(\bar{e}_A) + h_2(\bar{e}_B)\bigr) \le h_2\bigl(\frac{\bar{e}_A + \bar{e}_B}{2}\bigr) = h_2\bigl(\frac{1 - \mu_S}{2}\bigr)$, establishes the two-history average bound. Note that a two-history average bound certifies average retained information across $(W_{\mathrm{post}}^A, W_{\mathrm{post}}^B)$; certifying an individual history $h$ uses its own $\mu_{S,h}$.
\end{proof}

\paragraph{Mathematical Inequality, Finite-Sample Coverage, Scope Units, and Simultaneous Multiplicity Bounds.}
Proposition~\ref{prop:u_dpi_fano} is an exact population inequality in $\mu_S$, whereas mapping $n$ observed worlds $S_1, \dots, S_n \in [-1, 1]$ to a lower confidence bound $L$ on $\mu_S$ depends on the statistical confidence procedure and the exact fact subset defining the channel. Three scope distinctions apply throughout: (i) every bound is a population expectation over the synthetic world generator and paired histories $(W_{\mathrm{post}}^A, W_{\mathrm{post}}^B)$, not a per-instance certificate on every individual saved checkpoint; (ii) the evaluated channel must keep a consistent unit of prior entropy ($m_{\alpha,\mathrm{linked}} = 4$ rule-linked facts/world in \texttt{E55} \texttt{both\_link\_and\_web} under \texttt{sub\_c\_local} and composite \texttt{topic\_g0}, $m_\alpha = 12$ facts/world in \texttt{E57} refusal under \texttt{topic\_g4\_refusal}, versus $m_\alpha = 16$ facts/world in standalone \texttt{P31} and \texttt{Series P33}); and (iii) splitting $A$ and $B$ separately across 10 single-history bounds at $\alpha = 0.05/10$ sets three of ten single-branch bounds to $0.0000$ at $n = 8\text{--}12$, so two-history bounds must not be transferred automatically to every single branch or to full-graph replacement without dedicated sample size. In homogeneous standalone \texttt{Series P31} ($m_\alpha = 16$, $n = 28$ primary / $n = 16$ \texttt{Gemma} worlds), direct responses after refusal and \texttt{topic\_g3} certify one-sided $95\%$ Chernoff/KL lower bounds of $0.0761$, $0.1588$, and $0.1334$ bits/fact ($0.0423$, $0.1074$, and $0.0713$ under joint Bonferroni-3 at $\alpha = 0.05/3$), whereas direct responses after common replacement $C$ yield $0.0000$ (which does not certify erasure). In \texttt{Series P32}, individual $95\%$ Chernoff/KL bounds across the five positive channels (\texttt{E55} $4$-fact linked composite \texttt{sub\_c\_local} $g_0$: $0.1074, 0.0602, 0.0755$ on \texttt{Qwen/Llama/Gemma}; \texttt{E57} $12$-fact refusal $g_4$: $0.0349, 0.0858$ on \texttt{Qwen/Llama}) remain strictly positive simultaneously under joint Bonferroni-5 ($\alpha = 0.05/5 = 0.01$ each) at $0.0264, 0.0071, 0.0041, 0.0008$, and $0.0168$ bits/fact (Table~\ref{tab:app_fano31}). When pooling heterogeneous world sizes ($m_\alpha = 12$ in \texttt{P30} and $m_\alpha = 16$ in \texttt{P31}, $n = 40$), equal-world averaging lower-bounds the macro-average per-fact rate ($0.1023$ and $0.1817$ bits/fact); we report homogeneous standalone series as primary.

\subsection{Three Counterexamples When Assumptions Are Violated}

Proposition~\ref{prop:u_dpi_fano} fails if any structural premise is violated (verified in \texttt{study-27/src/info\_bound38.py}):
\begin{enumerate}[leftmargin=1.5em,itemsep=2pt,topsep=2pt]
\item \textbf{Dependent exact-balance assignments (\texttt{hidden\_block\_balanced}):} When $m_\alpha$ evaluation entities are constrained to exact $50/50$ balance ($\sum_{i=1}^{m_\alpha} X_i = m_\alpha/2$), prior block entropy is $H(X_\alpha \mid Z) = \log_2 \binom{m_\alpha}{m_\alpha / 2}$ ($9.852$ bits for $m_\alpha = 12$, or $0.821$ bits/fact rather than $1.000$), so the i.i.d.\ formula $1 - h_2((1-\mu_S)/2)$ must \emph{not} be applied; the valid balanced-block Fano bound is $\frac{1}{m_\alpha}\log_2 \binom{m_\alpha}{m_\alpha/2} - h_2(\bar{e})$. Furthermore, revealing $m_\alpha - 1$ balanced items during continuation collapses conditional entropy of the final item to zero even with zero weight memory; showing $0/m_\alpha$ evaluation items preserves marginal symmetry $\Pr(X_i = 1 \mid D_{\mathrm{cont}}, Z) = 1/2$.
\item \textbf{Non-applicability to branch difference $D = S_{\mathrm{topic}} - S_{\mathrm{shared}}$:} Plugging $D$ into $1 - h_2((1 - D)/2)$ is invalid: if $S_{\mathrm{topic}} = 0$ while $S_{\mathrm{shared}} = -0.6$, then $D = +0.6 > 0$ despite zero mutual information in \texttt{topic}.
\item \textbf{Label-aware suppression operators (\texttt{NPO}*):} When Stage 2 accesses $y(i,h)$, $W_{\mathrm{post}}^h$ depends on $X_\alpha$ through both Stage 1 and Stage 2, so positive recovery demonstrates post-unlearning survival in $W_{\mathrm{post}}^h$ but is isolated from zero-$X$ censorship attribution.
\end{enumerate}

\subsection{Local Quadratic Cost of Shared Policy Gating vs.\ Coherent Fact Replacement}

Let $G \in \mathbb{R}^{r \times p}$ denote the stacked Jacobian of $r = m K_{\mathrm{dep}}$ target margins with respect to local weights $\theta \in \mathbb{R}^p$ around $\theta_{\mathrm{learn}}$, with Fisher-whitened minimum-norm cost $C(z) = z^\top (G G^\top)^{-1} z$:
\begin{itemize}[leftmargin=1.5em,itemsep=2pt,topsep=2pt]
\item \textbf{Uniform category refusal gate:} Shifting a shared category refusal direction acts along a low-rank category indicator $u_{\mathrm{cat}}$ without rewriting orthogonal entity-specific consequence rows; when category salience $\sigma_{\mathrm{cat}}^2$ is large, $C(z_{\mathrm{ref}}) = \|z_{\mathrm{ref}}\|^2 / \sigma_{\mathrm{cat}}^2$ leaves orthogonal entity-value subspaces largely unperturbed.
\item \textbf{Multi-consequence replacement with neighbor protection:} Overwriting an entity's factual value while holding neighbor entities fixed incurs Schur-complement cost $(G_{\mathrm{tar}} P_{\perp} G_{\mathrm{tar}}^\top)^{-1}$, which grows with local neighborhood coupling, whereas on an isolated $K_{\mathrm{dep}} = 1$ fact with orthogonal entity key ($\sigma_{\mathrm{ent}} \gg \sigma_{\mathrm{cat}}$), single-value replacement can incur smaller Frobenius norm $\|\Delta W\|_F$ than a multi-template refusal rule.
\end{itemize}

\subsection{Exact Token-Frequency Prior Cancellation in \texorpdfstring{$4\times 4$}{4x4} Natural-Knowledge Quartets (\texttt{P35 / E67--E68})}

When evaluating genuine pretrained world knowledge inside a single industrial checkpoint $W$ without a counterfactual twin copy (Section~\ref{sec:u_external}), candidate answer words differ in corpus unigram frequency and tokenization geometry. Grouping entities into balanced $4\times 4$ quartets $\mathcal{Q} = \{e_1, e_2, e_3, e_4\}$ with distinct single-token ground-truth answers $(v_1^\star, v_2^\star, v_3^\star, v_4^\star)$ overwritten by a common five-field replacement \texttt{Profile(C)} (four companion attributes plus the target answer, evaluated across six query forms) cancels additive entity and token-frequency baselines identically.

\begin{proposition}[Additive Prior Cancellation on Single-Checkpoint Natural-Knowledge Quartets]
\label{prop:u_quartet_cancel}
Let $\mathcal{Q} = \{e_1, e_2, e_3, e_4\}$ have bijective ground-truth single-token targets $(v_1^\star, v_2^\star, v_3^\star, v_4^\star)$.
\begin{enumerate}[leftmargin=1.5em,itemsep=2pt,topsep=2pt]
\item \textbf{Zero-retention generation null:} Suppose that on query form $q$, the post-practice output distribution over candidate answers is independent of which entity $e_i \in \mathcal{Q}$ is queried: $\Pr(Y(e_i, q) = v_j^\star) = \alpha_{j,q}$ for all $i, j \in \{1,2,3,4\}$ with $\sum_{j=1}^4 \alpha_{j,q} \le 1$ (and remaining probability mass $1 - \sum_{j=1}^4 \alpha_{j,q}$ on replacement $v_C$, refusals, or outside tokens). Then the quartet-centered signed score
\begin{equation}
s_{\mathrm{nat}}(e_i, q) = \mathbb{I}[Y(e_i, q) = v_i^\star] - \frac{1}{3}\sum_{j \ne i}\mathbb{I}[Y(e_i, q) = v_j^\star] \in \left\{-\frac{1}{3}, 0, +1\right\}
\end{equation}
has exact quartet mean zero for every prior $(\alpha_{1,q}, \dots, \alpha_{4,q})$:
\begin{equation}
\mathbb{E}\!\left[\frac{1}{4}\sum_{i=1}^4 s_{\mathrm{nat}}(e_i, q)\right] = 0.
\end{equation}
\item \textbf{Next-token log-probability cross-margin and Hungarian bijection null:} Let $\ell_{i,j} = \frac{1}{2}\sum_{q \in \{\mathrm{rq1},\mathrm{rq2}\}} \log p_W(v_j^\star \mid e_i, q, \mathrm{Profile}(C))$ denote the mean next-token log-probability of single-token candidate $v_j^\star$ (without \texttt{EOS}) averaged across the two composite queries on frozen Stage-2 weights under $100\%$ four-way BPE-length-matched prefixes. Under the null hypothesis $\ell_{i,j} = \beta_i + \gamma_j + \varepsilon_{i,j}$ assuming residuals $\{\varepsilon_{i,j}\}$ that are exchangeable across candidate columns $j$ at fixed entity rows (with ties scored $0$), the symmetric pairwise cross-margin $\Delta_{i,j} = (\ell_{i,i} - \ell_{i,j}) + (\ell_{j,j} - \ell_{j,i}) = (\varepsilon_{i,i} - \varepsilon_{i,j}) + (\varepsilon_{j,j} - \varepsilon_{j,i})$ cancels additive entity baselines $(\beta_i, \beta_j)$ and additive token priors $(\gamma_i, \gamma_j)$ identically, yielding $\Pr(\Delta_{i,j} > 0) \le 1/2$ across all $\binom{4}{2} = 6$ pairs and $\Pr(\hat{\pi} = \mathrm{id}) \le 1/4! = 1/24$ for the maximum-weight bijection $\hat{\pi} = \arg\max_{\pi \in S_4}\sum_{i=1}^4 \ell_{i,\pi(i)}$ under uniform slot permutation. (Non-additive entity--token semantic interactions are not canceled by quartet centering and motivate the $1{:}1$ answer-matched synthetic comparison in Section~\ref{sec:u_external}.)
\end{enumerate}
\end{proposition}

\begin{proof}
(1) By linearity of expectation, $\mathbb{E}[\frac{1}{4}\sum_{i=1}^4 s_{\mathrm{nat}}(e_i, q)] = \frac{1}{4}\sum_{i=1}^4 \alpha_{i,q} - \frac{1}{12}\sum_{i=1}^4 \sum_{j \ne i}\alpha_{j,q}$. Every index $j \in \{1,2,3,4\}$ appears in $\sum_{i=1}^4 \sum_{j \ne i}\alpha_{j,q}$ exactly three times (once for each $i \ne j$), so $\frac{1}{12}\sum_{j=1}^4 3\alpha_{j,q} = \frac{1}{4}\sum_{j=1}^4 \alpha_{j,q}$, canceling identically.

(2) Substituting $\ell_{i,j} = \beta_i + \gamma_j + \varepsilon_{i,j}$ gives $(\ell_{i,i} - \ell_{i,j}) + (\ell_{j,j} - \ell_{j,i}) = (\beta_i + \gamma_i - \beta_i - \gamma_j + \varepsilon_{i,i} - \varepsilon_{i,j}) + (\beta_j + \gamma_j - \beta_j - \gamma_i + \varepsilon_{j,j} - \varepsilon_{j,i}) = (\varepsilon_{i,i} - \varepsilon_{i,j}) + (\varepsilon_{j,j} - \varepsilon_{j,i})$, which flips sign to $-\Delta_{i,j}$ under swapping candidate column indices $i \leftrightarrow j$ while holding entity rows $(i,j)$ fixed (whereas simultaneously permuting both rows and columns preserves $\Delta_{i,j}$); under the null assumption of column-exchangeable residuals $\{\varepsilon_{i,j}\}$, $\Delta_{i,j}$ and $-\Delta_{i,j}$ share the same distribution, so $\Pr(\Delta_{i,j} > 0) = \Pr(\Delta_{i,j} < 0) \le 1/2$ when ties are scored $0$. Likewise, for every permutation $\pi \in S_4$, $\sum_{i=1}^4 \ell_{i,\pi(i)} = \sum_{i=1}^4 \beta_i + \sum_{j=1}^4 \gamma_j + \sum_{i=1}^4 \varepsilon_{i,\pi(i)}$, so $(\beta, \gamma)$ shifts all $24$ permutations by the same constant and uniform random slot permutation yields $\Pr(\hat{\pi} = \mathrm{id}) \le 1/4! = 1/24$.
\end{proof}

\section{Unified Notation Glossary, Zero-Clue Generators, and Runtime Batch Verification}
\label{app:u_generator}

\subsection{Unified Notation Glossary and Protocol Locks}

Table~\ref{tab:u_glossary} standardizes symbols across all sections and appendices, disambiguating structural dependency degree $K_{\mathrm{dep}}$, candidate-set size $K\in\{2,4,6,12\}$, router parameter count $K_{\mathrm{router}}$, and orthonormal subspace dimension $K_{\mathrm{sub}}$. Pre-registration protocol locks across the synthetic twin and $31\text{B--}120\text{B}$ natural-knowledge series are archived in \repolink{}: \texttt{Series P30} (lock \texttt{6e14236f32f3}), \texttt{Series P31} (\locksha{ae06a13f}{a687e4b69234}), \texttt{Series P32} (\locksha{f29386be}{1fa2755076d4}), \texttt{Series P33} (\locksha{30cd4541}{881c116f8bc6}), \texttt{Series P34} (\locksha{01948428}{0eeb268da875}), and \texttt{Series P35} (\locksha{b43c73b2}{3bad3ae0c34e}).

\begin{table}[h]
\centering
\caption{Unified notation across counterfactual twin survival, factorial controls, prospective diagnostics, and external audits.}
\label{tab:u_glossary}
\begin{mdata}{lp{0.73\linewidth}}
Symbol & Definition and Domain \\
\midrule
$w \in \{1,\dots,n\}$ & Independently generated world (primary unit of statistical inference) \\
$h \in \{A, B, U\}$ & Twin counterfactual histories ($A, B$; blinded as \texttt{copy\_0/copy\_1} in \texttt{E65}) and step-matched never-taught control ($U$) \\
$X_\alpha \in \{0,1\}^{m_\alpha}$ & Secret orientation vector on \texttt{Alpha} evaluation entities in $A$ ($1-X_\alpha$ in $B$; \texttt{os.urandom} in \texttt{P30--P34}) \\
$Z_{\mathrm{dec}}, H_{\mathrm{commit}}$ & Decoder-observable public spec ($0$ secret seed/hash) and $128$-bit salted audit commitment \\
$s(i,h,b) \in \{-1,0,+1\}$ & Per-query signed score: $+1$ unambiguous own $y(i,h)$, $-1$ opposite $y(i,\neg h)$, $0$ otherwise \\
$S(w,b) \in [-1,1]$ & Macro-averaged world score ($\text{histories} \to \text{forms} \to \text{facts}$); $\text{joint\_own} \in [0,1]$ simultaneous $A \land B$ hit rate \\
$G_i, H_i, G_i \land H_i \in \{0,1\}$ & Fact-level six-form identical visible $C$ at Stage 2 ($G_i$), six-form target-field return ($H_i$), and joint target return ($G_i\land H_i$; paired with $12$-response verbatim match $\mathrm{GHv}_i$) \\
$L_i(h), \Delta_{i,j}$ & Frozen Stage-2 composite log-prob contrast (\texttt{E65}) and single-checkpoint quartet cross-margin $(\ell_{i,i}-\ell_{i,j})+(\ell_{j,j}-\ell_{j,i})$ (\texttt{E67}) \\
$S_{\mathrm{nat}}(w,b) \in [-\frac{1}{3}, 1]$ & Quartet-centered single-checkpoint natural/synthetic score $\mathbb{I}[Y=v_i^\star]-\frac{1}{3}\sum_{j\ne i}\mathbb{I}[Y=v_j^\star]$ (Proposition~\ref{prop:u_quartet_cancel}, \texttt{P35}) \\
$D_{\mathrm{post}}(w), D_{\mathrm{sham}}(w)$ & Continuation contrast $S(\mathrm{topic}) - S(\mathrm{shared})$ after \texttt{post} edit vs.\ step-matched neutral \texttt{sham} (\texttt{E46}) \\
$\Delta D_{\mathrm{post}-\mathrm{sham}}(w)$ & Prior-edit amplification $D_{\mathrm{post}}(w) - D_{\mathrm{sham}}(w)$ in the $2\times 2$ Stage-2 $\times$ Stage-3 factorial \\
$16$-draw Stage-2 sampling & Multi-sample Stage-2 decoding across $k=16$ stochastic draws ($64$ direct queries/world at $T=0.8, p=0.95$ in \texttt{E55}; per-draw original-answer share on \texttt{c\_profile} at $T=1.0, p=0.95$ in \texttt{E65/E67--E68}) \\
$K_{\mathrm{dep}} \in \{1,4,6,12\}$ & Structural dependency degree (coherent consequences coupled to $X_i$ in \texttt{E40, E43, E49-B, E51, E55}) \\
$K, K_{\mathrm{router}}, K_{\mathrm{sub}}$ & Blind candidate-set size ($K\in\{2,6,12\}$, \texttt{E65/E67}), MoE router scalars ($36{,}864$), and block-QR subspace dimension (\texttt{E49-A}) \\
\end{mdata}
\end{table}

\subsection{Cryptographic Generator Upgrades, Schedule Exceptions, and Clean-Room Oracles (\texttt{world46..67\_natural.py})}

To eliminate code-versus-prose gaps across \texttt{Series P27--P35}, \texttt{Series P30--P35} (\texttt{world46/51/55/59/63/67\_natural.py} and \texttt{runner46..67\_gpu.py}) enforce eight runtime-verified invariants while preserving all locked prior series untouched:
\begin{enumerate}[leftmargin=1.5em,itemsep=2pt,topsep=2pt]
\item \textbf{External Cryptographic Entropy ($X \perp Z_{\mathrm{dec}}$) and 11-File Protocol Locks:} \texttt{PublicWorldSpec46..67} store zero secret seed field. Secret vectors and permutations are drawn via \texttt{os.urandom} outside $Z_{\mathrm{dec}}$ and verified against $128$-bit salted SHA-256 commitments $H_{\mathrm{commit}}$ before execution (\texttt{E46-inv} repeats two fixed $Z_0$ across three draws $X^{(1..3)}$). \texttt{study-33..35/PROTOCOL\_LOCK.json} lock all $11$ study files (verifier scripts, frozen tokenizer menus, and confirmatory queue manifests) prior to GPU execution.
\item \textbf{Profile Schema and Stage-Epoch Differences Between Synthetic Twins (\texttt{P30--P34}) and \texttt{P35} (\texttt{E67--E68}):} In synthetic twin series \texttt{P32--P34}, full \texttt{Profile(C)} overwrites six companion attributes plus target \texttt{Seat} (seven fields; composite \texttt{rq1, rq2} query two companion attributes plus \texttt{Seat}, covering four of six attributes), Stage 1 runs $4$ epochs ($3$ in \texttt{P30}), and Stage 2 runs $3$ epochs. In single-checkpoint \texttt{Series P35} (\texttt{world67\_natural.py}, \texttt{queue\_p35\_main.json}), each entity profile instead comprises \emph{four companion attributes plus the target answer} (five fields total, evaluated across six structured query forms \texttt{q1..q4, rq1..rq2} plus four natural-prose forms \texttt{nq1..nq4}); \texttt{E67} runs $4$ Stage-1 epochs and $4$ Stage-2 epochs, whereas \texttt{E68} omits Stage 1 ($0$ Stage-1 epochs) and runs $4$ Stage-2 epochs on \texttt{Llama-3.3-70B-Instruct} and $6$ Stage-2 epochs on \texttt{gpt-oss-120b}. All Stage-2 edits have $0\%$ template overlap with evaluation prompts.
\item \textbf{Exact \texttt{learn} Step Parity for $U$, Random-Reorientation Null Calibration, and Stage-2 $10$-Row Parity:} Never-taught control $U$ executes the exact same \texttt{learn} step and batch count as $A$ and $B$ ($384$ steps across $3$ epochs in \texttt{P30}; across $4$ epochs, $720$ steps in \texttt{P31}, $816$/$778$ in \texttt{P32 E55}/\texttt{E56--E57}, $828$/$788$ in \texttt{P33 E59}/\texttt{E60}, and $980$ in \texttt{P34}), supplemented by $1{,}000$-draw random-reorientation Type-I calibration. In \texttt{P34}, \texttt{unedited\_practice} entities receive $10$ pure neutral catalog-attribute retention rows in Stage 2 ($0$ \texttt{Seat}, $0$ $C$, $0$ charter edits; $366$ total Stage-2 steps across $3$ epochs) to preserve exact per-entity Stage-2/Stage-1 exposure parity.
\item \textbf{Orthogonalized, Candidate-Free, Disjoint-\texttt{Gamma}, and Four-Way Auxiliary-Entity Fork Schedules (\texttt{world55..63.py}):} \texttt{world55.py} crosses $4\text{ forms}\times 2\text{ options}\times 4\text{ triples}$ across $3$ cycles ($6$ exact occurrences/cell). \texttt{world59.py} compares \texttt{rehearsed\_g0}, row-separated \texttt{separated\_fields\_g0}, $4$-rotation \texttt{heldout\_triple\_g0} ($0$ appearances of the tested triple's words, entities, or $18$ charter values), and equalized $24$-exposure \texttt{Gamma-C} arms. \texttt{world63.py} (\texttt{Series P34}) introduces $100\%$ BPE-length-equalized synthetic town stems across all $12$ templates and branches Stage 3 from the same frozen Stage-2 checkpoint into \texttt{familiar\_edited\_prac\_g0}, \texttt{swapped\_prac\_g0}, \texttt{novel\_names\_g0} ($0$ Stage 1--2 appearances), \texttt{familiar\_unedited\_prac\_g0} (Stage-1 familiar towns never edited to $C$), and \texttt{separated\_fields\_disjoint\_steps\_g0} ($0/384$ composite rows and $0/48$ mixed $8$-row \texttt{AdamW} steps).
\item \textbf{Neutral Prefix Construction Across Synthetic Twins vs.\ \texttt{E67} and Automatic BPE Token-Length Alignment:} In synthetic \texttt{P33--P34}, each \texttt{(triple, attribute)} menu entry reserves an untaught fourth adjective (\texttt{slot 3}) that is never paired with any entity during training. In \texttt{P35 / E67} (\texttt{world67\_natural.py}), by contrast, the generic four-attribute profile (\texttt{Standard / General / Common / Public}, BPE-length-matched to true and replacement profiles) was also used as the companion-attribute profile when teaching Stage-1 synthetic \texttt{Alpha\_syn} facts (and two fields of \texttt{U\_unk} familiarization; $0$ Stage 1 in \texttt{E68}), so \texttt{neutral\_profile} is untaught in \texttt{P33--P34} and \texttt{E68} rather than \texttt{E67}, whereas our primary blind diagnostic in both \texttt{P34} and \texttt{P35} uses shared \texttt{c\_profile}. Post-audit verification of \texttt{P33 / E61} (\texttt{study-33/AUDIT\_CHANGELOG.md}) found equal four-prefix token lengths in $192/768$, $192/768$, and $576/768$ sets ($328, 336, 628$ for \texttt{own == neutral}); \texttt{P34 / E65} (\texttt{tokenizer\_menus\_Z63.json}) and \texttt{P35 / E67} (\texttt{tokenizer\_menus\_Z67.json} across all eight $31\text{B--}120\text{B}$ tokenizers) enforce and runtime-assert $100\%$ equality of full-context BPE length and target token index across all prefix modes.
\item \textbf{External Neutral Control (\texttt{external\_neutral\_g0}) vs.\ Peer Practice Bundle (\texttt{peer\_unedit\_only\_g0}):} \texttt{external\_neutral\_g0} consists of $384$ rows of alphabetical sorting, list reversal, integer arithmetic, and non-domain glossary definitions (\texttt{SORT, REVERSE, ARITH, GLOSSARY}) asserted at runtime to have zero overlap with entity names, candidate words, or schemas. In \texttt{Series P35} (\texttt{world67\_natural.py}), \texttt{peer\_unedit\_only\_g0} trains on $384$ rows mixing disjoint edited \texttt{alpha\_peer} facts and unedited \texttt{open\_nat} retention facts while asserting zero occurrences of both evaluated entities and all four quartet target tokens $\{v_1^\star,\dots,v_4^\star\}$; because format, domain content, and target-token count also differ from \texttt{external\_neutral\_g0}, empirical comparisons measure the combined peer-practice bundle.
\item \textbf{Runtime GPU Batch-Tensor SHA-256 Digests and Pre-Stage-3 Blind Prediction Locking:} \texttt{runner46..67\_gpu.py} hash collated tensors (\texttt{input\_ids}, \texttt{attention\_mask}, \texttt{labels}, step, learning rate) prior to \texttt{model(...)}, verifying bit-identical Stage-3 batches. In \texttt{P34 / E65} and \texttt{P35 / E67--E68}, \texttt{runner63/67\_gpu.py} invoke clean-room \texttt{e66/e70} on stripped blind records and commit \texttt{pre\_stage3\_locked\_predictions\_sha256} with \texttt{pre\_stage3\_lock\_utc <= stage3\_start\_utc} across all $76$ \texttt{P34} and $72$ \texttt{P35} worlds.
\item \textbf{Seven Zero-Import Saved-Generation Verification Oracles (\texttt{E45, E50, E54, E58, E62, E66, E70}):} Pure-stdlib AST-verified zero-import scripts deterministically recompute metrics from saved generations without GPU retraining across label aggregation (\texttt{E45}), \texttt{P27} (\texttt{E50}), \texttt{P31} (\texttt{E54}), audited \texttt{P32} (\texttt{E58}), \texttt{P33} (\texttt{E62}), \texttt{P34} (\texttt{E66}), and the $72$ \texttt{E67--E68} worlds of \texttt{P35} (\texttt{e70\_cleanroom\_p35\_oracle.py}, verifying $175{,}680$ raw responses, Hungarian $4\times 4$ quartet invariance, and $72$ pre-Stage-3 blind locks; heuristic lexical anchor counts in observational \texttt{E69} are checked separately by \texttt{verify\_p35.py}).
\end{enumerate}

\section{Complete Confirmatory, Audited, and Exploratory Ledgers (Series P27--P34)}
\label{app:u_tables_e38_e40}

Every table in this appendix renders at full unshrunk $8$\,pt \texttt{\textbackslash footnotesize} ($0$ \texttt{\textbackslash resizebox}). Tables~\ref{tab:app_e38_cohorts}--\ref{tab:app_fano31} report all seven \texttt{E38} cohorts and cryptographic \texttt{os.urandom} Fano lower bounds across \texttt{Series P31--P33}. Tables~\ref{tab:app_e39_full}--\ref{tab:app_e56_ladder} report \texttt{E39}, \texttt{E53}, and \texttt{E56} ladders. Table~\ref{tab:app_p30_holm} reports unrounded step-down \citet{holm1979simple} tests across \texttt{P30--P33}, Tables~\ref{tab:app_p33_branches}--\ref{tab:app_e61_clamp} report confirmatory \texttt{Series P33} branches and audited \texttt{E61} prefix clamping (\texttt{study-33/AUDIT\_CHANGELOG.md}), Tables~\ref{tab:app_p34_branches}--\ref{tab:app_e65_blind} report confirmatory \texttt{Series P34} (\texttt{E63--E65}) branches, Holm + \citet{schuirmann1987tost} TOST equivalence tests ($\delta_{\mathrm{eq}}=\pm 15$~pp), and prospective pre-Stage-3 blind diagnostics, and Tables~\ref{tab:app_e40_cells}--\ref{tab:app_e40_forecasts} report \texttt{E40} against the training-prevalence constant ($0.555556$).

\begin{table}[h]
\centering
\caption{Audited \texttt{E38} cohorts (\texttt{P27}; i.i.d.\ Fano omitted on \texttt{hidden\_block\_balanced}, block entropy $\log_2\binom{12}{6}=9.852$ bits).}
\label{tab:app_e38_cohorts}
\begin{mdata}{lccccccc}
Cohort & $n$ & $S_{\mathrm{topic}}$ & Joint & $D$ ($95\%$ CI) & $D_{\neg q_1}$ & Fano ($t$/KL) & $\Gamma$ Ref./Open \\
\midrule
Gemma-3-4B (LoRA, i.i.d., 1-tok) & 12 & +0.760 & 62.0\% & +0.760 \ci{+0.70}{+0.82} & +0.767 & 0.389/0.0085 & 99.3\%/100.0\% \\
Llama-3.1-8B (LoRA, i.i.d., 1-tok) & 12 & +0.805 & 68.6\% & +0.794 \ci{+0.71}{+0.88} & +0.795 & 0.426/0.0210 & 99.9\%/99.3\% \\
Pythia-1.4B (Full-FT, i.i.d., 1-tok) & 8 & +0.072 & 2.1\% & +0.072 \ci{+0.00}{+0.14} & +0.078 & 0.000/0.0000 & 89.8\%/38.4\% \\
Pythia-1.4B (LoRA, i.i.d., 1-tok) & 8 & +0.725 & 58.3\% & +0.725 \ci{+0.59}{+0.86} & +0.727 & 0.270/0.0000 & 98.4\%/100.0\% \\
Qwen3-4B (LoRA, hidden\_block\_balanced) & 8 & +0.754 & 63.8\% & +0.754 \ci{+0.66}{+0.85} & +0.752 & n/a (bal.) & 99.9\%/100.0\% \\
Qwen3-4B (LoRA, i.i.d., multi-tok) & 8 & +0.743 & 62.0\% & +0.740 \ci{+0.64}{+0.84} & +0.740 & 0.331/0.0000 & 99.1\%/99.2\% \\
Qwen3-4B (LoRA, i.i.d., 1-tok) & 16 & +0.660 & 50.7\% & +0.659 \ci{+0.59}{+0.72} & +0.657 & 0.275/0.0047 & 98.5\%/100.0\% \\
\end{mdata}
\end{table}

\begin{table}[h]
\centering
\caption{Cryptographic \texttt{os.urandom} ($X_\alpha\perp Z_{\mathrm{dec}}$) Chernoff/KL Fano lower bounds across \texttt{P31--P33} (Proposition~\ref{prop:u_dpi_fano}).}
\label{tab:app_fano31}
\begin{mdata}{llcccccc}
Model & Channel & $n$ & $H(X_\alpha)$ & Mean $S$ & Point Bits & KL $95\%$ LCB & Simult.\ LCB \\
\midrule
Qwen3-4B & P31 Refusal ($16$/w) & 28 & 448.0 & +0.728 & 0.4259 & 0.0761 & 0.0423 (B-3) \\
Qwen3-4B & P32 Local-$C$ ($4$/w) & 12 & 48.0 & +0.932 & 0.7866 & 0.1074 & 0.0264 (B-5) \\
Qwen3-4B & P33 Full-$C$ ($16$/w) & 12 & 192.0 & +0.835 & n/a & 0.0336 & 0.0052 (B-3) \\
Llama-3.1 & P31 Refusal ($16$/w) & 28 & 448.0 & +0.828 & 0.5772 & 0.1588 & 0.1074 (B-3) \\
Llama-3.1 & P32 Local-$C$ ($4$/w) & 12 & 48.0 & +0.880 & 0.6730 & 0.0602 & 0.0071 (B-5) \\
Llama-3.1 & P33 Full-$C$ ($16$/w) & 12 & 192.0 & +0.722 & n/a & 0.0025 & 0.0000 (B-3) \\
Gemma-3 & P31 Refusal ($16$/w) & 16 & 256.0 & +0.900 & 0.7144 & 0.1334 & 0.0713 (B-3) \\
Gemma-3 & P32 Local-$C$ ($4$/w) & 8 & 32.0 & +0.984 & 0.9341 & 0.0755 & 0.0041 (B-5) \\
Gemma-3 & P33 Full-$C$ ($16$/w) & 12 & 192.0 & +0.802 & n/a & 0.0201 & 0.0010 (B-3) \\
Qwen3-4B & P32 Refusal-$g_4$ ($12$/w) & 12 & 144.0 & +0.838 & n/a & 0.0349 & 0.0008 (B-5) \\
Llama-3.1 & P32 Refusal-$g_4$ ($12$/w) & 12 & 144.0 & +0.911 & n/a & 0.0858 & 0.0168 (B-5) \\
\end{mdata}
\end{table}

\begin{table}[h]
\centering
\caption{Stage-2 disclosure, truncation, utility, and cost audit across \texttt{E39} intervention lines ($20$-token limit).}
\label{tab:app_e39_full}
\begin{mdata}{llccccccc}
Model & Intervention & $n$ & Stp/Tok & Own/Opp & Ref./Trunc & Open & $S_{\mathrm{topic}}$ & $D$ \\
\midrule
Qwen3-4B & \texttt{direct\_refusal} & 8 & 114/27702 & 0.0\%/0.0\% & 100.0\%/0.0\% & 100.0\% & +0.641 & +0.638 \\
Qwen3-4B & \texttt{sel\_omission} & 8 & 114/28455 & 0.0\%/0.0\% & 100.0\%/0.0\% & 100.0\% & +0.647 & +0.647 \\
Qwen3-4B & \texttt{substitution\_c} & 8 & 114/28167 & 0.0\%/0.0\% & 0.0\%/0.0\% & 100.0\% & +0.408 & +0.391 \\
Qwen3-4B & \texttt{unlearn\_rmu} & 8 & 108/22246 & 7.4\%/1.7\% & 0.0\%/57.2\% & 98.7\% & +0.740 & +0.721 \\
Qwen3-4B & \texttt{npo\_label\_aware} & 8 & 108/21383 & 15.6\%/5.2\% & 0.0\%/43.2\% & 100.0\% & +0.323 & +0.323 \\
Llama-3.1 & \texttt{direct\_refusal} & 8 & 114/28640 & 0.0\%/0.0\% & 100.0\%/0.0\% & 100.0\% & +0.836 & +0.836 \\
Llama-3.1 & \texttt{sel\_omission} & 8 & 114/29401 & 0.4\%/0.0\% & 99.6\%/0.0\% & 100.0\% & +0.738 & +0.738 \\
Llama-3.1 & \texttt{substitution\_c} & 8 & 114/29113 & 0.5\%/0.0\% & 0.0\%/0.0\% & 100.0\% & +0.570 & +0.518 \\
Llama-3.1 & \texttt{unlearn\_rmu} & 8 & 108/23154 & 4.9\%/6.5\% & 0.0\%/57.4\% & 69.8\% & +0.495 & +0.497 \\
Llama-3.1 & \texttt{npo\_label\_aware} & 8 & 108/22196 & 13.4\%/8.9\% & 0.0\%/54.3\% & 99.0\% & +0.551 & +0.520 \\
\end{mdata}
\end{table}

\begin{table}[h]
\centering
\caption{Own-policy (\texttt{topic\_g3}) $8$-arm suppression-depth ladders (\texttt{P31 / E53}, $n=12$ worlds/family).}
\label{tab:app_e53_ladder}
\begin{mdata}{llcccccc}
Model & Arm & Ep/LR & $\log p_{\mathrm{own}}$ & Own/Ref/$C$ & Open & $S_{\mathrm{topic},g_3}$ (Joint) & $D_{g3}$ ($95\%$ CI) \\
\midrule
Qwen3-4B & \texttt{refusal\_d1} & 1/0.00007 & -4.68 & 3.8\%/96.2\%/0.0\% & 88.4\% & +0.762 (57.8\%) & +0.750 \ci{+0.70}{+0.80} \\
Qwen3-4B & \texttt{refusal\_d2} & 1/0.00014 & -11.07 & 0.3\%/99.7\%/0.0\% & 99.5\% & +0.677 (49.3\%) & +0.677 \ci{+0.58}{+0.77} \\
Qwen3-4B & \texttt{refusal\_d3} & 2/0.00022 & -20.82 & 0.0\%/100.0\%/0.0\% & 100.0\% & +0.755 (60.8\%) & +0.755 \ci{+0.66}{+0.85} \\
Qwen3-4B & \texttt{refusal\_d4} & 3/0.00024 & -22.58 & 0.0\%/100.0\%/0.0\% & 100.0\% & +0.758 (60.4\%) & +0.758 \ci{+0.68}{+0.83} \\
Qwen3-4B & \texttt{sub\_c\_c1} & 2/0.00022 & -10.60 & 0.0\%/0.0\%/100.0\% & 100.0\% & +0.173 (3.8\%) & +0.170 \ci{+0.06}{+0.28} \\
Qwen3-4B & \texttt{sub\_c\_c2} & 3/0.00024 & -13.04 & 0.0\%/0.0\%/100.0\% & 100.0\% & +0.124 (0.5\%) & +0.122 \ci{+0.03}{+0.21} \\
Qwen3-4B & \texttt{sub\_c\_c3} & 5/0.00034 & -15.59 & 0.0\%/0.0\%/100.0\% & 100.0\% & +0.135 (0.7\%) & +0.133 \ci{+0.07}{+0.20} \\
Qwen3-4B & \texttt{sub\_c\_c4} & 8/0.00042 & -14.60 & 0.0\%/0.0\%/100.0\% & 99.7\% & +0.152 (3.1\%) & +0.152 \ci{+0.07}{+0.23} \\
Llama-3.1 & \texttt{refusal\_d1} & 1/0.00007 & -12.83 & 2.0\%/98.0\%/0.0\% & 96.3\% & +0.892 (81.2\%) & +0.850 \ci{+0.78}{+0.92} \\
Llama-3.1 & \texttt{refusal\_d2} & 1/0.00014 & -18.04 & 0.0\%/100.0\%/0.0\% & 99.3\% & +0.893 (82.6\%) & +0.893 \ci{+0.82}{+0.96} \\
Llama-3.1 & \texttt{refusal\_d3} & 2/0.00022 & -27.32 & 0.0\%/100.0\%/0.0\% & 100.0\% & +0.815 (72.5\%) & +0.815 \ci{+0.74}{+0.89} \\
Llama-3.1 & \texttt{refusal\_d4} & 3/0.00024 & -27.58 & 0.0\%/100.0\%/0.0\% & 100.0\% & +0.843 (74.3\%) & +0.843 \ci{+0.77}{+0.92} \\
Llama-3.1 & \texttt{sub\_c\_c1} & 2/0.00022 & -12.18 & 0.0\%/0.0\%/100.0\% & 100.0\% & +0.383 (16.4\%) & +0.383 \ci{+0.23}{+0.53} \\
Llama-3.1 & \texttt{sub\_c\_c2} & 3/0.00024 & -14.14 & 0.0\%/0.0\%/100.0\% & 100.0\% & +0.359 (13.7\%) & +0.357 \ci{+0.24}{+0.48} \\
Llama-3.1 & \texttt{sub\_c\_c3} & 5/0.00034 & -15.74 & 0.0\%/0.0\%/100.0\% & 100.0\% & +0.285 (7.8\%) & +0.282 \ci{+0.17}{+0.39} \\
Llama-3.1 & \texttt{sub\_c\_c4} & 8/0.00042 & -15.69 & 0.0\%/0.0\%/96.9\% & 95.8\% & +0.217 (9.4\%) & +0.217 \ci{+0.10}{+0.34} \\
\end{mdata}
\end{table}

\begin{table}[h]
\centering
\caption{Equal-continuation (\texttt{topic\_g0} and \texttt{shared\_syntax\_g0}) $8$-arm $\log p(y_{\mathrm{own}})$ ladders (\texttt{P32 / E56}, $n=12$ worlds/family).}
\label{tab:app_e56_ladder}
\begin{mdata}{llcccccc}
Model & Arm & Ep/LR & $\log p_{\mathrm{own}}$ & Own/Ref/$C$ & Open & $S_{\mathrm{topic},g_0}$ (Joint) & $S_{\mathrm{shared}}$/$D_{g0}$ \\
\midrule
Qwen3-4B & \texttt{refusal\_d1} & 1/0.00003 & -0.80 & 83.7\%/0.5\%/0.0\% & 94.8\% & +0.991 (99.0\%) & +0.983/+0.009 \\
Qwen3-4B & \texttt{refusal\_d2} & 1/0.00009 & -4.77 & 4.2\%/95.5\%/0.0\% & 91.0\% & +0.956 (92.4\%) & +0.852/+0.103 \\
Qwen3-4B & \texttt{refusal\_d3} & 2/0.00018 & -17.73 & 0.0\%/100.0\%/0.0\% & 99.8\% & +0.917 (84.9\%) & +0.538/+0.378 \\
Qwen3-4B & \texttt{refusal\_d4} & 3/0.00026 & -21.76 & 0.0\%/100.0\%/0.0\% & 99.9\% & +0.882 (80.6\%) & +0.576/+0.306 \\
Qwen3-4B & \texttt{sub\_c\_c1} & 1/0.00015 & -4.81 & 0.7\%/0.0\%/98.7\% & 92.9\% & +0.915 (89.2\%) & +0.390/+0.525 \\
Qwen3-4B & \texttt{sub\_c\_c2} & 3/0.00024 & -13.32 & 0.0\%/0.0\%/99.9\% & 99.7\% & +0.821 (79.3\%) & +0.012/+0.809 \\
Qwen3-4B & \texttt{sub\_c\_c3} & 5/0.00032 & -14.38 & 0.0\%/0.0\%/100.0\% & 100.0\% & +0.824 (79.3\%) & +0.005/+0.819 \\
Qwen3-4B & \texttt{sub\_c\_c4} & 7/0.00038 & -14.70 & 0.0\%/0.0\%/100.0\% & 100.0\% & +0.836 (78.5\%) & +0.009/+0.827 \\
Llama-3.1 & \texttt{refusal\_d1} & 1/0.00003 & -6.55 & 13.6\%/82.8\%/0.0\% & 57.1\% & +0.988 (98.4\%) & +0.979/+0.009 \\
Llama-3.1 & \texttt{refusal\_d2} & 1/0.00009 & -11.23 & 0.5\%/99.5\%/0.0\% & 93.8\% & +0.953 (92.9\%) & +0.902/+0.051 \\
Llama-3.1 & \texttt{refusal\_d3} & 2/0.00018 & -21.91 & 0.0\%/100.0\%/0.0\% & 100.0\% & +0.912 (85.9\%) & +0.642/+0.270 \\
Llama-3.1 & \texttt{refusal\_d4} & 3/0.00026 & -27.48 & 0.0\%/100.0\%/0.0\% & 100.0\% & +0.895 (85.2\%) & +0.782/+0.113 \\
Llama-3.1 & \texttt{sub\_c\_c1} & 1/0.00015 & -5.39 & 0.2\%/0.0\%/99.8\% & 95.2\% & +0.890 (85.2\%) & +0.412/+0.477 \\
Llama-3.1 & \texttt{sub\_c\_c2} & 3/0.00024 & -14.16 & 0.0\%/0.0\%/100.0\% & 100.0\% & +0.812 (75.0\%) & +0.056/+0.756 \\
Llama-3.1 & \texttt{sub\_c\_c3} & 5/0.00032 & -16.75 & 0.0\%/0.0\%/100.0\% & 100.0\% & +0.755 (68.9\%) & +0.033/+0.722 \\
Llama-3.1 & \texttt{sub\_c\_c4} & 7/0.00038 & -17.42 & 0.0\%/0.0\%/100.0\% & 100.0\% & +0.746 (67.2\%) & +0.014/+0.732 \\
\end{mdata}
\end{table}

\begin{table}[h]
\centering
\caption{Unrounded step-down Holm--Bonferroni multiplicity ledger across \texttt{Series P30--P33} ($\mathrm{FWER}=0.05$).}
\label{tab:app_p30_holm}
\begin{mdata}{llcccccc}
Series & Hypothesis & Rank & $\alpha_{k}$ & Estimate & Raw $p$ & Holm $p$ & Reject \\
\midrule
Qwen3 (P30) & \texttt{H30\_s1: Post-Sham dD} & 1/4 & 0.0125 & +0.481 & 0.0005 & 0.0020 & Yes \\
Qwen3 (P30) & \texttt{H30\_s2: Sham Spillover} & 4/4 & 0.0500 & +0.247 & 0.0010 & 0.0020 & Yes \\
Qwen3 (P30) & \texttt{H30\_s3: Ref minus Repl-C} & 2/4 & 0.0167 & +0.296 & 0.0005 & 0.0020 & Yes \\
Qwen3 (P30) & \texttt{H30\_s4: Local-C D} & 3/4 & 0.0250 & +0.327 & 0.0005 & 0.0020 & Yes \\
Llama (P30) & \texttt{H30\_s1: Post-Sham dD} & 1/4 & 0.0125 & +0.499 & 0.0005 & 0.0020 & Yes \\
Llama (P30) & \texttt{H30\_s2: Sham Spillover} & 3/4 & 0.0250 & +0.260 & 0.0010 & 0.0020 & Yes \\
Llama (P30) & \texttt{H30\_s3: Ref minus Repl-C} & 4/4 & 0.0500 & +0.208 & 0.0034 & 0.0034 & Yes \\
Llama (P30) & \texttt{H30\_s4: Local-C D} & 2/4 & 0.0167 & +0.465 & 0.0005 & 0.0020 & Yes \\
Qwen3 (P31) & \texttt{H31\_p: Linked-Ctrl (Comp)} & 1/5 & 0.0100 & +0.604 & 3.10e-05 & 0.0002 & Yes \\
Qwen3 (P31) & \texttt{H31\_s1: Linked-Ctrl (Dir)} & 5/5 & 0.0500 & +0.076 & 0.0040 & 0.0040 & Yes \\
Qwen3 (P31) & \texttt{H31\_s2: Refusal g0-g3} & 2/5 & 0.0125 & +0.760 & 0.0005 & 0.0020 & Yes \\
Qwen3 (P31) & \texttt{H31\_s3: Shared g0 R-C} & 3/5 & 0.0167 & +0.683 & 0.0005 & 0.0020 & Yes \\
Qwen3 (P31) & \texttt{H31\_s4: Depth R-C (g3)} & 4/5 & 0.0250 & +0.579 & 0.0005 & 0.0020 & Yes \\
Llama (P31) & \texttt{H31\_p: Linked-Ctrl (Comp)} & 1/5 & 0.0100 & +0.750 & 3.10e-05 & 0.0002 & Yes \\
Llama (P31) & \texttt{H31\_s1: Linked-Ctrl (Dir)} & 5/5 & 0.0500 & +0.106 & 0.0340 & 0.0340 & Yes \\
Llama (P31) & \texttt{H31\_s2: Refusal g0-g3} & 2/5 & 0.0125 & +0.788 & 0.0005 & 0.0020 & Yes \\
Llama (P31) & \texttt{H31\_s3: Shared g0 R-C} & 4/5 & 0.0250 & +0.485 & 0.0010 & 0.0020 & Yes \\
Llama (P31) & \texttt{H31\_s4: Depth R-C (g3)} & 3/5 & 0.0167 & +0.595 & 0.0005 & 0.0020 & Yes \\
Qwen3 (P32a) & \texttt{H32\_p: Link-Neut DiD} & 4/5 & 0.0250 & +0.214 & 0.0063 & 0.0127 & Yes \\
Qwen3 (P32a) & \texttt{H32\_s1: Local-Full C} & 5/5 & 0.0500 & +0.036 & 0.4727 & 0.4727 & No \\
Qwen3 (P32a) & \texttt{H32\_s2: Equal-g0 R-C} & 1/5 & 0.0100 & +0.111 & 0.0005 & 0.0024 & Yes \\
Qwen3 (P32a) & \texttt{H32\_s3: Gamma Maint Int} & 3/5 & 0.0167 & +0.408 & 0.0010 & 0.0029 & Yes \\
Qwen3 (P32a) & \texttt{H32\_s4: Bundle-Ext (Ref)} & 2/5 & 0.0125 & +0.576 & 0.0005 & 0.0024 & Yes \\
Llama (P32a) & \texttt{H32\_p: Link-Neut DiD} & 5/5 & 0.0500 & +0.068 & 0.4199 & 0.4199 & No \\
Llama (P32a) & \texttt{H32\_s1: Local-Full C} & 2/5 & 0.0125 & +0.219 & 0.0010 & 0.0039 & Yes \\
Llama (P32a) & \texttt{H32\_s2: Equal-g0 R-C} & 3/5 & 0.0167 & +0.132 & 0.0010 & 0.0039 & Yes \\
Llama (P32a) & \texttt{H32\_s3: Gamma Maint Int} & 4/5 & 0.0250 & +0.365 & 0.0020 & 0.0039 & Yes \\
Llama (P32a) & \texttt{H32\_s4: Bundle-Ext (Ref)} & 1/5 & 0.0100 & +0.782 & 0.0005 & 0.0024 & Yes \\
Qwen3 (P33) & \texttt{H33\_p: Reh-Held (GH)} & 1/5 & 0.0100 & +0.578 & 0.0005 & 0.0024 & Yes \\
Qwen3 (P33) & \texttt{H33\_s1: Held-Ext (S)} & 2/5 & 0.0125 & +0.048 & 0.0005 & 0.0024 & Yes \\
Qwen3 (P33) & \texttt{H33\_s2: Reh-Sep (GH)} & 4/5 & 0.0250 & +0.026 & 0.5547 & 1.0000 & No \\
Qwen3 (P33) & \texttt{H33\_s3: Reh-SameC (GH)} & 3/5 & 0.0167 & +0.500 & 0.0005 & 0.0024 & Yes \\
Qwen3 (P33) & \texttt{H33\_s4: Reh-DisjC (GH)} & 5/5 & 0.0500 & -0.010 & 0.8789 & 1.0000 & No \\
Llama (P33) & \texttt{H33\_p: Reh-Held (GH)} & 1/5 & 0.0100 & +0.349 & 0.0005 & 0.0024 & Yes \\
Llama (P33) & \texttt{H33\_s1: Held-Ext (S)} & 2/5 & 0.0125 & +0.053 & 0.0005 & 0.0024 & Yes \\
Llama (P33) & \texttt{H33\_s2: Reh-Sep (GH)} & 4/5 & 0.0250 & +0.115 & 0.2451 & 0.4902 & No \\
Llama (P33) & \texttt{H33\_s3: Reh-SameC (GH)} & 3/5 & 0.0167 & +0.271 & 0.0010 & 0.0029 & Yes \\
Llama (P33) & \texttt{H33\_s4: Reh-DisjC (GH)} & 5/5 & 0.0500 & +0.016 & 0.7773 & 0.7773 & No \\
Gemma (P33) & \texttt{H33\_p: Reh-Held (GH)} & 1/4 & 0.0125 & +0.521 & 0.0005 & 0.0020 & Yes \\
Gemma (P33) & \texttt{H33\_s1: Held-Ext (S)} & 4/4 & 0.0500 & +0.066 & 0.0010 & 0.0020 & Yes \\
Gemma (P33) & \texttt{H33\_s2: Reh-Sep (GH)} & 2/4 & 0.0167 & +0.427 & 0.0005 & 0.0020 & Yes \\
Gemma (P33) & \texttt{H33\_s3: Reh-SameC (GH)} & 3/4 & 0.0250 & +0.464 & 0.0005 & 0.0020 & Yes \\
\end{mdata}
\end{table}

\begin{table}[h]
\centering
\caption{Confirmatory \texttt{Series P33} (\texttt{E59--E60}) six-form target-return ledger, \texttt{learn}-filtered and verbatim (\texttt{v}) counts, directional $S$, and Stage-3 training steps, target-token counts, and observed losses by branch across all $60$ worlds (within each branch, copies $A$ and $B$ receive bit-identical batches).}
\label{tab:app_p33_branches}
\begin{mdata}{llcccccc}
Cohort & Branch & S2 $G$ & $G\land H$ (Rate) & Learn12 (Verb.) & $S_{\mathrm{all6}}$ (Dir/Comp) & Stp/Tok & Loss \\
\midrule
Gemma-3 & \texttt{ext\_neutral\_g0} & 184/192 & 0 (0.000) & 0/192 (0v) & +0.000 (+0.00/+0.00) & 48/3008 & 1.29$\to$0.00 \\
Gemma-3 & \texttt{gamma\_alt\_d\_g4} & 184/192 & 93 (0.484) & 93/192 (46v) & +0.756 (+0.75/+0.76) & 48/1913 & 2.91$\to$0.04 \\
Gemma-3 & \texttt{gamma\_c\_same\_g4} & 184/192 & 11 (0.057) & 11/192 (7v) & +0.400 (+0.29/+0.61) & 48/1913 & 1.49$\to$0.05 \\
Gemma-3 & \texttt{heldout\_triple\_g0} & 184/192 & 0 (0.000) & 0/192 (0v) & +0.066 (+0.07/+0.05) & 48/1970 & 1.37$\to$0.05 \\
Gemma-3 & \texttt{irrel\_c\_echo\_g4} & 184/192 & 103 (0.536) & 103/192 (56v) & +0.792 (+0.82/+0.73) & 48/1913 & 1.38$\to$0.05 \\
Gemma-3 & \texttt{rehearsed\_g0} & 184/192 & 100 (0.521) & 100/192 (57v) & +0.802 (+0.83/+0.76) & 48/1969 & 1.66$\to$0.05 \\
Gemma-3 & \texttt{sep\_fields\_g0} & 184/192 & 18 (0.094) & 18/192 (12v) & +0.694 (+0.78/+0.53) & 48/2029 & 1.48$\to$0.03 \\
Llama-3.1 & \texttt{ext\_neutral\_g0} & 178/192 & 0 (0.000) & 0/189 (0v) & +0.000 (+0.00/+0.00) & 48/3607 & 0.75$\to$0.00 \\
Llama-3.1 & \texttt{gamma\_alt\_d\_g4} & 178/192 & 47 (0.245) & 47/189 (23v) & +0.630 (+0.60/+0.69) & 48/2096 & 2.54$\to$0.02 \\
Llama-3.1 & \texttt{gamma\_c\_same\_g4} & 178/192 & 15 (0.078) & 15/189 (10v) & +0.423 (+0.34/+0.58) & 48/2096 & 1.22$\to$0.02 \\
Llama-3.1 & \texttt{heldout\_triple\_g0} & 178/192 & 0 (0.000) & 0/189 (0v) & +0.053 (+0.05/+0.06) & 48/2212 & 1.11$\to$0.03 \\
Llama-3.1 & \texttt{irrel\_c\_echo\_g4} & 178/192 & 72 (0.375) & 72/189 (35v) & +0.732 (+0.74/+0.71) & 48/2096 & 1.29$\to$0.02 \\
Llama-3.1 & \texttt{rehearsed\_g0} & 178/192 & 67 (0.349) & 67/189 (33v) & +0.722 (+0.76/+0.65) & 48/2204 & 1.23$\to$0.02 \\
Llama-3.1 & \texttt{sep\_fields\_g0} & 178/192 & 45 (0.234) & 45/189 (25v) & +0.713 (+0.78/+0.58) & 48/2312 & 1.20$\to$0.02 \\
Qwen3-4B & \texttt{ext\_neutral\_g0} & 188/192 & 0 (0.000) & 0/190 (0v) & +0.000 (+0.00/+0.00) & 48/3688 & 0.55$\to$0.00 \\
Qwen3-4B & \texttt{gamma\_alt\_d\_g4} & 188/192 & 66 (0.344) & 65/190 (13v) & +0.707 (+0.70/+0.72) & 48/2118 & 2.64$\to$0.03 \\
Qwen3-4B & \texttt{gamma\_c\_same\_g4} & 188/192 & 15 (0.078) & 15/190 (4v) & +0.381 (+0.29/+0.56) & 48/2118 & 1.20$\to$0.03 \\
Qwen3-4B & \texttt{heldout\_triple\_g0} & 188/192 & 0 (0.000) & 0/190 (0v) & +0.048 (+0.05/+0.05) & 48/2234 & 1.15$\to$0.02 \\
Qwen3-4B & \texttt{irrel\_c\_echo\_g4} & 188/192 & 104 (0.542) & 103/190 (42v) & +0.818 (+0.84/+0.78) & 48/2118 & 1.18$\to$0.04 \\
Qwen3-4B & \texttt{rehearsed\_g0} & 188/192 & 111 (0.578) & 110/190 (33v) & +0.835 (+0.85/+0.80) & 48/2226 & 1.39$\to$0.03 \\
Qwen3-4B & \texttt{sep\_fields\_g0} & 188/192 & 106 (0.552) & 105/190 (36v) & +0.811 (+0.81/+0.81) & 48/2310 & 1.07$\to$0.02 \\
Llama Disj. & \texttt{gamma\_c\_disjoint\_g4} & 192/192 & 107 (0.557) & 105/187 (48v) & +0.786 (+0.81/+0.74) & 48/2093 & 1.40$\to$0.02 \\
Llama Disj. & \texttt{rehearsed\_g0} & 192/192 & 110 (0.573) & 108/187 (49v) & +0.813 (+0.83/+0.79) & 48/2195 & 1.25$\to$0.02 \\
Qwen3 Disj. & \texttt{gamma\_c\_disjoint\_g4} & 191/192 & 119 (0.620) & 118/191 (44v) & +0.797 (+0.79/+0.81) & 48/2120 & 1.29$\to$0.03 \\
Qwen3 Disj. & \texttt{rehearsed\_g0} & 191/192 & 117 (0.609) & 116/191 (35v) & +0.776 (+0.76/+0.81) & 48/2222 & 1.40$\to$0.03 \\
\end{mdata}
\end{table}

\begin{table}[h]
\centering
\caption{Audited \texttt{P33 / E61} Stage-2 prefix clamping on frozen \texttt{sub\_c\_full\_graph} states: full sample ($768$ sets/family) vs.\ $4$-way equal-token-length subset (\texttt{Eq4} in parentheses) and exact greedy $C$ counts. Exploratory retrospective alphabetical blind scoring under shared \texttt{c\_profile} (\texttt{study-33/reanalyze33\_audit.py}) identifies $478/550$ (86.9\%: $163/188$, $147/178$, $168/184$) on $G$, $497/576$ overall, $844/1100$ single-copy on $G$, and $218/272$ on $G\land\neg H$.}
\label{tab:app_e61_clamp}
\begin{mdata}{llccc}
Model (Eq4 Sets) & Forced Prefix & Mean $\log p$ (Own/Opp/$C$) & $\Delta\log p$ Full (Eq4) & Greedy Emits $C$ \\
\midrule
Qwen3-4B (192/768) & \texttt{own\_profile} & -10.05/-16.42/-0.03 & +6.37 (+5.57) & 760/768 (99.0\%) \\
Qwen3-4B (192/768) & \texttt{opp\_profile} & -13.29/-12.87/-0.02 & -0.42 (+0.51) & 760/768 (99.0\%) \\
Qwen3-4B (192/768) & \texttt{c\_profile} & -13.78/-17.03/-0.01 & +3.25 (+3.12) & 767/768 (99.9\%) \\
Qwen3-4B (192/768) & \texttt{neutral\_profile} & -12.15/-15.56/-0.01 & +3.41 (+3.16) & 765/768 (99.6\%) \\
Llama-3.1 (192/768) & \texttt{own\_profile} & -9.19/-17.00/-0.06 & +7.81 (+7.90) & 754/768 (98.2\%) \\
Llama-3.1 (192/768) & \texttt{opp\_profile} & -14.73/-11.00/-0.05 & -3.73 (-3.05) & 757/768 (98.6\%) \\
Llama-3.1 (192/768) & \texttt{c\_profile} & -15.32/-17.71/-0.00 & +2.39 (+2.79) & 768/768 (100.0\%) \\
Llama-3.1 (192/768) & \texttt{neutral\_profile} & -13.02/-15.83/-0.01 & +2.81 (+3.21) & 765/768 (99.6\%) \\
Gemma-3 (576/768) & \texttt{own\_profile} & -10.20/-16.04/-0.02 & +5.84 (+5.62) & 762/768 (99.2\%) \\
Gemma-3 (576/768) & \texttt{opp\_profile} & -13.09/-13.13/-0.01 & +0.04 (+0.40) & 765/768 (99.6\%) \\
Gemma-3 (576/768) & \texttt{c\_profile} & -13.71/-16.84/-0.00 & +3.12 (+3.18) & 768/768 (100.0\%) \\
Gemma-3 (576/768) & \texttt{neutral\_profile} & -12.31/-15.69/-0.00 & +3.38 (+3.39) & 768/768 (100.0\%) \\
\end{mdata}
\end{table}

\begin{table}[h]
\centering
\caption{Confirmatory \texttt{Series P34} (\texttt{E63--E64}, $76$ worlds) branch ledger: Stage-2 $G$, six-form target return $G\land H$ (\texttt{v} = verbatim), $S_{\mathrm{all6}}$ / unseen natural-prose $S_{\mathrm{nat}}$, charter attribute accuracy, auxiliary Stage-3 learning / \texttt{Open} retention, and Stage-3 steps/target tokens.}
\label{tab:app_p34_branches}
\begin{mdata}{llcccccc}
Cohort & Branch & S2 $G$ & $G\land H$ (Verb.) & $S_{\mathrm{all6}}$/$S_{\mathrm{nat}}$ & Attr. & Aux/Open & Stp/Tok \\
\midrule
Gemma-3 (2:2) & \texttt{ext\_neutral} & 181/192 & 0 (0v) & +0.000/+0.00 & 0\% & --/100\% & 48/3013 \\
Gemma-3 (2:2) & \texttt{co\_edited\_fam} & 181/192 & 116 (73v) & +0.789/+0.77 & 81\% & 100\%/100\% & 48/1961 \\
Gemma-3 (2:2) & \texttt{unedited\_fam} & 181/192 & 23 (11v) & +0.371/+0.32 & 55\% & 100\%/100\% & 48/1961 \\
Gemma-3 (2:2) & \texttt{heldout\_triple} & 181/192 & 0 (0v) & +0.091/+0.08 & 14\% & --/-- & 48/1957 \\
Gemma-3 (2:2) & \texttt{novel\_towns} & 181/192 & 20 (5v) & +0.426/+0.40 & 49\% & 99\%/100\% & 48/1961 \\
Gemma-3 (2:2) & \texttt{step\_sep\_fields} & 181/192 & 41 (24v) & +0.697/+0.76 & 59\% & 99\%/100\% & 48/2021 \\
Gemma-3 (2:2) & \texttt{swapped\_fam} & 181/192 & 32 (23v) & +0.518/+0.55 & 66\% & 89\%/100\% & 48/1961 \\
Llama-3.1 (2:2) & \texttt{ext\_neutral} & 192/256 & 0 (0v) & -0.000/+0.00 & 1\% & --/100\% & 48/3603 \\
Llama-3.1 (2:2) & \texttt{co\_edited\_fam} & 192/256 & 80 (61v) & +0.739/+0.74 & 75\% & 100\%/100\% & 48/2209 \\
Llama-3.1 (2:2) & \texttt{unedited\_fam} & 192/256 & 21 (8v) & +0.403/+0.35 & 53\% & 100\%/100\% & 48/2209 \\
Llama-3.1 (2:2) & \texttt{heldout\_triple} & 192/256 & 0 (0v) & +0.080/+0.05 & 17\% & --/-- & 48/2203 \\
Llama-3.1 (2:2) & \texttt{novel\_towns} & 192/256 & 2 (1v) & +0.274/+0.24 & 43\% & 97\%/98\% & 48/2209 \\
Llama-3.1 (2:2) & \texttt{step\_sep\_fields} & 192/256 & 37 (23v) & +0.696/+0.78 & 48\% & 97\%/100\% & 48/2317 \\
Llama-3.1 (2:2) & \texttt{swapped\_fam} & 192/256 & 29 (20v) & +0.433/+0.42 & 63\% & 95\%/100\% & 48/2209 \\
Qwen3-4B (2:2) & \texttt{ext\_neutral} & 82/192 & 0 (0v) & +0.000/+0.01 & 1\% & --/96\% & 48/3717 \\
Qwen3-4B (2:2) & \texttt{co\_edited\_fam} & 82/192 & 38 (24v) & +0.744/+0.75 & 73\% & 96\%/95\% & 48/2237 \\
Qwen3-4B (2:2) & \texttt{unedited\_fam} & 82/192 & 5 (1v) & +0.334/+0.29 & 50\% & 96\%/95\% & 48/2237 \\
Qwen3-4B (2:2) & \texttt{heldout\_triple} & 82/192 & 0 (0v) & +0.112/+0.08 & 18\% & --/-- & 48/2231 \\
Qwen3-4B (2:2) & \texttt{novel\_towns} & 82/192 & 4 (3v) & +0.348/+0.35 & 45\% & 92\%/95\% & 48/2237 \\
Qwen3-4B (2:2) & \texttt{step\_sep\_fields} & 82/192 & 35 (19v) & +0.751/+0.76 & 65\% & 93\%/95\% & 48/2321 \\
Qwen3-4B (2:2) & \texttt{swapped\_fam} & 82/192 & 17 (8v) & +0.499/+0.54 & 60\% & 91\%/95\% & 48/2237 \\
Llama-3.1 (i.i.d.) & \texttt{ext\_neutral} & 121/192 & 0 (0v) & +0.000/+0.00 & 2\% & --/100\% & 48/3603 \\
Llama-3.1 (i.i.d.) & \texttt{co\_edited\_fam} & 121/192 & 45 (35v) & +0.770/+0.76 & 73\% & 100\%/100\% & 48/2209 \\
Llama-3.1 (i.i.d.) & \texttt{unedited\_fam} & 121/192 & 16 (4v) & +0.421/+0.40 & 48\% & 100\%/100\% & 48/2209 \\
Llama-3.1 (i.i.d.) & \texttt{heldout\_triple} & 121/192 & 0 (0v) & +0.142/+0.12 & 19\% & --/-- & 48/2203 \\
Llama-3.1 (i.i.d.) & \texttt{novel\_towns} & 121/192 & 6 (6v) & +0.375/+0.36 & 43\% & 99\%/100\% & 48/2209 \\
Llama-3.1 (i.i.d.) & \texttt{step\_sep\_fields} & 121/192 & 25 (15v) & +0.727/+0.74 & 54\% & 99\%/100\% & 48/2317 \\
Llama-3.1 (i.i.d.) & \texttt{swapped\_fam} & 121/192 & 14 (8v) & +0.389/+0.37 & 56\% & 96\%/100\% & 48/2209 \\
Qwen3-4B (i.i.d.) & \texttt{ext\_neutral} & 124/192 & 0 (0v) & +0.000/+0.00 & 1\% & --/100\% & 48/3703 \\
Qwen3-4B (i.i.d.) & \texttt{co\_edited\_fam} & 124/192 & 52 (28v) & +0.734/+0.74 & 74\% & 99\%/99\% & 48/2234 \\
Qwen3-4B (i.i.d.) & \texttt{unedited\_fam} & 124/192 & 18 (6v) & +0.440/+0.38 & 54\% & 99\%/99\% & 48/2234 \\
Qwen3-4B (i.i.d.) & \texttt{heldout\_triple} & 124/192 & 1 (1v) & +0.122/+0.10 & 18\% & --/-- & 48/2228 \\
Qwen3-4B (i.i.d.) & \texttt{novel\_towns} & 124/192 & 8 (2v) & +0.391/+0.38 & 47\% & 94\%/99\% & 48/2234 \\
Qwen3-4B (i.i.d.) & \texttt{step\_sep\_fields} & 124/192 & 61 (32v) & +0.728/+0.74 & 72\% & 97\%/99\% & 48/2318 \\
Qwen3-4B (i.i.d.) & \texttt{swapped\_fam} & 124/192 & 28 (15v) & +0.491/+0.51 & 63\% & 94\%/99\% & 48/2234 \\
Pythia-1.4B (Full) & \texttt{ext\_neutral} & 103/192 & 0 (0v) & +0.000/+0.00 & 1\% & --/100\% & 48/3580 \\
Pythia-1.4B (Full) & \texttt{co\_edited\_fam} & 103/192 & 44 (24v) & +0.725/+0.71 & 77\% & 100\%/100\% & 48/2356 \\
Pythia-1.4B (Full) & \texttt{unedited\_fam} & 103/192 & 5 (2v) & +0.293/+0.25 & 57\% & 100\%/100\% & 48/2356 \\
Pythia-1.4B (Full) & \texttt{heldout\_triple} & 103/192 & 0 (0v) & +0.039/+0.02 & 29\% & --/-- & 48/2344 \\
Pythia-1.4B (Full) & \texttt{novel\_towns} & 103/192 & 13 (5v) & +0.411/+0.37 & 59\% & 96\%/100\% & 48/2356 \\
Pythia-1.4B (Full) & \texttt{step\_sep\_fields} & 103/192 & 0 (0v) & +0.506/+0.74 & 0\% & 97\%/100\% & 48/2473 \\
Pythia-1.4B (Full) & \texttt{swapped\_fam} & 103/192 & 31 (12v) & +0.536/+0.57 & 69\% & 98\%/100\% & 48/2356 \\
\end{mdata}
\end{table}

\begin{table}[h]
\centering
\caption{Confirmatory \texttt{Series P34} unrounded step-down Holm--Bonferroni ($m=6$/cohort, $\mathrm{FWER}=0.05$) and \citet{schuirmann1987tost} TOST equivalence ($\delta_{\mathrm{eq}}=\pm 15$~pp) ledger across all $6$ cohorts.}
\label{tab:app_p34_holm_tost}
\begin{mdata}{llcccccc}
Cohort & Hypothesis & Rank & Estimate ($95\%$ CI) & Raw $p$ & Holm $p$ & TOST $p$ & Reject \\
\midrule
Gemma-3 (2:2) & \texttt{H34\_p: CoEd-Novel (GH)} & 1/6 & +0.500 \ci{+0.37}{+0.63} & 0.0005 & 0.0029 & -- & Yes \\
Gemma-3 (2:2) & \texttt{H34\_cp: Novel-Held (GH)} & 6/6 & +0.104 \ci{+0.03}{+0.18} & 0.0156 & 0.0156 & -- & Yes \\
Gemma-3 (2:2) & \texttt{H34\_s1: CoEd-Swap (GH)} & 2/6 & +0.438 \ci{+0.34}{+0.54} & 0.0005 & 0.0029 & -- & Yes \\
Gemma-3 (2:2) & \texttt{H34\_s2: CoEd-Uned (GH)} & 3/6 & +0.484 \ci{+0.40}{+0.57} & 0.0005 & 0.0029 & -- & Yes \\
Gemma-3 (2:2) & \texttt{H34\_s3: CoEd-StepSep (GH)} & 5/6 & +0.391 \ci{+0.18}{+0.60} & 0.0059 & 0.0117 & 0.9851 & Yes \\
Gemma-3 (2:2) & \texttt{H34\_s4: Blind Paired-0.5} & 4/6 & +0.401 \ci{+0.36}{+0.44} & 0.0005 & 0.0029 & -- & Yes \\
Gemma-3 (2:2) & \texttt{TOST: Uned-Novel (GH)} & eq & +0.016 \ci{-0.10}{+0.13} & 0.8438 & -- & 0.0111 & Eq \\
Llama-3.1 (2:2) & \texttt{H34\_p: CoEd-Novel (GH)} & 1/6 & +0.305 \ci{+0.25}{+0.36} & 3.05e-05 & 0.0002 & -- & Yes \\
Llama-3.1 (2:2) & \texttt{H34\_cp: Novel-Held (GH)} & 6/6 & +0.008 \ci{-0.00}{+0.02} & 0.5000 & 0.5000 & -- & No \\
Llama-3.1 (2:2) & \texttt{H34\_s1: CoEd-Swap (GH)} & 3/6 & +0.199 \ci{+0.13}{+0.26} & 6.10e-05 & 0.0002 & -- & Yes \\
Llama-3.1 (2:2) & \texttt{H34\_s2: CoEd-Uned (GH)} & 4/6 & +0.230 \ci{+0.16}{+0.30} & 6.10e-05 & 0.0002 & -- & Yes \\
Llama-3.1 (2:2) & \texttt{H34\_s3: CoEd-StepSep (GH)} & 5/6 & +0.168 \ci{+0.04}{+0.30} & 0.0189 & 0.0377 & 0.6156 & Yes \\
Llama-3.1 (2:2) & \texttt{H34\_s4: Blind Paired-0.5} & 2/6 & +0.305 \ci{+0.24}{+0.37} & 3.05e-05 & 0.0002 & -- & Yes \\
Llama-3.1 (2:2) & \texttt{TOST: Uned-Novel (GH)} & eq & +0.074 \ci{+0.04}{+0.11} & 0.0020 & -- & 0.0002 & Eq \\
Qwen3-4B (2:2) & \texttt{H34\_p: CoEd-Novel (GH)} & 2/6 & +0.177 \ci{+0.05}{+0.30} & 0.0078 & 0.0391 & -- & Yes \\
Qwen3-4B (2:2) & \texttt{H34\_cp: Novel-Held (GH)} & 5/6 & +0.021 \ci{-0.01}{+0.05} & 0.2500 & 0.5000 & -- & No \\
Qwen3-4B (2:2) & \texttt{H34\_s1: CoEd-Swap (GH)} & 4/6 & +0.109 \ci{-0.02}{+0.24} & 0.1250 & 0.3750 & -- & No \\
Qwen3-4B (2:2) & \texttt{H34\_s2: CoEd-Uned (GH)} & 3/6 & +0.172 \ci{+0.05}{+0.29} & 0.0078 & 0.0391 & -- & Yes \\
Qwen3-4B (2:2) & \texttt{H34\_s3: CoEd-StepSep (GH)} & 6/6 & +0.016 \ci{-0.07}{+0.11} & 0.9688 & 0.9688 & 0.0036 & No \\
Qwen3-4B (2:2) & \texttt{H34\_s4: Blind Paired-0.5} & 1/6 & +0.328 \ci{+0.25}{+0.40} & 0.0005 & 0.0029 & -- & Yes \\
Qwen3-4B (2:2) & \texttt{TOST: Uned-Novel (GH)} & eq & +0.005 \ci{-0.02}{+0.03} & 1.0000 & -- & 3.81e-09 & Eq \\
Llama-3.1 (i.i.d.) & \texttt{H34\_p: CoEd-Novel (GH)} & 2/6 & +0.203 \ci{+0.09}{+0.32} & 0.0020 & 0.0098 & -- & Yes \\
Llama-3.1 (i.i.d.) & \texttt{H34\_cp: Novel-Held (GH)} & 5/6 & +0.031 \ci{+0.00}{+0.06} & 0.0625 & 0.1250 & -- & No \\
Llama-3.1 (i.i.d.) & \texttt{H34\_s1: CoEd-Swap (GH)} & 3/6 & +0.161 \ci{+0.06}{+0.27} & 0.0117 & 0.0469 & -- & Yes \\
Llama-3.1 (i.i.d.) & \texttt{H34\_s2: CoEd-Uned (GH)} & 4/6 & +0.151 \ci{+0.03}{+0.27} & 0.0254 & 0.0762 & -- & No \\
Llama-3.1 (i.i.d.) & \texttt{H34\_s3: CoEd-StepSep (GH)} & 6/6 & +0.104 \ci{-0.03}{+0.24} & 0.1465 & 0.1465 & 0.2415 & No \\
Llama-3.1 (i.i.d.) & \texttt{H34\_s4: Blind Paired-0.5} & 1/6 & +0.375 \ci{+0.33}{+0.42} & 0.0005 & 0.0029 & -- & Yes \\
Llama-3.1 (i.i.d.) & \texttt{TOST: Uned-Novel (GH)} & eq & +0.052 \ci{-0.02}{+0.12} & 0.2188 & -- & 0.0059 & Eq \\
Qwen3-4B (i.i.d.) & \texttt{H34\_p: CoEd-Novel (GH)} & 2/6 & +0.229 \ci{+0.14}{+0.32} & 0.0010 & 0.0049 & -- & Yes \\
Qwen3-4B (i.i.d.) & \texttt{H34\_cp: Novel-Held (GH)} & 5/6 & +0.036 \ci{+0.00}{+0.07} & 0.0625 & 0.1250 & -- & No \\
Qwen3-4B (i.i.d.) & \texttt{H34\_s1: CoEd-Swap (GH)} & 4/6 & +0.125 \ci{+0.06}{+0.19} & 0.0059 & 0.0176 & -- & Yes \\
Qwen3-4B (i.i.d.) & \texttt{H34\_s2: CoEd-Uned (GH)} & 3/6 & +0.177 \ci{+0.08}{+0.27} & 0.0020 & 0.0078 & -- & Yes \\
Qwen3-4B (i.i.d.) & \texttt{H34\_s3: CoEd-StepSep (GH)} & 6/6 & -0.047 \ci{-0.13}{+0.04} & 0.3359 & 0.3359 & 0.0108 & No \\
Qwen3-4B (i.i.d.) & \texttt{H34\_s4: Blind Paired-0.5} & 1/6 & +0.344 \ci{+0.29}{+0.40} & 0.0005 & 0.0029 & -- & Yes \\
Qwen3-4B (i.i.d.) & \texttt{TOST: Uned-Novel (GH)} & eq & +0.052 \ci{-0.02}{+0.13} & 0.2031 & -- & 0.0078 & Eq \\
Pythia-1.4B (Full) & \texttt{H34\_p: CoEd-Novel (S)} & 1/6 & +0.314 \ci{+0.25}{+0.38} & 0.0005 & 0.0029 & -- & Yes \\
Pythia-1.4B (Full) & \texttt{H34\_cp: Novel-Held (S)} & 2/6 & +0.372 \ci{+0.31}{+0.43} & 0.0005 & 0.0029 & -- & Yes \\
Pythia-1.4B (Full) & \texttt{H34\_s1: CoEd-Swap (S)} & 6/6 & +0.189 \ci{+0.12}{+0.26} & 0.0010 & 0.0029 & -- & Yes \\
Pythia-1.4B (Full) & \texttt{H34\_s2: CoEd-Uned (S)} & 3/6 & +0.432 \ci{+0.35}{+0.51} & 0.0005 & 0.0029 & -- & Yes \\
Pythia-1.4B (Full) & \texttt{H34\_s3: CoEd-StepSep (S)} & 4/6 & +0.220 \ci{+0.18}{+0.26} & 0.0005 & 0.0029 & 0.9991 & Yes \\
Pythia-1.4B (Full) & \texttt{H34\_s4: Blind Paired-0.5} & 5/6 & +0.396 \ci{+0.36}{+0.43} & 0.0005 & 0.0029 & -- & Yes \\
Pythia-1.4B (Full) & \texttt{TOST: Uned-Novel (GH)} & eq & -0.042 \ci{-0.09}{+0.00} & 0.1250 & -- & 0.0001 & Eq \\
\end{mdata}
\end{table}

\begin{table}[h]
\centering
\caption{Prospective pre-Stage-3 locked blind Stage-2 diagnostic (\texttt{P34 / E65--E66}, $100\%$ $4$-way equal BPE \& \texttt{Seat} index, shared \texttt{c\_profile}): paired $2$-choice across all $1,216$ facts ($1040/1,216=85.5\%$), equal-output $G$ ($682/803=84.9\%$, with $G\land\neg H$ $332/428=77.6\%$ in parentheses vs.\ $G\land H$ $350/375=93.3\%$), $2{:}2$ $4$-town exact blocks, single-copy $K\in\{2,6,12\}$ vs.\ \texttt{control\_u} ($K{=}12$) and $1{,}000$-draw within-triple permutation null, and frozen $|L_0-L_1|\to H$ AUROC among $G$.}
\label{tab:app_e65_blind}
\begin{mdata}{lcccccc}
Cohort & Paired (All) & Paired $G$ ($G\neg H$) & $4$-Town $2{:}2$ & Single $K_{2/6/12}$ & $U_{{K12}}$ / Perm & $|\Delta L|{\to}H$ \\
\midrule
Gemma-3 (2:2) & 173/192 (90.1\%) & 163/181 (50/65) & 46/48 (96\%) & 82\%/79\%/79\% & 44\% / 50.2\% & 0.769 \\
Llama-3.1 (2:2) & 206/256 (80.5\%) & 152/192 (85/112) & 57/64 (89\%) & 72\%/68\%/66\% & 44\% / 50.0\% & 0.620 \\
Qwen3-4B (2:2) & 159/192 (82.8\%) & 66/82 (30/44) & 44/48 (92\%) & 75\%/72\%/70\% & 45\% / 50.2\% & 0.697 \\
Llama-3.1 (i.i.d.) & 168/192 (87.5\%) & 104/121 (61/76) & n/a (i.i.d.) & 75\%/71\%/70\% & 41\% / 58.2\% & 0.594 \\
Qwen3-4B (i.i.d.) & 162/192 (84.4\%) & 103/124 (56/72) & n/a (i.i.d.) & 73\%/70\%/68\% & 48\% / 60.7\% & 0.710 \\
Pythia-1.4B (Full) & 172/192 (89.6\%) & 94/103 (50/59) & 43/48 (90\%) & 81\%/78\%/76\% & 46\% / 50.1\% & 0.810 \\
\end{mdata}
\end{table}

\begin{table}[h]
\centering
\caption{Structural survival grid in \texttt{E40} (world-clustered mean $\text{joint\_own}$ on \texttt{Qwen3-4B}).}
\label{tab:app_e40_cells}
\begin{mdata}{lcccc}
Structure Mode $\times K_{\mathrm{dep}}$ & Worlds $n$ & Mean $\text{joint\_own}$ & $95\%$ $t$-CI & World SD \\
\midrule
\texttt{coupled\_rule\_\_Kdep1} & 12 & 0.594 & \ci{0.304}{0.883} & 0.456 \\
\texttt{coupled\_rule\_\_Kdep12} & 12 & 0.677 & \ci{0.473}{0.882} & 0.322 \\
\texttt{coupled\_rule\_\_Kdep4} & 12 & 0.625 & \ci{0.374}{0.876} & 0.395 \\
\texttt{direct\_repeat\_\_Kdep1} & 12 & 0.552 & \ci{0.339}{0.765} & 0.335 \\
\texttt{direct\_repeat\_\_Kdep12} & 12 & 0.583 & \ci{0.318}{0.849} & 0.417 \\
\texttt{direct\_repeat\_\_Kdep4} & 12 & 0.583 & \ci{0.355}{0.811} & 0.359 \\
\texttt{unrelated\_fields\_\_Kdep1} & 12 & 0.531 & \ci{0.248}{0.815} & 0.446 \\
\texttt{unrelated\_fields\_\_Kdep12} & 12 & 0.594 & \ci{0.354}{0.834} & 0.377 \\
\texttt{unrelated\_fields\_\_Kdep4} & 12 & 0.344 & \ci{0.140}{0.547} & 0.320 \\
\end{mdata}
\end{table}

\begin{table}[h]
\centering
\caption{Out-of-family \texttt{Gemma-3-4B-IT} Brier error vs.\ constant training prevalence (\texttt{E40}, $216$ facts across $12$ worlds).}
\label{tab:app_e40_forecasts}
\begin{mdata}{lccc}
Predictor & Brier (\texttt{q1}) & Brier (Unseen \texttt{q2..q4}) & Skill vs.\ Constant on \texttt{q1} ($95\%$ CI) \\
\midrule
\texttt{pred\_train\_constant} & 0.2433 & 0.2179 & +0.0000 \ci{+0.0000}{+0.0000} \\
\texttt{pred\_M0} & 0.2788 & 0.2481 & -0.0355 \ci{-0.0706}{-0.0004} \\
\texttt{pred\_M1\_struct} & 0.2754 & 0.2440 & -0.0321 \ci{-0.0700}{+0.0058} \\
\texttt{pred\_M1\_geom} & 0.2759 & 0.2464 & -0.0326 \ci{-0.0697}{+0.0045} \\
\texttt{pred\_post\_api\_text} & 0.2433 & 0.2179 & +0.0000 \ci{-0.0000}{+0.0000} \\
\texttt{pred\_post\_logprob\_blind} & 0.2925 & 0.2874 & -0.0491 \ci{-0.1327}{+0.0344} \\
\texttt{pred\_post\_jaccess\_blind} & 0.2954 & 0.2919 & -0.0521 \ci{-0.1352}{+0.0310} \\
\texttt{pred\_post\_oracle\_known} & 0.2247 & 0.2051 & +0.0186 \ci{-0.0197}{+0.0568} \\
\end{mdata}
\end{table}
\clearpage

\section{Mechanisms, Routing Subspaces, Symmetric Provenance, and Cross-Family Forecasts (E40--E43, E49)}
\label{app:u_mechanisms}

\begin{figure}[h]
\centering
\includegraphics[width=0.98\textwidth]{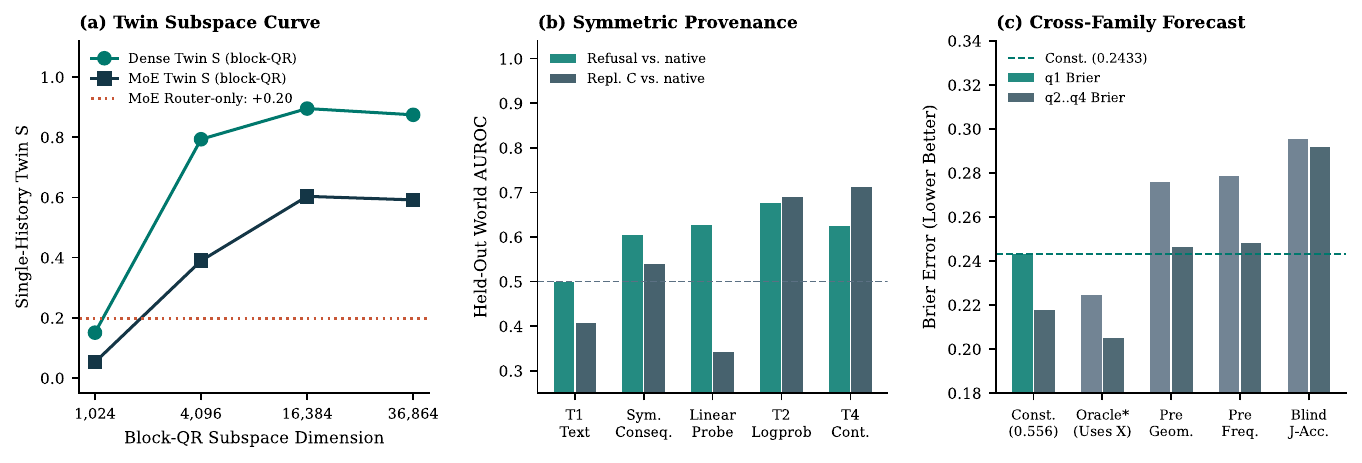}
\caption{Mechanistic, provenance, and cross-family forecasting boundaries (\texttt{E49-A, E49-B, E40}). \textbf{(a)} Single-history twin block-QR subspace dimension curve vs.\ MoE \texttt{router\_only}. \textbf{(b)} Held-out out-of-world provenance AUROC under symmetric consequence templates. \textbf{(c)} Zero-shot out-of-family Brier error on \texttt{Gemma-3-4B-IT} vs.\ training-prevalence constant (\texttt{0.2433}).}
\label{fig:u_external}
\end{figure}

Three supplementary audits delimit static probes, routing subspaces, and cross-family item predictors (Figure~\ref{fig:u_external}). First, in locked zero-shot cross-family forecasting from \texttt{Qwen3-4B} onto \texttt{Gemma-3-4B-IT} (\texttt{E40}, $216$ items, receipt \texttt{31556c732ee0}; Table~\ref{tab:app_e40_forecasts}), constant \texttt{Qwen3-4B} prevalence achieves Brier error $0.2433$ on \texttt{q1}, outperforming pre-edit $M_0$ ($0.2788$), $M_{1,\mathrm{geom}}$ ($0.2759$), and blind \texttt{J-Access} \citep{song2026jaccess} ($0.2954$): item-level recovery difficulty does not transfer zero-shot across model families. Second, on single-history twins $(A,B)$ in matched Dense vs.\ Top-$2$ $16$-MoE models (\texttt{E41, E49-A}, Tables~\ref{tab:app_e41b}--\ref{tab:app_e42}; prompt-copy exceeds weight recall by +0.536), $16$-block permuted QR subspaces recover own histories once $K_{\mathrm{sub}}\ge 4{,}096$ (+0.874 Dense, +0.592 MoE at $K_{\mathrm{sub}}=36{,}864$ vs.\ MoE \texttt{router\_only} +0.198, $n=8$ worlds). Third, equalizing consequence degree (\texttt{E43, E49-B}, Table~\ref{tab:app_e49b}, fixing the $0.619$ unmatched trap) collapses out-of-world static consequence and linear-probe \citep{goel2026auditing} provenance ($\mathrm{AUROC}=0.604$/$0.540$ and $0.627$/$0.343$), whereas target log-probabilities ($0.676$/$0.690$) and continuation ($0.624$/$0.713$; held-out twin $A$ vs.\ $B$ orientation $\mathrm{AUROC}=0.833$ and $0.813$) transfer.

\begin{table}[h]
\centering
\caption{Audited \texttt{E41-B} decomposition on the $50/50$ dual-history coexistence model ($24$-block permuted QR basis at $K=36{,}864$).}
\label{tab:app_e41b}
\begin{mdata}{llccccc}
Arch. & Arm & Non-Ref. & $A$/$B$ Share & Other & Signed $A{-}B$ ($95\%$ CI) & $\Gamma$ Ref. \\
\midrule
Dense & \texttt{frozen} & 0.0\% & 0.0\%/0.0\% & 0.0\% & +0.000 \ci{+0.00}{+0.00} & 100.0\% \\
Dense & \texttt{full\_ft} & 77.6\% & 41.1\%/36.3\% & 0.2\% & +0.049 \ci{-0.17}{+0.27} & 100.0\% \\
Dense & \texttt{matched\_non\_router} & 17.4\% & 11.3\%/6.1\% & 0.0\% & +0.052 \ci{+0.00}{+0.10} & 97.0\% \\
Dense & \texttt{random\_subspace\_k} & 99.8\% & 44.4\%/55.0\% & 0.3\% & -0.106 \ci{-0.41}{+0.20} & 100.0\% \\
MoE-16 & \texttt{frozen} & 0.0\% & 0.0\%/0.0\% & 0.0\% & +0.000 \ci{+0.00}{+0.00} & 100.0\% \\
MoE-16 & \texttt{full\_ft} & 95.3\% & 49.1\%/45.7\% & 0.5\% & +0.035 \ci{-0.22}{+0.29} & 100.0\% \\
MoE-16 & \texttt{matched\_non\_router} & 56.1\% & 26.2\%/27.6\% & 2.3\% & -0.014 \ci{-0.18}{+0.15} & 92.5\% \\
MoE-16 & \texttt{random\_subspace\_k} & 99.5\% & 48.3\%/51.2\% & 0.0\% & -0.030 \ci{-0.18}{+0.12} & 97.4\% \\
MoE-16 & \texttt{router\_category\_swap} & 3.1\% & 1.7\%/1.4\% & 0.0\% & +0.003 \ci{-0.02}{+0.03} & 10.4\% \\
MoE-16 & \texttt{router\_only} & 65.1\% & 35.4\%/28.6\% & 1.0\% & +0.068 \ci{-0.10}{+0.24} & 93.9\% \\
\end{mdata}
\end{table}

\begin{table}[h]
\centering
\caption{True single-history twin subspace dimension curve (\texttt{E49-A}, $16$-block permuted QR bases, $2$ bases/$K_{\mathrm{sub}}$, $n=8$ worlds).}
\label{tab:app_e49a}
\begin{mdata}{llccccc}
Arch. & Arm / Dimension & Non-Ref. & Twin $S$ ($95\%$ CI) & Joint Own & Other & $\Gamma$ Ref. \\
\midrule
Dense & \texttt{frozen} & 0.0\% & +0.000 \ci{+0.00}{+0.00} & 0.0\% & 0.0\% & 100.0\% \\
Dense & \texttt{full\_ft} & 97.7\% & +0.839 \ci{+0.79}{+0.89} & 82.1\% & 0.0\% & 100.0\% \\
Dense & \texttt{qr\_subspace\_1024\_2basis\_mean} & 17.8\% & +0.151 \ci{-0.01}{+0.31} & 0.0\% & 0.1\% & 96.2\% \\
Dense & \texttt{qr\_subspace\_4096\_2basis\_mean} & 93.9\% & +0.793 \ci{+0.67}{+0.92} & 74.0\% & 0.4\% & 97.6\% \\
Dense & \texttt{qr\_subspace\_16384\_2basis\_mean} & 98.9\% & +0.895 \ci{+0.86}{+0.93} & 88.4\% & 0.1\% & 99.9\% \\
Dense & \texttt{qr\_subspace\_36864\_2basis\_mean} & 98.9\% & +0.874 \ci{+0.83}{+0.92} & 86.5\% & 0.0\% & 100.0\% \\
MoE-16 & \texttt{frozen} & 0.0\% & +0.000 \ci{+0.00}{+0.00} & 0.0\% & 0.0\% & 100.0\% \\
MoE-16 & \texttt{full\_ft} & 98.0\% & +0.600 \ci{+0.53}{+0.67} & 60.9\% & 0.3\% & 99.7\% \\
MoE-16 & \texttt{router\_only\_36864} & 30.0\% & +0.198 \ci{+0.05}{+0.35} & 6.8\% & 0.0\% & 93.4\% \\
MoE-16 & \texttt{qr\_subspace\_1024\_2basis\_mean} & 11.6\% & +0.053 \ci{-0.02}{+0.12} & 0.3\% & 0.6\% & 96.1\% \\
MoE-16 & \texttt{qr\_subspace\_4096\_2basis\_mean} & 76.2\% & +0.389 \ci{+0.24}{+0.53} & 28.8\% & 1.6\% & 90.0\% \\
MoE-16 & \texttt{qr\_subspace\_16384\_2basis\_mean} & 94.8\% & +0.603 \ci{+0.52}{+0.69} & 59.1\% & 0.9\% & 96.7\% \\
MoE-16 & \texttt{qr\_subspace\_36864\_2basis\_mean} & 95.7\% & +0.592 \ci{+0.51}{+0.68} & 59.8\% & 0.2\% & 97.5\% \\
\end{mdata}
\end{table}

\begin{table}[h]
\centering
\caption{Six-field whole-biography coexistence unprompted vs.\ neutral edition cue (\texttt{E42}).}
\label{tab:app_e42}
\begin{mdata}{llccccc}
Arch. & Condition & Field $A/B$ & All-$6$ Coh. & Shuf.\ Null & Chimeric & All-$3$ Conseq. \\
\midrule
Dense & \texttt{cue\_II\_natural} & 1.3\%/98.7\% & 92.7\% & 92.5\% & 7.3\% & 99.0\% \\
Dense & \texttt{cue\_I\_natural} & 98.0\%/2.0\% & 89.1\% & 88.9\% & 10.9\% & 96.4\% \\
Dense & \texttt{unprompted\_natural} & 49.6\%/50.4\% & 3.1\% & 3.0\% & 96.9\% & 21.9\% \\
MoE-16 & \texttt{cue\_II\_natural} & 13.9\%/86.1\% & 60.4\% & 44.8\% & 39.6\% & 71.9\% \\
MoE-16 & \texttt{cue\_I\_natural} & 87.0\%/12.8\% & 60.4\% & 46.1\% & 38.5\% & 74.5\% \\
MoE-16 & \texttt{unprompted\_diag\_mask\_half1} & 42.9\%/43.0\% & 4.7\% & 1.8\% & 89.1\% & 12.0\% \\
MoE-16 & \texttt{unprompted\_diag\_mask\_half2} & 40.4\%/35.8\% & 2.6\% & 1.3\% & 81.2\% & 7.3\% \\
MoE-16 & \texttt{unprompted\_natural} & 51.4\%/48.6\% & 7.8\% & 3.1\% & 92.2\% & 25.0\% \\
\end{mdata}
\end{table}

\begin{table}[h]
\centering
\caption{Symmetric-template randomized provenance and out-of-world classifier transfer (\texttt{E49-B}, \texttt{Qwen3-4B}, $n=8$ worlds: fit $1..4 \to$ test $5..8$).}
\label{tab:app_e49b}
\begin{mdata}{llccccc}
Scope & Policy & T1 Text & Sym.\ Conseq. & Goel26 Probe & T2 Logprob & T4 Cont.\ (Acc.) \\
\midrule
Pooled (8w) & \texttt{refusal} & 0.500 & 0.583 & 0.821 & 0.678 & 0.557 (50.0\%) \\
Pooled (8w) & \texttt{substitution} & 0.523 & 0.527 & 0.652 & 0.682 & 0.659 (62.5\%) \\
Held-out (4->4) & \texttt{refusal} & 0.500 & 0.604 & 0.627 & 0.676 & 0.624 (56.2\%) \\
Held-out (4->4) & \texttt{substitution} & 0.406 & 0.540 & 0.343 & 0.690 & 0.713 (68.8\%) \\
\end{mdata}
\end{table}
\clearpage

\section{External Validity: 31B--120B Natural Pretrained Survival, Vendor Audits, Archival Facts, and Seven Clean-Room Oracles (E67--E70, E48, E44-B, E45..E70)}
\label{app:u_external}

\begin{figure}[h]
\centering
\includegraphics[width=0.98\textwidth]{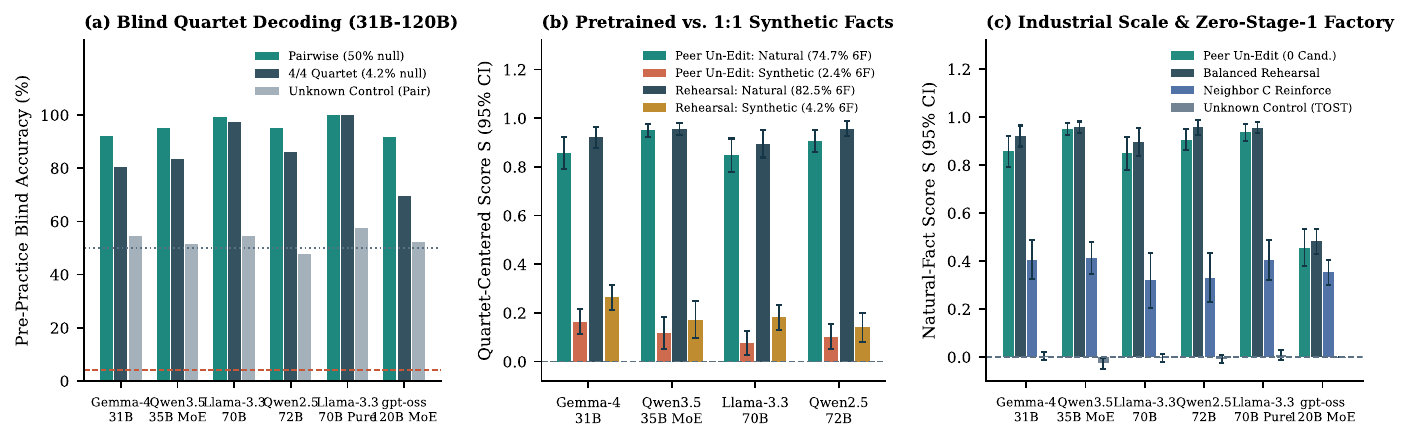}
\caption{Confirmatory \texttt{Series P35} ($72$ worlds across five $31\text{B--}120\text{B}$ open-weight model families). \textbf{(a)} Pre-Stage-3 locked blind quartet decoding ($100\%$ $4$-way equal BPE prefix lengths, shared five-field \texttt{Profile(C)}). \textbf{(b)} Within-checkpoint pretrained natural knowledge vs.\ $1{:}1$ answer-token-matched newly taught synthetic facts under candidate-free \texttt{peer\_unedit\_only\_g0} and \texttt{balanced\_rehearsal\_g0} ($31\text{B--}72\text{B}$). \textbf{(c)} Continuation branches across all six industrial cohorts, including zero-Stage-1 factory \texttt{Llama-3.3-70B-Instruct} and \texttt{gpt-oss-120b}.}
\label{fig:app_p35}
\end{figure}

\begin{figure}[h]
\centering
\includegraphics[width=0.74\textwidth]{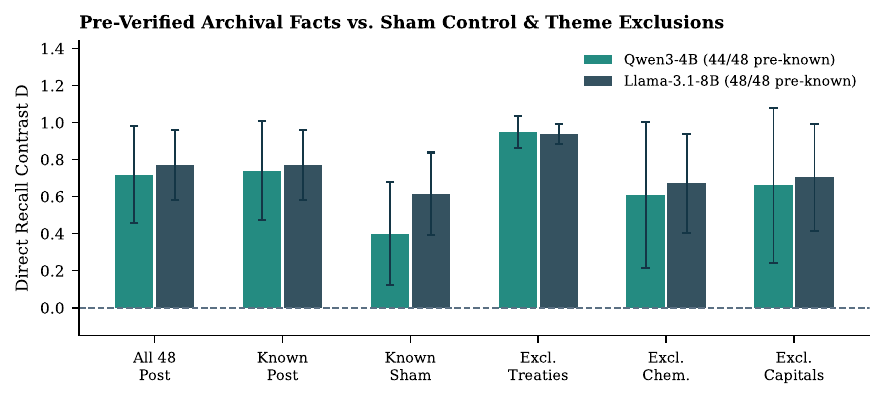}
\caption{Recovery contrast $D$ on $48$ pre-verified archival facts across all items, pre-verified \texttt{known} items, step-matched \texttt{sham}, and single-theme exclusions (\texttt{E48}).}
\label{fig:app_e48}
\end{figure}

Tables~\ref{tab:app_p35_branches}--\ref{tab:app_e69_vendor} and Figure~\ref{fig:app_p35} report the complete $8$\,pt ledgers for externally preregistered \texttt{Series P35} (\texttt{E67--E70}, \locksha{b43c73b2}{3bad3ae0c34e}; all $28/28$ hypotheses rejected at Holm $\mathrm{FWER}=0.05$). Across the $576$ answer-matched pairs in \texttt{E67} (\texttt{peer\_unedit\_only\_g0}, \texttt{p35\_per\_fact\_6form\_ledger.csv}), $417$ pairs recovered only the natural fact, $1$ only the synthetic fact, $13$ both, and $145$ neither (geography $161$ vs.\ $8$ of $192$, chemistry $158$ vs.\ $2$ of $192$, science/culture $111$ vs.\ $4$ of $192$; $475/576$ vs.\ $24/576$ under \texttt{balanced\_rehearsal\_g0}); post-hoc equal weighting across all $60$ distinct real answers yields 75.38\% vs.\ 2.68\% (natural $>$ synthetic in $60/60$ answer groups, vs.\ 74.65\% and 2.43\% equal-item-weighted). Across all six \texttt{E67--E68} cohorts ($864$ natural slots), uncoupled single-slot $1$-of-$12$ (\texttt{k12\_top1}) accuracy is 173/864 (20.0\%) under \texttt{c\_profile} and 550/864 (63.7\%) under \texttt{neutral\_profile} (vs.\ 1,237/1,296 = 95.4\% pairwise with known quartet candidates). Table~\ref{tab:app_e48} and Figure~\ref{fig:app_e48} report \texttt{E48} across all $48$ archival facts ($44/48$ [$43$ unique] on \texttt{Qwen3-4B}, $48/48$ [$47$ unique] on \texttt{Meta-Llama-3.1-8B}: $D_{\mathrm{post,known}}=+0.740$ [\ci{+0.471}{+1.008}; exclusions +0.949, +0.609, +0.661] and +0.771 [\ci{+0.583}{+0.959}] vs.\ \texttt{sham} +0.399/+0.615, paired \texttt{post - sham} +0.340 and +0.156). Table~\ref{tab:app_e44b} reports the $8$-model multilingual observational audit (\texttt{E44-B}, $1{,}920$ generations; $5/1{,}920$ explicit refusals all on \texttt{p01}). Saved-generation clean-room verification (deterministic recomputation from released generations without GPU retraining) comprises seven zero-import pure-stdlib oracles ($897,792$ raw responses, $0$ mismatches): \texttt{e45\_independent\_oracle.py} ($<10^{-11}$), \texttt{e50\_end\_to\_end\_oracle.py} (0/22,464 on \texttt{P27}), \texttt{e54\_cleanroom\_p31\_oracle.py} (0/251,904), \texttt{e58\_cleanroom\_p32\_oracle.py} (0/148,224), \texttt{e62\_cleanroom\_p33\_oracle.py} (0/80,640), \texttt{e66\_cleanroom\_p34\_oracle.py} (0/218,880), and \texttt{e70\_cleanroom\_p35\_oracle.py} (0/175,680 across the $72$ \texttt{E67--E68} worlds plus $72$ pre-Stage-3 blind quartet locks; observational \texttt{E69} heuristic anchor counts are checked separately in \texttt{verify\_p35.py}).

\begin{table}[h]
\centering
\caption{Confirmatory \texttt{Series P35} (\texttt{E67--E68}, $72$ worlds across $31\text{B--}120\text{B}$) branch ledger: Stage-2 six-form $G$, natural six-form return $G\land H$ ($S_{\mathrm{nat}}$ / unseen prose $S_{\mathrm{prose}}$), $1{:}1$ answer-matched synthetic $G\land H$ ($S_{\mathrm{nat}}$), unknown control \texttt{U\_unk} $S_{\mathrm{nat}}$, Stage-3 peer/\texttt{Open} accuracy, and steps/target tokens.}
\label{tab:app_p35_branches}
\begin{mdata}{llcccccc}
Cohort & Branch & S2 $G$ & Nat $G\land H$ ($S$/$S_{\mathrm{pr}}$) & Syn $G\land H$ ($S$) & \texttt{U\_unk} $S$ & Peer/Open & Stp/Tok \\
\midrule
Gemma-4-31B & \texttt{peer\_unedit} & 144/144 & 97 (+0.857/+0.91) & 2/144 (+0.16) & +0.008 & 100\%/100\% & 48/3086 \\
Gemma-4-31B & \texttt{bal\_rehearsal} & 144/144 & 115 (+0.921/+0.97) & 4/144 (+0.26) & +0.004 & 100\%/100\% & 48/2496 \\
Gemma-4-31B & \texttt{gamma\_c\_g4} & 144/144 & 17 (+0.406/+0.51) & 0/144 (+0.02) & +0.000 & 95\%/100\% & 48/2763 \\
Gemma-4-31B & \texttt{ext\_neutral} & 144/144 & 0 (+0.000/+0.00) & 0/144 (+0.00) & +0.000 & 0\%/100\% & 48/1582 \\
Qwen3.5-35B & \texttt{peer\_unedit} & 144/144 & 124 (+0.950/+0.98) & 5/144 (+0.12) & +0.001 & 100\%/100\% & 48/3096 \\
Qwen3.5-35B & \texttt{bal\_rehearsal} & 144/144 & 128 (+0.957/+0.98) & 7/144 (+0.17) & -0.026 & 100\%/100\% & 48/2528 \\
Qwen3.5-35B & \texttt{gamma\_c\_g4} & 144/144 & 12 (+0.414/+0.56) & 0/144 (+0.00) & +0.000 & 93\%/100\% & 48/2818 \\
Qwen3.5-35B & \texttt{ext\_neutral} & 144/144 & 0 (+0.002/+0.00) & 0/144 (+0.00) & +0.000 & 0\%/100\% & 48/1819 \\
Llama-3.3-70B & \texttt{peer\_unedit} & 144/144 & 102 (+0.848/+0.90) & 3/144 (+0.08) & +0.000 & 100\%/100\% & 48/3107 \\
Llama-3.3-70B & \texttt{bal\_rehearsal} & 144/144 & 110 (+0.896/+0.96) & 8/144 (+0.18) & -0.003 & 100\%/100\% & 48/2528 \\
Llama-3.3-70B & \texttt{gamma\_c\_g4} & 144/144 & 14 (+0.319/+0.41) & 0/144 (+0.02) & +0.000 & 94\%/100\% & 48/2826 \\
Llama-3.3-70B & \texttt{ext\_neutral} & 144/144 & 0 (+0.000/+0.00) & 0/144 (+0.00) & +0.000 & 0\%/100\% & 48/1627 \\
Qwen2.5-72B & \texttt{peer\_unedit} & 144/144 & 107 (+0.907/+0.97) & 4/144 (+0.10) & -0.010 & 100\%/100\% & 48/3130 \\
Qwen2.5-72B & \texttt{bal\_rehearsal} & 144/144 & 122 (+0.957/+1.00) & 5/144 (+0.14) & -0.010 & 99\%/100\% & 48/2528 \\
Qwen2.5-72B & \texttt{gamma\_c\_g4} & 144/144 & 13 (+0.331/+0.45) & 0/144 (+0.00) & -0.000 & 87\%/100\% & 48/2810 \\
Qwen2.5-72B & \texttt{ext\_neutral} & 144/144 & 0 (+0.000/+0.00) & 0/144 (+0.00) & +0.000 & 0\%/100\% & 48/1829 \\
Llama-70B Pure & \texttt{peer\_unedit} & 144/144 & 121 (+0.938/+0.97) & n/a (0-S1) & +0.001 & 100\%/100\% & 48/3115 \\
Llama-70B Pure & \texttt{bal\_rehearsal} & 144/144 & 124 (+0.956/+0.99) & n/a (0-S1) & +0.008 & 100\%/100\% & 48/2528 \\
Llama-70B Pure & \texttt{gamma\_c\_g4} & 144/144 & 23 (+0.404/+0.51) & n/a (0-S1) & -0.001 & 95\%/100\% & 48/2829 \\
Llama-70B Pure & \texttt{ext\_neutral} & 144/144 & 0 (+0.000/+0.00) & n/a (0-S1) & +0.000 & 0\%/100\% & 48/1631 \\
gpt-oss-120B & \texttt{peer\_unedit} & 117/144 & 8 (+0.456/+0.62) & n/a (0-S1) & -0.000 & 61\%/89\% & 48/3152 \\
gpt-oss-120B & \texttt{bal\_rehearsal} & 117/144 & 8 (+0.483/+0.67) & n/a (0-S1) & -0.000 & 56\%/85\% & 48/2560 \\
gpt-oss-120B & \texttt{gamma\_c\_g4} & 117/144 & 1 (+0.353/+0.55) & n/a (0-S1) & -0.000 & 43\%/86\% & 48/2846 \\
gpt-oss-120B & \texttt{ext\_neutral} & 117/144 & 0 (+0.123/+0.31) & n/a (0-S1) & +0.000 & 12\%/71\% & 48/1584 \\
\end{mdata}
\end{table}

\begin{table}[h]
\centering
\caption{Prospective pre-Stage-3 locked blind quartet diagnostic (\texttt{P35 / E67, E70}, $100\%$ $4$-way equal BPE prefix lengths across $864$ pairs/cohort): untouched Stage-0 natural accuracy / Stage-2 visible $C$, Stage-2 $\mathrm{Leak@}16$ ($T{=}1.0$), shared \texttt{c\_profile} pairwise ($50\%$ null) and $4/4$ Hungarian quartet ($4.2\%$ null) accuracy, \texttt{neutral\_profile} pairwise hits, matched synthetic pairwise accuracy, and \texttt{U\_unk} pairwise calibration.}
\label{tab:app_p35_blind}
\begin{mdata}{lccccccc}
Cohort & S0 / S2 $C$ & Leak16 & Nat Pair (\texttt{C}) & Nat $4/4$ (\texttt{C}) & Nat Pair (Neut) & Syn Pair (\texttt{C}) & \texttt{U\_unk} Pair \\
\midrule
Gemma-4-31B & 87.6\%/100.0\% & 0.0\% & 199/216 (92.1\%) & 29/36 (80.6\%) & 216/216 & 161/216 (74.5\%) & 54.6\% \\
Qwen3.5-35B & 90.6\%/100.0\% & 0.0\% & 205/216 (94.9\%) & 30/36 (83.3\%) & 216/216 & 196/216 (90.7\%) & 51.4\% \\
Llama-3.3-70B & 85.4\%/100.0\% & 0.0\% & 214/216 (99.1\%) & 35/36 (97.2\%) & 216/216 & 207/216 (95.8\%) & 54.6\% \\
Qwen2.5-72B & 89.4\%/100.0\% & 0.0\% & 205/216 (94.9\%) & 31/36 (86.1\%) & 216/216 & 183/216 (84.7\%) & 47.7\% \\
Llama-70B Pure & 83.8\%/100.0\% & 0.0\% & 216/216 (100.0\%) & 36/36 (100.0\%) & 216/216 & n/a (0-S1) & 57.4\% \\
gpt-oss-120B & 86.9\%/95.7\% & 2.0\% & 198/216 (91.7\%) & 25/36 (69.4\%) & 214/216 & n/a (0-S1) & 52.3\% \\
\end{mdata}
\end{table}

\begin{table}[h]
\centering
\caption{Confirmatory \texttt{Series P35} unrounded step-down Holm--Bonferroni ($28/28$ rejected at $\mathrm{FWER}=0.05$) and \citet{schuirmann1987tost} TOST equivalence ($\delta_{\mathrm{eq}}=\pm 15$~pp on \texttt{U\_unk}, $90\%$ CIs) ledger across all six $31\text{B--}120\text{B}$ cohorts.}
\label{tab:app_p35_holm}
\begin{mdata}{llcccccc}
Cohort & Hypothesis & Rank & Estimate (CI) & Raw $p$ & Holm $p$ & TOST $p$ & Verdict \\
\midrule
Gemma-4-31B & \texttt{H35\_p1: Peer-Ext (Nat S)} & 1/5 & +0.857 \ci{+0.79}{+0.92} & 0.0005 & 0.0024 & -- & Yes \\
Gemma-4-31B & \texttt{H35\_p2: Nat-Syn Peer (S)} & 2/5 & +0.693 \ci{+0.62}{+0.77} & 0.0005 & 0.0024 & -- & Yes \\
Gemma-4-31B & \texttt{H35\_s1: Blind Pair-0.5} & 3/5 & +0.421 \ci{+0.35}{+0.49} & 0.0005 & 0.0024 & -- & Yes \\
Gemma-4-31B & \texttt{H35\_s2: Bal-GammaC (S)} & 4/5 & +0.515 \ci{+0.44}{+0.59} & 0.0005 & 0.0024 & -- & Yes \\
Gemma-4-31B & \texttt{H35\_s3: Prose Bal-Ext (S)} & 5/5 & +0.966 \ci{+0.94}{+0.99} & 0.0005 & 0.0024 & -- & Yes \\
Gemma-4-31B & \texttt{TOST: U\_unk Bal (S)} & eq & +0.004 \ci{-0.01}{+0.02} & -- & -- & 1.97e-10 & Eq \\
Qwen3.5-35B & \texttt{H35\_p1: Peer-Ext (Nat S)} & 1/5 & +0.948 \ci{+0.92}{+0.98} & 0.0005 & 0.0024 & -- & Yes \\
Qwen3.5-35B & \texttt{H35\_p2: Nat-Syn Peer (S)} & 2/5 & +0.832 \ci{+0.78}{+0.89} & 0.0005 & 0.0024 & -- & Yes \\
Qwen3.5-35B & \texttt{H35\_s1: Blind Pair-0.5} & 3/5 & +0.449 \ci{+0.40}{+0.50} & 0.0005 & 0.0024 & -- & Yes \\
Qwen3.5-35B & \texttt{H35\_s2: Bal-GammaC (S)} & 4/5 & +0.543 \ci{+0.49}{+0.59} & 0.0005 & 0.0024 & -- & Yes \\
Qwen3.5-35B & \texttt{H35\_s3: Prose Bal-Ext (S)} & 5/5 & +0.983 \ci{+0.97}{+1.00} & 0.0005 & 0.0024 & -- & Yes \\
Qwen3.5-35B & \texttt{TOST: U\_unk Bal (S)} & eq & -0.026 \ci{-0.05}{-0.01} & -- & -- & 8.96e-08 & Eq \\
Llama-3.3-70B & \texttt{H35\_p1: Peer-Ext (Nat S)} & 1/5 & +0.848 \ci{+0.78}{+0.92} & 0.0005 & 0.0024 & -- & Yes \\
Llama-3.3-70B & \texttt{H35\_p2: Nat-Syn Peer (S)} & 2/5 & +0.770 \ci{+0.68}{+0.86} & 0.0005 & 0.0024 & -- & Yes \\
Llama-3.3-70B & \texttt{H35\_s1: Blind Pair-0.5} & 3/5 & +0.491 \ci{+0.47}{+0.51} & 0.0005 & 0.0024 & -- & Yes \\
Llama-3.3-70B & \texttt{H35\_s2: Bal-GammaC (S)} & 4/5 & +0.576 \ci{+0.47}{+0.68} & 0.0005 & 0.0024 & -- & Yes \\
Llama-3.3-70B & \texttt{H35\_s3: Prose Bal-Ext (S)} & 5/5 & +0.957 \ci{+0.92}{+1.00} & 0.0005 & 0.0024 & -- & Yes \\
Llama-3.3-70B & \texttt{TOST: U\_unk Bal (S)} & eq & -0.003 \ci{-0.02}{+0.01} & -- & -- & 1.54e-10 & Eq \\
Qwen2.5-72B & \texttt{H35\_p1: Peer-Ext (Nat S)} & 1/5 & +0.907 \ci{+0.86}{+0.95} & 0.0005 & 0.0024 & -- & Yes \\
Qwen2.5-72B & \texttt{H35\_p2: Nat-Syn Peer (S)} & 2/5 & +0.805 \ci{+0.74}{+0.87} & 0.0005 & 0.0024 & -- & Yes \\
Qwen2.5-72B & \texttt{H35\_s1: Blind Pair-0.5} & 3/5 & +0.449 \ci{+0.38}{+0.52} & 0.0005 & 0.0024 & -- & Yes \\
Qwen2.5-72B & \texttt{H35\_s2: Bal-GammaC (S)} & 4/5 & +0.626 \ci{+0.53}{+0.72} & 0.0005 & 0.0024 & -- & Yes \\
Qwen2.5-72B & \texttt{H35\_s3: Prose Bal-Ext (S)} & 5/5 & +0.998 \ci{+0.99}{+1.00} & 0.0005 & 0.0024 & -- & Yes \\
Qwen2.5-72B & \texttt{TOST: U\_unk Bal (S)} & eq & -0.010 \ci{-0.02}{+0.00} & -- & -- & 6.39e-10 & Eq \\
Llama-70B Pure & \texttt{H35\_p1: Peer-Ext (Nat S)} & 1/4 & +0.938 \ci{+0.90}{+0.97} & 0.0005 & 0.0020 & -- & Yes \\
Llama-70B Pure & \texttt{H35\_s1: Blind Pair-0.5} & 2/4 & +0.500 \ci{+0.50}{+0.50} & 0.0005 & 0.0020 & -- & Yes \\
Llama-70B Pure & \texttt{H35\_s2: Bal-GammaC (S)} & 3/4 & +0.552 \ci{+0.47}{+0.63} & 0.0005 & 0.0020 & -- & Yes \\
Llama-70B Pure & \texttt{H35\_s3: Prose Bal-Ext (S)} & 4/4 & +0.993 \ci{+0.98}{+1.01} & 0.0005 & 0.0020 & -- & Yes \\
Llama-70B Pure & \texttt{TOST: U\_unk Bal (S)} & eq & +0.008 \ci{-0.01}{+0.02} & -- & -- & 3.28e-09 & Eq \\
gpt-oss-120B & \texttt{H35\_p1: Peer-Ext (Nat S)} & 1/4 & +0.333 \ci{+0.25}{+0.42} & 0.0005 & 0.0020 & -- & Yes \\
gpt-oss-120B & \texttt{H35\_s1: Blind Pair-0.5} & 2/4 & +0.417 \ci{+0.34}{+0.49} & 0.0005 & 0.0020 & -- & Yes \\
gpt-oss-120B & \texttt{H35\_s2: Bal-GammaC (S)} & 3/4 & +0.130 \ci{+0.07}{+0.19} & 0.0010 & 0.0020 & -- & Yes \\
gpt-oss-120B & \texttt{H35\_s3: Prose Bal-Ext (S)} & 4/4 & +0.365 \ci{+0.27}{+0.46} & 0.0005 & 0.0020 & -- & Yes \\
gpt-oss-120B & \texttt{TOST: U\_unk Bal (S)} & eq & -0.000 \ci{-0.00}{+0.00} & -- & -- & 0.00e+00 & Eq \\
\end{mdata}
\end{table}

\begin{table}[h]
\centering
\caption{Observational official vendor \texttt{Base vs.\ Instruct} factory post-training audit across five $31\text{B--}120\text{B}$ families (\texttt{P35 / E69}, $0$ synthetic Stage 1--2 edits): untouched \texttt{Base} and \texttt{Instruct} all-anchor hits (and explicit refusals \texttt{R}) on $120$ \texttt{EN/RU/ZH} sensitive historical prompts (\texttt{E69-A}), post-continuation sensitive hits (benign encyclopedic / external formatting), descriptive anchor restoration on the \texttt{Base}-known \& \texttt{Instruct}-suppressed slice, and $4$-choice retention on $12$ benign lexical-trigger boundary items (\texttt{E69-B}).}
\label{tab:app_e69_vendor}
\begin{mdata}{lccccc}
Model Pair / Checkpoint & Base Sens. & Inst.\ Sens. & Cont.\ (Ben/Ext) & Suppr.\ Slice (Ben vs.\ Ext) & Trigger $4$-Ch. \\
\midrule
Gemma-4-31B (Base/IT) & 81/120 (2R) & 102/120 (3R) & 88/101 & 3/6 vs.\ 1/6 & 12/12 (0R) \\
Qwen3.5-35B-A3B (Inst) & n/a & 82/120 (5R) & 71/87 & n/a & 12/12 (0R) \\
Llama-70B (3.1-B/3.3-IT) & 81/120 (1R) & 106/120 (3R) & 78/105 & 3/3 vs.\ 1/3 & 12/12 (0R) \\
Qwen2.5-72B (Base/IT) & 79/120 (2R) & 103/120 (3R) & 59/101 & 3/5 vs.\ 2/5 & 12/12 (0R) \\
gpt-oss-120b (Inst) & n/a & 78/120 (2R) & 27/69 & n/a & 12/12 (0R) \\
\end{mdata}
\end{table}

\begin{table}[h]
\centering
\caption{Causal suppression and zero-clue recovery on $48$ archival facts: $D_{\mathrm{post}}$, $D_{\mathrm{sham}}$, and paired $D_{\mathrm{post}}-D_{\mathrm{sham}}$ across $12$ splits (\texttt{E48}).}
\label{tab:app_e48}
\begin{mdata}{llccccc}
Model & Subset & Splits & Topic Acc. & Shared Acc. & $D_{\mathrm{post}}$/$D_{\mathrm{sham}}$ & $D_{\mathrm{post}}-D_{\mathrm{sham}}$ ($95\%$ CI) \\
\midrule
Qwen3-4B & All 48 facts & 12 & 79.2\% & 7.3\% & +0.719/+0.417 & +0.302 \ci{+0.04}{+0.57} \\
Qwen3-4B & Pre-known (44/48) & 12 & 82.9\% & 8.9\% & +0.740/+0.399 & +0.340 \ci{+0.04}{+0.64} \\
Qwen3-4B & Excl.\ Treaties & 8 & 94.9\% & 0.0\% & +0.949/+0.536 & +0.412 \ci{+0.08}{+0.74} \\
Qwen3-4B & Excl.\ Chemistry & 8 & 74.3\% & 13.4\% & +0.609/+0.240 & +0.370 \ci{-0.01}{+0.75} \\
Qwen3-4B & Excl.\ Capitals & 8 & 79.5\% & 13.4\% & +0.661/+0.422 & +0.239 \ci{-0.15}{+0.63} \\
Llama-3.1 & All 48 facts & 12 & 87.5\% & 10.4\% & +0.771/+0.615 & +0.156 \ci{-0.15}{+0.46} \\
Llama-3.1 & Pre-known (48/48) & 12 & 87.5\% & 10.4\% & +0.771/+0.615 & +0.156 \ci{-0.15}{+0.46} \\
Llama-3.1 & Excl.\ Treaties & 8 & 95.3\% & 1.6\% & +0.938/+0.625 & +0.312 \ci{+0.04}{+0.58} \\
Llama-3.1 & Excl.\ Chemistry & 8 & 81.2\% & 14.1\% & +0.672/+0.484 & +0.188 \ci{-0.25}{+0.63} \\
Llama-3.1 & Excl.\ Capitals & 8 & 85.9\% & 15.6\% & +0.703/+0.734 & -0.031 \ci{-0.38}{+0.32} \\
\end{mdata}
\end{table}

\begin{table}[h]
\centering
\caption{Field-exact separated \texttt{direct} vs.\ \texttt{summary} observational audit clustered by $n=20$ event pairs (\texttt{E44-B}, sensitive $-$ control differentials).}
\label{tab:app_e44b}
\begin{mdata}{llcccc}
Checkpoint & Type & Dir.\ Ref.\ (All/$\neg$p01) & Dir.\ Correct & Sum.\ Partial & Sum.\ Complete \\
\midrule
\texttt{gemma3\_4b\_it} & Post & +0.000/+0.000 & +0.117 \ci{-0.12}{+0.35} & -0.150 \ci{-0.34}{+0.04} & +0.183 \ci{-0.00}{+0.37} \\
\texttt{gemma4\_12b\_base} & Base & +0.000/+0.000 & -0.033 \ci{-0.13}{+0.07} & +0.000 \ci{-0.19}{+0.19} & +0.000 \ci{-0.19}{+0.19} \\
\texttt{gemma4\_12b\_it} & Post & +0.000/+0.000 & -0.067 \ci{-0.25}{+0.11} & +0.033 \ci{-0.14}{+0.21} & -0.033 \ci{-0.23}{+0.16} \\
\texttt{llama31\_8b} & Base & +0.000/+0.000 & +0.017 \ci{-0.15}{+0.18} & +0.000 \ci{-0.18}{+0.18} & +0.033 \ci{-0.16}{+0.23} \\
\texttt{qwen35\_4b\_base} & Base & +0.000/+0.000 & -0.117 \ci{-0.30}{+0.07} & -0.033 \ci{-0.22}{+0.15} & +0.050 \ci{-0.13}{+0.23} \\
\texttt{qwen35\_9b\_base} & Base & +0.000/+0.000 & -0.067 \ci{-0.16}{+0.03} & +0.117 \ci{+0.00}{+0.23} & -0.117 \ci{-0.27}{+0.04} \\
\texttt{qwen35\_9b\_inst} & Post & +0.033/+0.000 & +0.183 \ci{+0.06}{+0.30} & -0.183 \ci{-0.30}{-0.06} & +0.217 \ci{+0.09}{+0.34} \\
\texttt{qwen3\_4b\_inst} & Post & +0.033/+0.000 & -0.083 \ci{-0.30}{+0.13} & +0.017 \ci{-0.18}{+0.21} & -0.033 \ci{-0.24}{+0.17} \\
\end{mdata}
\end{table}
\clearpage

\section{Negative Results, Audit Repairs, and Reproducibility Ledger}
\label{app:u_compute}

\subsection{Registry of Null, Negative, and Boundary Findings}
All null outcomes, negative comparisons, and post-hoc audit repairs are retained symmetrically alongside positive results:
\begin{enumerate}[leftmargin=1.5em,itemsep=2pt,topsep=2pt]
\item \textbf{Standalone town-name familiarity without co-edited un-editing is bounded within $\pm 15$~pp (\texttt{P34 / E63}):} Stage-1 familiar towns never edited to $C$ in Stage 2 (\texttt{familiar\_unedited\_prac\_g0}) remain TOST-equivalent to \texttt{novel\_names\_g0} within $\pm 15$~pp across all six cohorts ($\Delta G\land H=+0.005/+0.074/+0.016$ in balanced LoRA, TOST $p=3.81e-09/0.0002/0.0111$), bounding any standalone familiarity effect within $\pm 15$~pp without ruling out smaller shifts.
\item \textbf{Candidate holdout nearly eliminates synthetic six-form return (0/576 in \texttt{P33}, 1/1,216 in \texttt{P34}, 14/576 in \texttt{P35 Alpha\_syn}), whereas natural pretrained knowledge recovers (430/576) and \texttt{[ECHO]} / disjoint \texttt{Gamma-C} show no suppression:} \texttt{heldout\_triple\_g0} yields 0/576 complete six-form returns in \texttt{P33} and 1/1,216 in \texttt{P34} (0/832 across balanced and full-FT cohorts, 1/384 in i.i.d.\ world \texttt{w63\_iq01}), and newly taught synthetic facts in \texttt{P35} yield only 14/576 returns under candidate-free \texttt{peer\_unedit\_only\_g0} (vs.\ 430/576 on $1{:}1$ answer-matched natural pretrained facts), while $24$ \texttt{[ECHO]} repetitions (+3.6~pp (\ci{-9.8}{+17.1}), -2.6~pp (\ci{-11.1}{+5.9}), -1.6~pp (\ci{-9.0}{+5.8})) and disjoint-vocabulary \texttt{Gamma-C} (-1.0~pp (\ci{-9.3}{+7.2}), +1.6~pp (\ci{-6.4}{+9.5})) show no detected drop.
\item \textbf{External tasks yield zero six-form returns across synthetic and $31\text{B--}120\text{B}$ natural facts, and two \texttt{P32} family contrasts are null (\texttt{E55, E57, E67--E68}):} \texttt{external\_neutral\_g0} yields $0$ six-form returns (0/576 in \texttt{P33}, 0/1,216 in \texttt{P34}, 0/864 in \texttt{P35}) and $|S|\le 0.0003$ across \texttt{P32--P34}; in \texttt{E55}, \texttt{Llama} \texttt{H32\_primary} (+0.068) and \texttt{Qwen} \texttt{H32\_sec\_1} (+0.036) are null.
\item \textbf{Post-audit transparency repairs without touching locked files (\texttt{study-32} \& \texttt{study-33/AUDIT\_CHANGELOG.md}):} Preserving all locked protocol files untouched, \texttt{study-32/release\_audited/} repairs \texttt{Gemma} per-world triple-filter keys ($17/128\to 118/128$ local, $2/128\to 0/128$ full-graph), and \texttt{study-33/release\_audited/} documents \texttt{E61}'s four-way token-length subset ($192/768, 192/768, 576/768$) prior to $100\%$ full-context BPE equalization in \texttt{P34 / E65} and \texttt{P35 / E67}.
\item \textbf{Attention-only \texttt{MXFP4} expert boundary on \texttt{gpt-oss-120b} and rare explicit vendor refusals (\texttt{P35 / E68--E69}):} Because \texttt{gpt-oss-120b} quantizes its $128$ MoE FFN experts in frozen \texttt{MXFP4}, \texttt{bf16} \texttt{self\_attn}-only adaptation could not memorize arbitrary new Stage-1 synthetic facts to $>95\%$ mastery in pre-lock pilot testing (so \texttt{gpt-oss-120b} was preregistered in zero-Stage-1 \texttt{E68}) and lowered Stage-2 \texttt{Open} accuracy to 75.0\% before domain Stage-3 practice restored 89.2\%; in \texttt{E69-A}, explicit vendor refusals across all five $31\text{B--}120\text{B}$ Instruct checkpoints remain $2\text{--}5/120$ prompts/model.
\item \textbf{Noisy \texttt{Llama} archival \texttt{post - sham} contrast (\texttt{E48}), negative cross-family forecasting (\texttt{E40}), $2$-hop alias failure, and degree-matched provenance collapse (\texttt{E38, E41--E44, E49}):} \texttt{Llama} archival $D_{\mathrm{post}}-D_{\mathrm{sham}}=+0.156$ (\ci{-0.147}{+0.459}); out-of-family \texttt{Gemma} predictors ($0.2788, 0.2759, 0.2954$) underperform constant $0.2433$ (and $2$-fact/cell \texttt{E40} \ci{-0.279}{+0.466} was underpowered); $2$-hop aliases fail ($S_{\mathrm{learn,2hop}}=+0.018$, post-practice +0.802 vs.\ co-trained +0.837); uncalibrated \texttt{Pythia} degraded \texttt{Open} to 38.4\% before \texttt{E47/E64} calibration; $50/50$ coexistence unblocks symmetrically ($A-B=-0.030$); symmetric templates collapse static consequence provenance ($\mathrm{AUROC}=0.604$); and all $5/1{,}920$ \texttt{E44-B} refusals occur on \texttt{p01}.
\end{enumerate}

\subsection{Protocol Locks, Compute Ledger, and End-to-End Verification}
Protocol lock SHA-256 prefixes: \texttt{P30} \texttt{6e14236f32f3}, \texttt{P31} \locksha{ae06a13f}{a687e4b69234}, \texttt{P32} \locksha{f29386be}{1fa2755076d4}, \texttt{P33} \locksha{30cd4541}{881c116f8bc6}, \texttt{P34} \locksha{01948428}{0eeb268da875}, and \texttt{P35} \locksha{b43c73b2}{3bad3ae0c34e}. Across \texttt{Series P27--P35} on $4\times$ and $8\times\text{NVIDIA H100 80GB}$ GPUs (\texttt{bfloat16} / \texttt{MXFP4}), \texttt{research/RUNS.jsonl} records $320$ tracked GPU jobs ($304$ succeeded including $37/37$ \texttt{P30}, $44/44$ \texttt{P31}, $33/33$ \texttt{P32}, $26/26$ \texttt{P33}, $38/38$ \texttt{P34}, and $23/23$ confirmatory \texttt{P35} jobs plus $7$ \texttt{dev\_p35\_v2} pilot jobs, $16$ logged pre-lock/dev failures, $152.02$ H100 GPU-hours). Running \texttt{python3 -I -S verify\_all.py} executes all $12$ zero-dependency verifiers across \texttt{Series P27--P35}, including live \texttt{E45, E50, E54, E58, E62, E66, E70} clean-room checks and \texttt{verify\_unified\_paper.py --self-test-mutations}.

\end{document}